%% file: main.tex
\documentclass{article}
\PassOptionsToPackage{round}{natbib}

\input{math_commands_paper.tex}

\usepackage{booktabs}
\usepackage{graphicx}
\usepackage{amsmath}
\usepackage{xcolor}
\usepackage{thmtools}
\usepackage{titletoc}

\definecolor{omenorange}{HTML}{D55E00}

\newcommand{\omenscore}[2]{$#1$\textsubscript{\ensuremath{\pm #2}}}
\newcommand{\omenbest}[2]{\textcolor{omenorange}{$\boldsymbol{#1}$}\textsubscript{\ensuremath{\pm #2}}}
\newcommand{\omensecond}[2]{\underline{$\mathit{#1}$}\textsubscript{\ensuremath{\pm #2}}}
\newcommand{\omenbold}[2]{$\boldsymbol{#1}$\textsubscript{\ensuremath{\pm #2}}}

\usepackage[preprint]{neurips_2026}

\usepackage{hyperref}
\usepackage{url}
\usepackage{amsmath,amssymb,amsthm}
\usepackage{booktabs}
\usepackage{graphicx}
\usepackage{xcolor}
\usepackage{algorithm}

\usepackage[noEnd=true, indLines=true, endLComment=~]{algpseudocodex}
\algrenewcommand\algorithmicrequire{\textbf{Inputs:}}
\algrenewcommand\algorithmicensure{\textbf{Outputs:}}

\usepackage{pifont}
\usepackage{enumitem}
\usepackage[capitalise,noabbrev]{cleveref}

\usepackage{wrapfig}
\input{macros.tex}

\usepackage[mode=buildnew]{standalone}
\usepackage{tikz}
\usepackage{pgfplots}
\usetikzlibrary{arrows.meta}

\usepgfplotslibrary{groupplots}
\pgfplotsset{compat=1.18}   
\definecolor{truedir}{RGB}{0,158,115}
\definecolor{revdir}{RGB}{213,94,0}
\definecolor{noedge}{RGB}{153,153,153}

\definecolor{mydarkblue}{rgb}{0,0.08,0.45}
\hypersetup{ %
    pdftitle={},
    pdfauthor={},
    pdfsubject={},
    pdfkeywords={},
    pdfborder=0 0 0,
    pdfpagemode=UseNone,
    colorlinks=true,
    linkcolor=mydarkblue,
    citecolor=mydarkblue,
    filecolor=mydarkblue,
    urlcolor=mydarkblue,
}

\hypersetup{colorlinks=true,citecolor=blue,urlcolor=blue}

\crefformat{section}{#2Section~#1#3}
\crefformat{appendix}{#2Appendix~#1#3}

\crefformat{equation}{(#2#1#3)}
\crefmultiformat{equation}{#2Equations~#1#3}%
{ \&~#2#1#3}{, #2#1#3}{, \&~#2#1#3}

\crefformat{table}{#2Table~#1#3}
\crefformat{figure}{#2Figure~#1#3}

\crefformat{theorem}{#2Theorem~#1#3}
\crefmultiformat{theorem}{#2Theorems~#1#3}%
{ \&~#2#1#3}{, #2#1#3}{, and~(#2#1#3)}

\crefformat{lemma}{#2Lemma~#1#3}
\crefformat{proposition}{#2Proposition~#1#3}
\crefmultiformat{proposition}{#2Propositions~#1#3}%
{ \&~#2#1#3}{, #2#1#3}{, and~(#2#1#3)}

\crefformat{algorithm}{#2Algorithm~#1#3}
\crefmultiformat{algorithm}{#2Algorithms~#1#3}%
{ \&~#2#1#3}{, #2#1#3}{, and~(#2#1#3)}

\crefformat{corollary}{#2Corollary~#1#3}
\crefformat{definition}{#2Definition~#1#3}

\crefformat{assumption}{#2Assumption~#1#3}
\crefmultiformat{assumption}{#2Assumptions~#1#3}%
{ \&~#2#1#3}{, #2#1#3}{, and~(#2#1#3)}

\title{\texttt{OMEN}: An Order-Modular Approach to\\ Meta-Learned Bayesian Causal Discovery}

\author{%
\textbf{Shrenik Zinage \thanks{Corresponding author. Email: \texttt{shrenik@mit.edu}} \quad
\textbf{Rosen Ting-Ying Yu}\quad
\textbf{Faez Ahmed}}\\
Massachusetts Institute of Technology \\
Cambridge, MA 02139 \\
\texttt{\{shrenik, rosenyu, faez\}@mit.edu}
}

\begin{document}

\maketitle

\begin{abstract}
Discovering a unique causal structure from observational data is challenging due to both identifiability limits and the effects of finite data. Consequently, posteriors over directed acyclic graphs (DAGs) are often needed to represent uncertainty. 
Most existing Bayesian methods approximate this posterior for each new dataset, whereas meta-learning approaches train a network on simulated datasets to generate approximate posterior samples for a new dataset without refitting. Current amortized approaches that guarantee acyclic posterior samples, however, sample a variable ordering using a relaxation with no tractable density and choose edges independently of that ordering, so their samples cannot be assigned exact probabilities. The simulators used for training already draw a variable ordering before the graph, and, given the ordering, the posterior under an order-modular prior and a likelihood that decomposes over nodes factorizes over node placements. We build on this observation with \texttt{OMEN} (order-modular exact-likelihood network), a meta-learned posterior that places one node at a time and selects its parents from among the nodes already placed, assigning every sampled DAG, together with its ordering, an exact log-probability. Since the simulator’s ordering comes at no cost, \texttt{OMEN} is trained on the exact joint likelihood of ordering and graph. 
On a benchmark whose posterior can be computed exactly, the samples of \texttt{OMEN} are the closest to it, with a total variation distance of 0.336 against 0.568 for \texttt{BCNP} and 0.606 for \texttt{AVICI} trained on the same datasets. On nonlinear data with 25 variables, \texttt{OMEN} attains the lowest mean Brier score of eight methods at every sample size, while sampling more than 15 times faster than the methods that approximate the posterior for each new dataset. Our code and models are publicly available at \url{https://github.com/shrenikvz/OMEN}.
\end{abstract}

\section{Introduction}
\label{sec:intro}

Understanding which variables cause others~\citep{scholkopf2021toward} is central to scientific reasoning, because it tells us how a system will respond when we act on it. Such relations are commonly represented as directed acyclic graphs (DAGs)~\citep{peters2017elements} in which an edge points from a cause to its effect. Recovering this graph from observational data alone is difficult for two reasons. The number of candidate DAGs grows faster than exponentially with number of variables~\citep{heinze2018causal,robinson2006counting}, so exhaustive search is infeasible beyond a handful of nodes. Without further assumptions about mechanisms or noise, even unlimited observational data determine the graph at most up to its Markov equivalence class (MEC)\footnote{The Markov equivalence class is the set of DAGs that encode the same conditional independencies.}, and with a finite sample even more graphs remain consistent with observations. A natural objective is therefore to infer the posterior distribution over DAGs given the data rather than a single graph~\citep{friedman2003being}.

However, computing this posterior is hard, and the marginal likelihood of a graph has a closed form only for a few conjugate models~\citep{geiger1994learning}. Most Bayesian methods therefore fit an approximation separately for each dataset, through variational inference or Markov chain Monte Carlo (MCMC) sampling. Each new dataset then requires a new optimization or sampling chain, and for mechanisms without a closed-form marginal likelihood these methods must also approximate the posterior over parameters. Meta-learned posteriors avoid both of these costs at inference time~\citep{lorch2022amortized,ke2022learning,dhir2025meta}. A single network is trained on datasets drawn from a simulator, which implicitly defines the prior, and then maps a new dataset to approximate posterior samples without refitting. Since the network predicts the graph directly, the parameters are never inferred explicitly.

Existing meta-learned posteriors achieve some of the properties required for a posterior over DAGs by sacrificing others. \texttt{AVICI}~\citep{lorch2022amortized} has an exact density but draws edges independently, and it enforces acyclicity only in expectation, so its individual samples are not guaranteed to be acyclic. \texttt{CSIvA}~\citep{ke2022learning} models dependencies between edges and has an exact density, but its samples are not guaranteed to be acyclic and it is not equivariant to permutations of the variables. \texttt{BCNP}~\citep{dhir2025meta} uses a permutation-equivariant architecture and guarantees acyclic samples by drawing a variable order from the Gumbel--Sinkhorn distribution~\citep{mena2018learning} and allowing only edges that are consistent with that order. The resulting distribution over orders has no tractable density, so its samples cannot be assigned exact probabilities, and, given the dataset, \texttt{BCNP} draws its lower-triangular edge matrix independently of the sampled order. Without these probabilities, samples cannot be reweighted toward the exact posterior when the marginal likelihood is available, and two sampled graphs can be compared only through Monte Carlo estimates of the probability mass the network assigns them. To our knowledge, no current meta-learned posterior combines guaranteed acyclic samples, permutation equivariance, and edges that depend on the sampled ordering with an exact joint probability for each sampled order and graph.

The simulators that define the prior already draw an order before the graph. The order is therefore observed during training, and given the order the posterior over graphs under an order-modular prior and independent per-node mechanisms factorizes over the nodes~\citep{friedman2003being}, with each node choosing its parents among the nodes placed before it. We introduce \omen{} (order-modular exact-likelihood network) whose \textbf{core contributions} are as follows:

\begin{itemize}
    \item \textbf{Model.} To our knowledge, \omen{} is the first meta-learned posterior over DAGs that is permutation-equivariant, guarantees acyclic samples, lets the parent probabilities of each node depend on the nodes placed before it, and assigns each sampled order and graph an exact joint probability (\cref{sec:family,sec:heads}).
    \item \textbf{Training.} We use the order already drawn by the simulator as free supervision, which gives an exact training likelihood without relaxations or sampling over orders. We show that this objective upper-bounds, up to an additive constant, the expected forward KL divergence from the true graph posterior to the marginal distribution over graphs of \omen{} (\cref{sec:training}, Proposition~\ref{prop:objective}).
    \item \textbf{Performance.} Among the compared methods, \omen{} is the closest to the exact posterior where it can be computed (total variation distance 0.336 vs.\ 0.568 for \texttt{BCNP} and 0.606 for \texttt{AVICI}) and attains the lowest Brier score on in-distribution nonlinear data at every sample size (\cref{sec:res-exact,sec:res-indist}).
\end{itemize}

\section{Related Works}
\label{sec:related_works}

Causal discovery has an extensive literature~\citep{squires2023causal,vowels2022d}, and we review the three approaches most related to \omen{}: methods that learn a single graph through optimization, Bayesian methods that approximate a posterior distribution over DAGs for each dataset, and networks that are meta-learned to approximate such a posterior.

\paragraph{Causal discovery as optimization.}
\texttt{NOTEARS}~\citep{zheng2018dags} was the first method to replace combinatorial search over DAGs with a continuous program by expressing acyclicity as a smooth equality constraint. Subsequent work extended this framework to nonlinear mechanisms using a variational autoencoder parameterized by a graph neural network~\citep{yu2019dag}, neural networks that model each variable given its parents~\citep{lachapelle2019gradient}, graph autoencoders~\citep{ng2019graph}, and learned binary masks over the adjacency matrix~\citep{ng2022masked}, while other work improved its speed or gradient behavior through a curl-free parameterization~\citep{yu2021dags} and a log-determinant characterization of acyclicity~\citep{bello2022dagma}. \citet{ng2020role} analyzed the interaction between sparsity and acyclicity penalties, while \texttt{NODAGS-Flow}~\citep{sethuraman2023nodags} drops acyclicity altogether to learn cyclic structures with normalizing flows. Search over orders remains competitive with these relaxations: \texttt{BOSS}~\citep{andrews2023fast} achieves fast, scalable, and accurate structure learning through order-based score search, and \citet{ban2024differentiable} incorporate partial orders into differentiable structure learning. \citet{zhou2025differentiable} make d-separation differentiable, allowing gradient-based optimization of conditional independence constraints.

\paragraph{Bayesian causal discovery.}
Bayesian methods instead approximate the posterior over DAGs. Order MCMC~\citep{friedman2003being} samples orders rather than graphs, since given an order the parent sets of the nodes can be chosen independently, so that the graphs consistent with the order can be summed over exactly when the number of parents is bounded. Partition MCMC~\citep{kuipers2017partition} runs the chain over ordered partitions of the nodes, which removes the bias of order MCMC towards graphs with many consistent orders, and minimal \texttt{I-MAP} MCMC~\citep{agrawal2018minimal} restricts the chain to the minimal I-MAPs associated with the orders, while dynamic programming has been combined with MCMC to build better proposals~\citep{eaton2007bayesian} and to scale order-based samplers to larger graphs~\citep{viinikka2020towards}. \citet{toth2025effective} sample orders from an autoregressive distribution and marginalize over the DAGs consistent with each order in closed form. \omen{} uses the same order-modular factorization, but learns its factors once with a network rather than computing them for each dataset. Differentiable Bayesian methods adopt the continuous view of structure learning: \texttt{VCN}~\citep{annadani2021variational} and \texttt{BCD Nets}~\citep{cundy2021bcd} fit variational distributions over structures, \texttt{DiBS}~\citep{lorch2021dibs} moves particles through a continuous latent space of graphs, and, in a related line of work, \texttt{D-VAE}~\citep{zhang2019d} embeds DAGs in the latent space of a variational autoencoder to search over structures. Related work differentiably samples DAGs~\citep{charpentier2021differentiable}, computes marginal uncertainty tractably~\citep{wang2022tractable}, and uses generative flow networks to sample structures from the posterior~\citep{deleu2022bayesian} or structures together with their mechanisms~\citep{nishikawa2022bayesian,deleu2023joint}. More recently, \texttt{BayesDAG}~\citep{annadani2024bayesdag} combines stochastic gradient MCMC with variational inference to sample DAGs directly without an acyclicity regularizer, \texttt{ProDAG}~\citep{thompson2025prodag} projects samples of a continuous variational distribution onto the space of DAGs, and \texttt{SVI-DAG}~\citep{zinage2026svidag} models dependencies between edges with normalizing flows. Each of these methods fits a new approximation for every dataset.

\paragraph{Meta-learned posteriors over DAGs.}
Amortized methods train a network on datasets drawn from a simulator, so that one forward pass replaces inference for each dataset. 
Building on supervised prediction of whole graphs~\citep{li2020supervised}, \texttt{AVICI}~\citep{lorch2022amortized} and \texttt{CSIvA}~\citep{ke2022learning} learn a map from a dataset of observational and interventional samples to a distribution over graphs, and \citet{lowe2022amortized} amortize discovery across time series that share dynamics. \texttt{BCNP}~\citep{dhir2025meta} casts the problem as meta-learning a Bayesian posterior and is the closest work to ours. 
\texttt{Arrow}~\citep{thompson2026arrow} also builds each graph from a skeleton and a topological order, with independent Bernoulli edges in the skeleton and a Plackett--Luce (PL) order, so its graphs are acyclic by construction. Table~\ref{tab:comparison} provides a comparison of these three posteriors with \omen{}. Since \texttt{Arrow} is trained with a composite likelihood of the directed edges and returns a single graph, we do not include it in Table~\ref{tab:comparison}.

\begin{table}[H]
\centering
\small
\setlength{\tabcolsep}{5pt}
\caption{Comparison of \omen{} with earlier meta-learned posteriors over DAGs}
\label{tab:comparison}
\begin{tabular}{@{}l c c c c@{}}
\toprule
& \texttt{AVICI} & \texttt{CSIvA} & \texttt{BCNP} & \omen{} (ours) \\
\midrule
Acyclic samples & In expectation & \xmark & \cmark & \cmark \\
Edge dependency & \xmark & \cmark & \cmark\(^{\dagger}\) & \cmark \\
Permutation equivariance & \cmark & \xmark & \cmark & \cmark \\
Exact probability of each sample & \cmark & \cmark & \xmark & \cmark \\
Exact training likelihood & \cmark & \cmark & \xmark & \cmark \\
\bottomrule
\end{tabular}
\par\smallskip
\begin{minipage}{\linewidth}
\footnotesize\(^{\dagger}\)Given the sampled order, the edges are drawn independently with probabilities that are not conditioned on that order, so edges are dependent only through the order.
\end{minipage}
\end{table}

\pagebreak
\section{Methodology}
\label{sec:methodology}

\omen{} maps a dataset \(\D\) to samples of an order and a DAG, and it returns with each sample the exact value of its joint log-probability. A dataset encoder summarizes the samples of each variable in one representation (\cref{sec:encoder}). A node-placement decoder reads these representations together with the set of nodes placed so far (\cref{sec:family}), and two heads on its output choose the next node and its parents (\cref{sec:heads}). Since the simulator that generates the training data also draws an order, we train all parts on the exact joint likelihood of the order and the graph (\cref{sec:training}). 

\subsection{Preliminaries and Notations}
\label{sec:prelim}

\subsubsection{Causal Graph and Structural Causal Model}

Let \(\G=(V,E)\) be a DAG on the variable set \(V=\{X_1,\dots,X_m\}\), where each \(X_i\) is a random variable, and let \(A\in\{0,1\}^{m\times m}\) be its adjacency matrix, with \(A_{ij}=1\) if \(\G\) contains the directed edge \(X_j\to X_i\) and \(A_{ij}=0\) otherwise. We write \(\pa(i)=\{j : A_{ij}=1\}\) for the parent index set of \(X_i\). The dataset \(\D=\{x^{(n)}\}_{n=1}^{N}\) holds the observations \(x^{(n)}=(x^{(n)}_1,\dots,x^{(n)}_m)\), and for an index set \(S\) the subset \(\D_S=\{x^{(n)}_S\}_{n=1}^{N}\) keeps the columns of \(\D\) in \(S\). We also read \(\D\) as the \(N\times m\) matrix whose rows are the observations, so that \(\D_i\) is the column of \(X_i\). We consider structural causal models with additive noise, which generate each variable as \(X_i=f_i(X_{\pa(i)};\theta_i)+\epsilon_i\), where the noise variables \(\epsilon_i\) are mutually independent.

Since \omen{} builds a graph one node at a time, the notation must also describe orders. An order \(\pi=(\pi_1,\dots,\pi_m)\) is a permutation of \(\{1,\dots,m\}\), in which \(\pi_t\) is the node at position \(t\), and the placed set before step \(t\) is \(U_t=\{\pi_1,\dots,\pi_{t-1}\}\). Let \(P(\pi)\) be the permutation matrix with \(P(\pi)_{ik}=1\) if \(\pi_k=i\), and let \(L\) be the strictly lower triangular matrix of ones. The order mask \(M(\pi)=P(\pi)\,L\,P(\pi)^T\) has \(M(\pi)_{ij}=1\) exactly when \(\pi\) places \(X_j\) before \(X_i\). We say that \(A\) is consistent with \(\pi\) if \(A=A\odot M(\pi)\), where \(\odot\) is the Hadamard product, and then \(A\) is a DAG with \(\pi\) as a topological order (see Proposition~\ref{prop:acyclic} in \cref{app:proofs}). Conversely, the set \(\Lin(A)=\{\pi\in\Sym : A=A\odot M(\pi)\}\) of linear extensions of \(A\), where \(\Sym\) is the set of all orders, is not empty exactly when \(A\) is a DAG.

\subsubsection{Bayesian Structure Learning with Meta-Learned Posteriors}

A Bayesian causal model (BCM) \citep{dhir2025meta} is a joint distribution \(p(\D,\theta,A)=p(\D\mid A,\theta)\,p(\theta\mid A)\,p(A)\) over data, parameters \(\theta=\{\theta_1,\dots,\theta_m\}\) and DAGs. Its posterior over graphs is
\begin{equation}
\label{eq:posterior}
p(A\mid\D)=\frac{p(\D\mid A)\,p(A)}{\sum_{A'}p(\D\mid A')\,p(A')},
\qquad
p(\D\mid A)=\int p(\D\mid A,\theta)\,p(\theta\mid A)\,d\theta.
\end{equation}
The marginal likelihood \(p(\D\mid A)\) has a closed form only for conjugate models such as the linear-Gaussian model with the BGe score \citep{geiger1994learning,geiger2002parameter}, while neural network or Gaussian process mechanisms with unknown hyperparameters, require approximate inference over \(\theta\).
The simulators that generate our training data draw an order uniformly at random and then draw edges that are consistent with it. When the parent sets of different nodes are drawn independently given the order, such a prior is order modular \citep{friedman2003being}:
\begin{equation}
\label{eq:om}
p(\pi,A)=\frac{1}{m!}\prod_{t=1}^{m}p\bigl(\pa(\pi_t)\mid U_t,\pi_t\bigr)\,\ind\{A=A\odot M(\pi)\},
\end{equation}
where \(p(\cdot\mid U,i)\) is a prior over the parent sets \(S\subseteq U\) of node \(i\). In the Erd\H{o}s--R\'enyi (ER) case, each edge from a placed node to the new node is an independent \(\Bernoulli(\rho)\) draw, so \(p(S\mid U,i)=\rho^{|S|}(1-\rho)^{|U|-|S|}\), which does not depend on \(i\). If the likelihood also factorizes as \(p(\D\mid A)=\prod_{i=1}^{m}p(\D_i\mid\D_{\pa(i)})\), with a local marginal likelihood \(p(\D_i\mid\D_S)\), the posterior given an order factorizes over node placements \citep{friedman2003being}:
\begin{equation}
\label{eq:fk}
\begin{split}
p(A\mid\pi,\D) &= \prod_{t=1}^{m} p\bigl(\pa(\pi_t)\mid U_t,\pi_t,\D\bigr)\,\ind\{A=A\odot M(\pi)\},\\
p(S\mid U_t,\pi_t,\D) &\propto p(S\mid U_t,\pi_t)\,p(\D_{\pi_t}\mid\D_S),\quad S\subseteq U_t.
\end{split}
\end{equation}
Each factor sees the placed nodes only as the set \(U_t\), together with the new node \(\pi_t\). The order posterior has the same structure. Summing \(p(\pi,A)\,p(\D\mid A)\) over the parent sets \(\pa(\pi_t)\subseteq U_t\) of all nodes gives \(p(\pi\mid\D)\propto\prod_{t=1}^{m}\omega(U_t,\pi_t)\) with \(\omega(U,i)=\sum_{S\subseteq U}p(S\mid U,i)\,p(\D_i\mid\D_S)\). In the conditional of \(\pi_t\) given the earlier positions, the factors of the earlier steps cancel and the sum over the continuations depends only on which nodes remain, so \(p(\pi_t\mid\pi_1,\dots,\pi_{t-1},\D)=p(\pi_t\mid U_t,\D)\). The joint posterior of order and graph is therefore
\begin{equation}
\label{eq:fkjoint}
p(\pi,A\mid\D)=\prod_{t=1}^{m}p\bigl(\pi_t\mid U_t,\D\bigr)\,p\bigl(\pa(\pi_t)\mid U_t,\pi_t,\D\bigr)\,\ind\{A=A\odot M(\pi)\}.
\end{equation}
We design \omen{} so that its approximate posterior factorizes in the same way. A meta-learned posterior is a conditional distribution \(q_\phi(A\mid\D)\), parameterized by a network with weights $\phi$, that we train on datasets from a BCM by minimizing the expected forward Kullback--Leibler (KL) divergence \citep{lorch2022amortized,dhir2025meta}:
\begin{equation*}
\E_{p(\D)}\Bigl[\KL\bigl(p(A\mid\D)\,\|\,q_\phi(A\mid\D)\bigr)\Bigr]
=\E_{p(A,\D)}\bigl[\log p(A\mid\D)\bigr]-\E_{p(A,\D)}\bigl[\log q_\phi(A\mid\D)\bigr].
\end{equation*}
The first term is the negative conditional entropy of the simulator posterior and does not depend on \(\phi\). The second term needs only samples \((A,\D)\) from the simulator because \(p(A,\D)=p(\D\mid A)\,p(A)\) is the generative process which gives
\begin{equation}
\label{eq:np}
\E_{p(\D)}\Bigl[\KL\bigl(p(A\mid\D)\,\|\,q_\phi(A\mid\D)\bigr)\Bigr]
=\E_{p(A,\D)}\bigl[-\log q_\phi(A\mid\D)\bigr]+\mathrm{const},
\end{equation}
where the constant does not depend on \(\phi\). The training therefore needs only simulated pairs \((A,\D)\) and the simulator implicitly defines the prior and the likelihood. A decoder that samples a latent order makes this loss term more complex. The likelihood of a training graph becomes a sum over its linear extensions, \(q_\phi(A\mid\D)=\sum_{\pi\in\Lin(A)}q_\phi(\pi\mid\D)\,q_\phi(A\mid\pi,\D)\), which has up to \(m!\) terms~\citep{brightwell1991counting}. \texttt{BCNP} \citep{dhir2025meta} samples its order from a Gumbel--Sinkhorn distribution without a tractable density \citep{mena2018learning}, so it estimates this sum by Monte Carlo with a finite number of sampled orders.

\subsection{\texorpdfstring{\omen{}}{OMEN}: Our Approach}
\label{sec:method}

\omen{} keeps the encoder design of earlier meta-learned posteriors and changes the decoder. An encoder maps the dataset to one representation per variable (\cref{sec:encoder}), and a decoder turns these representations into a distribution over orders and graphs whose density factorizes over node placements as the order-modular joint posterior of Eq.~\ref{eq:fk} does (\cref{sec:family,sec:heads}). Sections~\ref{sec:encoder}--\ref{sec:heads} describe the architecture of \omen{}, and \cref{sec:training} describes how it is trained and sampled.

\subsubsection{Dataset Encoder}
\label{sec:encoder}

The decoder needs one representation per variable that does not depend on the order of the observations and that permutes together with the variables. The encoder \(\Enc_\phi\) maps the dataset \(\D\) to node representations \(H=\Enc_\phi(\D)\in\R^{m\times d_h}\), whose row \(h_i\in\R^{d_h}\) summarizes the observations of \(X_i\) in the context of the other variables, and where \(d_h\) is the network width. 
It follows the encoder of \texttt{BCNP}~\citep{dhir2025meta}, which builds on those of \texttt{CSIvA}~\citep{ke2022learning} and \texttt{AVICI}~\citep{lorch2022amortized}, with the same widths (see \cref{fig:encoder}) but a two-layer perceptron embedding instead of a linear one, and it alternates attention across observations with attention across variables (see \cref{app:arch}) before a cross-attention step pools the observations of each variable into one summary.

\input{figures/omen_encoder.tex}

\paragraph{Embedding.} Each entry \(x^{(n)}_i\) in the dataset, standardized per variable, is embedded into a vector of size \(d_h\) using a two-layer perceptron. Since the subsequent attention mechanism must summarize the observations of each variable into a single token, we prepend a zero vector, referred to as the query vector, to the observations of each variable. This results in a tensor \(Y^{0}\in\R^{(N+1)\times m\times d_h}\).

\paragraph{Transformer layers.} A transformer layer that attends along the observation axis of each variable, with parameters shared across variables, processes \(Y^{0}\). This is followed by a transformer layer that attends across the variables of each observation, with parameters shared across observations. This pair is applied twice, resulting in an encoder with \(R=4\) transformer layers whose output is \(Y^{R}\in\R^{(N+1)\times m\times d_h}\).

\paragraph{Summary representation.} For each variable \(X_i\), the output \(Y^{R}\) contains tokens \(y^{R}_{n,i}\in\R^{d_h}\) corresponding to its observations \(n=1,\dots,N\) along with the token at its query position, which we index as \(y^{R}_{0,i}\in\R^{d_h}\). A final cross-attention step uses the observation tokens of \(X_i\) as keys and values, and \(y^{R}_{0,i}\) as the query. The result is the node representation \(h_i\in\R^{d_h}\), and stacking \(h_1,\dots,h_m\) as rows gives the matrix \(H=\Enc_\phi(\D)\in\R^{m\times d_h}\).

The transformer layers use no positional encoding along the observation axis, and the cross-attention pools over the observations, making \(H\) invariant to permutations of the observations. The variables interact solely through self-attention, so \(H\) is also equivariant to permutations of the variables \citep{lee2019set}. No parameter of the encoder has a shape that depends on \(N\) or \(m\), allowing the network to accept any number of observations and variables.

\subsubsection{Node-Placement Decoder}
\label{sec:family}

To match the form of Eq.~\ref{eq:fk} and Eq.~\ref{eq:fkjoint}, the decoder conditions each choice on the nodes already placed, and on them only as a set, not on the order in which they were placed or on the edges already drawn among them. \omen{} thus builds a sample in \(m\) steps. At step \(t\), it selects the next node \(\pi_t\) from the unplaced nodes, then chooses the parents of \(\pi_t\) from the placed nodes, with both selections using the dataset and the placed set \(U_t\). The decoder receives the node representations \(H\) from \cref{sec:encoder} along with a placed set \(U\), and outputs set-conditioned representations \(Z(U)=\Dec_\phi(H,U)\in\R^{m\times d_h}\) with rows \(z_i(U)\) (see \cref{fig:decoder}):
\begin{equation}
\label{eq:decoder}
Z(U)=\mathrm{LN}\bigl(\mathrm{TB}'_{4}\circ\cdots\circ\mathrm{TB}'_{1}(H_U)\bigr),\qquad (H_U)_i=h_i+\ind\{i\in U\}\,e_{\mathrm{in}}+\ind\{i\notin U\}\,e_{\mathrm{out}},
\end{equation}
where \(e_{\mathrm{in}},e_{\mathrm{out}}\in\R^{d_h}\) are learned embeddings indicating whether a node is placed or unplaced, \(\mathrm{TB}'_1,\dots,\mathrm{TB}'_4\) are transformer blocks attending over the variables, and \(\mathrm{LN}\) denotes layer normalization \citep{ba2016layer}. The placed set influences the model solely through these two embeddings, and the blocks use no positional encoding, so \(Z(U)\) treats \(U\) purely as a set and remains equivariant to any relabelling of the nodes. These two selections define a distribution over pairs consisting of an order and a graph:
\begin{equation}
\label{eq:family}
q_\phi(\pi,A\mid\D)=\prod_{t=1}^{m}q_\phi\bigl(\pi_t\mid U_t,\D\bigr)\,q_\phi\bigl(\pa(\pi_t)\mid U_t,\pi_t,\D\bigr)\,\ind\{A=A\odot M(\pi)\}.
\end{equation}
Its marginal over graphs is \(q_\phi(A\mid\D)=\sum_{\pi\in\Lin(A)}q_\phi(\pi,A\mid\D)\). The indicator equals zero unless every edge points from an earlier node to a later node in \(\pi\), so each sampled graph is a DAG with \(\pi\) as a topological order (see Proposition~\ref{prop:acyclic} in \cref{app:proofs}).
\input{figures/omen_decoder.tex}

\subsubsection{Order Head and Parent-Set Head}
\label{sec:heads}

Eq.~\ref{eq:family} leaves two conditionals to specify: which unplaced node comes next, and which placed nodes become its parents. The order head applies a softmax to the scores of the unplaced nodes, computed by a scoring function \(g_\phi:\R^{d_h}\to\R\):
\begin{equation}
\label{eq:orderhead}
q_\phi\bigl(\pi_t=i\mid U,\D\bigr)=\frac{\exp g_\phi\bigl(z_i(U)\bigr)}{\sum_{k\notin U}\exp g_\phi\bigl(z_k(U)\bigr)},\qquad i\notin U.
\end{equation}
A single product of Bernoulli distributions cannot capture a distribution over parent sets in which the presence of one edge influences the probability of another. Thus, for the chosen node \(i\), the parent-set head is a mixture of \(C\) products of Bernoulli distributions over the placed nodes. With \(z_j=z_j(U)\), it is
\begin{equation}
\label{eq:parenthead}
q_\phi\bigl(S\mid U,i,\D\bigr)=\sum_{c=1}^{C}\alpha_{\phi,c}(z_i)\prod_{j\in U}\Bernoulli\Bigl(\ind\{j\in S\}\ \Big|\ \sigmoid\bigl(\ell_{\phi,c}(z_j,z_i)\bigr)\Bigr),\qquad S\subseteq U,
\end{equation}
where \(\ell_{\phi,c}:\R^{d_h}\times\R^{d_h}\to\R\) is the edge logit of component \(c\), \(\sigmoid(x)=1/(1+e^{-x})\), and the mixture weights satisfy \(\alpha_{\phi,c}\ge0\) and \(\sum_{c=1}^{C}\alpha_{\phi,c}=1\). The mixture over \(c\) couples the edges of one parent set, and both heads use the history only through \(U_t\), as the factors of Eq.~\ref{eq:fkjoint} do.
Each factor is a normalized categorical mass or a normalized mixture of products of Bernoulli masses, so each sampled pair comes with the exact value of \(\log q_\phi(\pi,A\mid\D)\).
The parent-set head allows \omen{} to represent posteriors in which the edges into a node remain correlated given the order, which a decoder that draws edges independently given the order cannot achieve. 
The decoder of \texttt{BCNP}~\citep{dhir2025meta} draws the entries of its lower-triangular edge matrix as independent Bernoulli variables whose probabilities depend on the dataset but not on the sampled order.
For any order distribution, if a decoder draws the edges independently given the order, with probabilities that do not depend on the order and are symmetric in each pair of variables, then the skeleton \(\bar A_{ij}=A_{ij}\vee A_{ji}\), \(i<j\), of its samples consists of independent pair indicators and is independent of the order (see Proposition~\ref{prop:skeleton} in \cref{app:proofs}).

\subsubsection{Training with the Exact Joint Likelihood}
\label{sec:training}

Eq.~\ref{eq:np} uses only the graph and the dataset of each simulated pair, so a decoder with a latent order must sum over \(\Lin(A)\) to evaluate it. In contrast, the simulators described in \cref{sec:prelim} sample an order before sampling a graph, so each training example can keep the order that generated its graph at no additional cost. Let \(p(\pi,A,\D)\) denote the joint distribution of the simulator, where \(\D\) depends on \((\pi,A)\) only through \(A\). We train \omen{} by minimizing the expected exact joint negative log-likelihood
\begin{equation}
\label{eq:joint}
\mathcal{J}(\phi)=\E_{p(\pi,A,\D)}\bigl[-\log q_\phi(\pi,A\mid\D)\bigr].
\end{equation}
For each training example, this loss is the negative sum of \(m\) categorical and \(m\) mixture-of-Bernoulli log-masses, and teacher forcing computes it with one evaluation of the decoder for each placed set \(U_1,\dots,U_m\), which can be run in parallel, without Gumbel noise, Sinkhorn iterations, or straight-through gradients. Up to an additive constant that does not depend on \(\phi\), it is the negative of the order-augmented variational lower bound on the graph log-likelihood that \citet{chen2021order} use for graph generation, with their learned variational distribution over orders replaced by the fixed conditional distribution \(p(\pi\mid A)\) of the simulator.
Like \texttt{AVICI} \citep{lorch2022amortized} and \texttt{CSIvA} \citep{ke2022learning}, \omen{} is trained with an exact likelihood, but its likelihood is that of the graph jointly with its order rather than of the graph alone. Since the model \(q_\phi\) is positive on each consistent pair, the chain rule and the log-sum inequality give (see Proposition~\ref{prop:objective})
\begin{equation}
\label{eq:bound}
\scalebox{0.94}{$
\E_{p(\D)}\Bigl[\KL\bigl(p(A\mid\D)\,\|\,q_\phi(A\mid\D)\bigr)\Bigr]
\le\E_{p(\D)}\Bigl[\KL\bigl(p(\pi,A\mid\D)\,\|\,q_\phi(\pi,A\mid\D)\bigr)\Bigr]
=\mathcal{J}(\phi)-\mathcal{J}^\star.
$}
\end{equation}
Here \(\mathcal{J}^\star=\E_{p(\pi,A,\D)}\bigl[-\log p(\pi,A\mid\D)\bigr]\) is the conditional entropy of the order and graph of the simulator given the dataset, and it does not depend on \(\phi\). A model with \(\mathcal{J}(\phi)=\mathcal{J}^\star\) therefore recovers the graph posterior \(p(A\mid\D)\) for almost every dataset under \(p(\D)\), and a minimizer of \(\mathcal{J}\) over a family that contains \(p(\pi,A\mid\D)\) is such a model.

\paragraph{Sampling.} At test time, \omen{} encodes the dataset once and then runs the \(m\) placement steps for each sample from its approximate posterior. Each step draws \(\pi_t\) from Eq.~\ref{eq:orderhead}, then a mixture component and the parent set from Eq.~\ref{eq:parenthead}, and adds the two log-masses to the running log-probability (Algorithm~\ref{alg:sample} in \cref{app:pseudo_code}). The parent-set log-mass is that of the full mixture of Eq.~\ref{eq:parenthead}, summed over all \(C\) components rather than evaluated at the sampled component alone. Each run of the sampler therefore returns a graph, its order, and their exact joint log-probability.

\section{Results and Discussion}
\label{sec:results}

Through our numerical experiments, we aim to answer the following questions: (i) how close do the samples of \omen{} come to an exact posterior over DAGs (\cref{sec:res-exact})? (ii) how does \omen{} compare with existing state-of-art Bayesian methods on in-distribution synthetic data (\cref{sec:res-indist}) and under distribution shift (\cref{sec:res-shift})? (iii) how well does it perform on real data (\cref{sec:res-sachs})? (iv) finally, which of its components matter (\cref{sec:res-ablation}), and what's the inference cost (\cref{sec:res-cost})? 

\subsection{Experimental Setup}
\label{sec:setup}

\paragraph{Baselines.} Since \omen{} approximates a Bayesian posterior over DAGs, we focus our evaluation on Bayesian methods for DAG learning. We compare with two meta-learned posteriors, \texttt{BCNP}~\citep{dhir2025meta} and \texttt{AVICI}~\citep{lorch2022amortized}, and with five methods that fit an approximate posterior separately to each dataset, \texttt{SVI-DAG}~\citep{zinage2026svidag}, \texttt{BayesDAG}~\citep{annadani2024bayesdag}, \texttt{DDS}~\citep{charpentier2021differentiable}, \texttt{BCD Nets}~\citep{cundy2021bcd}, and \texttt{DiBS}~\citep{lorch2021dibs}. \cref{app:baselines} compares Bayesian and single-graph methods and explains why we do not benchmark single-graph methods, \texttt{CSIvA}~\citep{ke2022learning}, or \texttt{ProDAG}~\citep{thompson2025prodag}.

\paragraph{Datasets.}
\label{sec:data}
The in-distribution synthetic datasets are drawn from linear-Gaussian and nonlinear structural equation models on ER DAGs with \(m=25\) nodes and \(s=40\) edges, at various numbers of observations \(N\). The meta-training simulator uses the same generator with between \(m\) and \(2m\) edges. The six distribution shift conditions each change one aspect of the data at \(N\in\{100,1000\}\): scale-free (SF) graphs, dense graphs with \(3m\) edges, Gaussian-process (GP) mechanisms, nonlinear data for the models trained on linear data, Gumbel noise, and a larger number of variables, \(m=50\). The real dataset is the protein signalling data of \citet{sachs2005causal}.
The enumerable benchmark samples a conjugate linear-Gaussian model on \(m=5\) variables (see \cref{app:exact}), so its posterior over all DAGs can be computed exactly by enumeration. \cref{app:datasets} explains how these datasets were selected and adds the semi-synthetic SynTReN benchmark~\citep{van2006syntren} used by \texttt{BCNP}~\citep{dhir2025meta}, and Appendix~\ref{app:full-results} provides the full results.

\paragraph{Metrics.} On the enumerable benchmark, we measure the total variation distance (\(\downarrow\)) between the empirical distribution of the samples and the exact posterior, both over DAGs and over Markov equivalence classes. Elsewhere, we report the Brier score (\(\downarrow\)) and the area under the receiver operating characteristic curve (AUROC, \(\uparrow\)) of the posterior edge marginals, the expected structural Hamming distance (E-SHD, \(\downarrow\)), the expected F1 score (E-F1, \(\uparrow\)), and the log-probability of the reference graph under the posterior edge marginals (\(\uparrow\)). The rationale for selecting these metrics is provided in \cref{app:metrics}. Linear-Gaussian data with unconstrained noise variances identify a graph only up to its MEC~\citep{verma1990equivalence,chickering2002learning}, so we score them using completed partially directed acyclic graphs (CPDAGs) and all others using DAGs.

\paragraph{Meta-training.}
\label{sec:impl}
\label{sec:cost}
\omen{}, \texttt{BCNP} and \texttt{AVICI} are trained using the same meta-training datasets. For each class (linear or nonlinear) at \(m=25\), the files contain 500,000 simulated datasets, each with 1,000 observations. All three trainers use a batch size of 32 and 31,250 steps, which amounts to two passes over the datasets, and each training step draws the number of observations \(N\) of its datasets from \(\Uniform\{10,\ldots,1000\}\). The trainers of \omen{} and \texttt{BCNP} follow the training setup of \texttt{BCNP}~\citep{dhir2025meta} with a learning rate of \(10^{-4}\), except that we use the AdamW optimizer~\citep{loshchilov2019decoupled} in place of Adam~\citep{kingma2014adam}, while \texttt{AVICI} keeps its own architecture, optimizer and acyclicity penalty. \omen{} adopts the layer sizes of the \texttt{BCNP} architecture (four encoder and four decoder attention layers of width 512 with eight heads) and uses \(C=4\) parent-set components. Each meta-learner corresponds to a single training run, so error bars are computed over evaluation datasets. Every method outputs \(N_e=1000\) binary graph samples per dataset (20,000 on the enumerable benchmark). 

\subsection{Accuracy to an Exact Posterior}
\label{sec:res-exact}

\begin{figure}[htbp]
\centering
\IfFileExists{figures/exact_benchmark.pdf}{\includegraphics[width=0.85\textwidth]{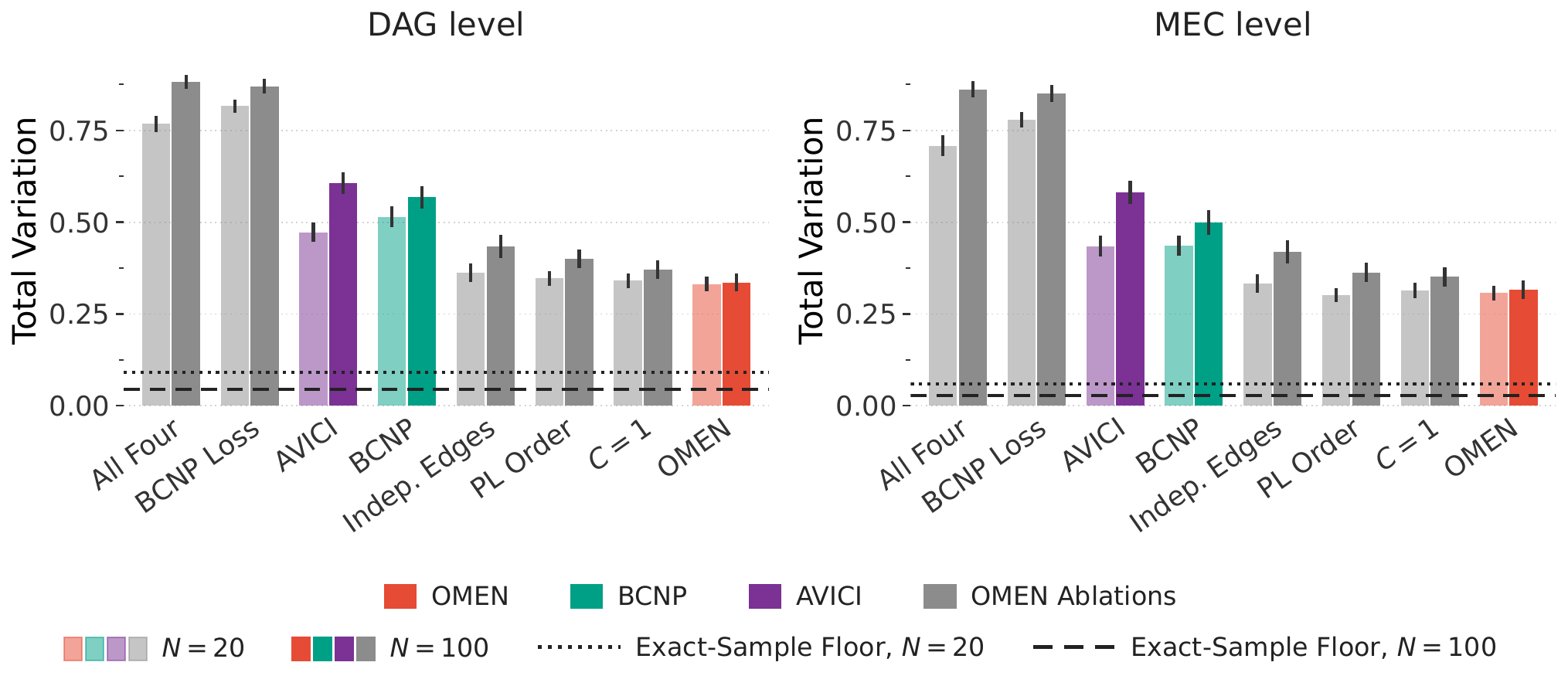}}{\fbox{\rule{0pt}{3cm}\rule{0.95\textwidth}{0pt}}}
\caption{Total variation to exact posterior over DAGs (left) and MEC (right) on enumerable benchmark (\(m=5\), 20,000 samples, 50 datasets per \(N\)). Grey bars are ablations of \omen{}. Error bars are \(\pm 1\) standard error.}
\label{fig:exact}
\end{figure}

\paragraph{\omen{} vs.\ \texttt{BCNP} and \texttt{AVICI}.} We first test whether \omen{} recovers the posterior itself rather than a single true graph, which is the property it is built for. We use linear-Gaussian data on \(m=5\) variables, for which the exact posterior over all 29,281 DAGs can be computed by enumeration (\cref{app:exact}), and train the three meta-learners on the same simulated datasets. \cref{fig:exact} reports the DAG-level total variation distance to the exact posterior over 50 test datasets per sample size. \omen{} is the closest at both sample sizes, with 0.332 and 0.336 at \(N=20\) and \(N=100\), against 0.515 and 0.568 for \texttt{BCNP} and 0.472 and 0.606 for \texttt{AVICI}. The Monte Carlo floor in \cref{fig:exact} is the total variation of an equal number of exact posterior samples, 0.091 and 0.044, so it is the value that a perfect sampler would attain.
The differences come from how each model couples the edges. \texttt{BCNP} draws its edges independently of the sampled order, which by Proposition~\ref{prop:skeleton} leaves the edges of its skeleton independent, while the parent-set head of \omen{} conditions each node's parents on the nodes already placed. \texttt{AVICI} draws every edge independently, so 19\% and 24\% of its probability falls on cyclic graphs at \(N=20\) and \(N=100\), and we keep only its acyclic samples. Its edge marginals are nonetheless nearly as accurate as those of \omen{}: their absolute error, averaged over the 20 ordered pairs of variables, is 0.049 and 0.067, against 0.038 and 0.043 for \omen{} and 0.083 and 0.092 for \texttt{BCNP}. The gap of \texttt{AVICI} in total variation therefore comes mainly from ignoring the dependence between edges, which a product of independent edges cannot represent.

\paragraph{Contribution of each component.} The grey bars in \cref{fig:exact} replace one component of \omen{} at a time. Training on the exact joint likelihood gives the largest gain: with the training loss of \texttt{BCNP} instead, the total variation at \(N=100\) is 0.87 rather than 0.336. Order-dependent edges (0.43 with order-independent edges) and the set-conditioned order head (0.40 with a Plackett--Luce order) give smaller gains, while the mixture of parent-set components (0.37 with a single component) has a minor effect. \cref{sec:res-ablation} reports the same ablations on linear data at \(m=25\).

\subsection{In-Distribution Synthetic Data}
\label{sec:res-indist}

\begin{figure}[htbp]
\centering
\includegraphics[width=0.95\linewidth]{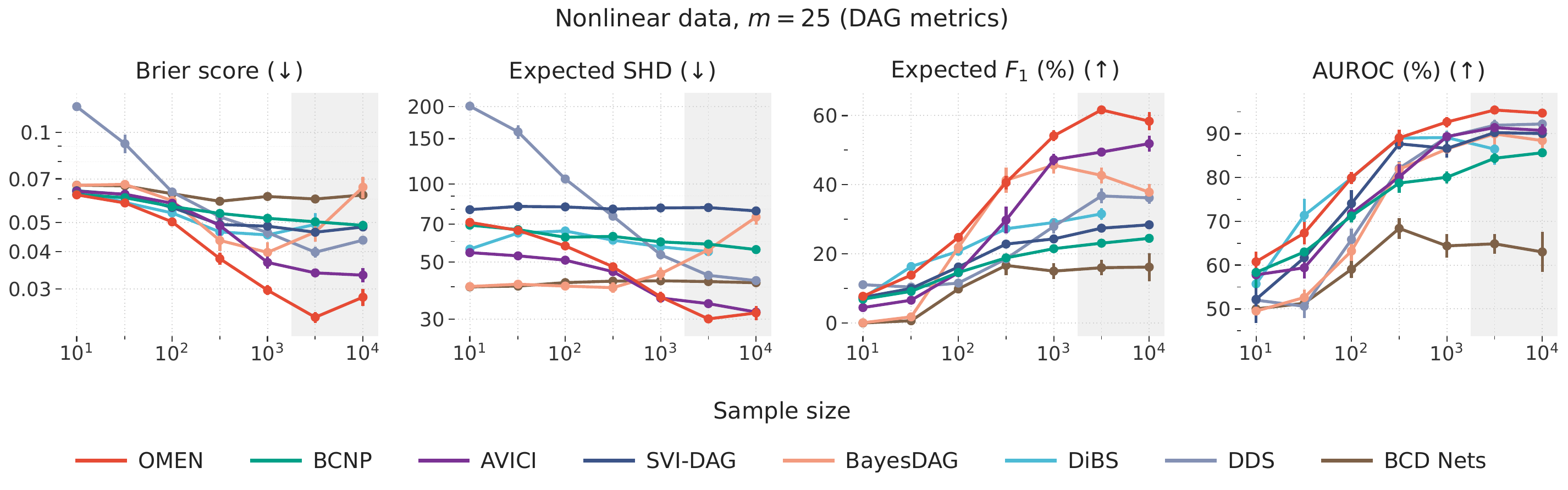}
\caption{Results on data from nonlinear ER DAGs with \(m=25\) nodes and \(s=40\) edges under Gaussian noise, with DAG metrics. Each point is sample mean, and error bars are \(\pm 1\) standard error over five datasets. The grey band marks sample sizes beyond the meta-training range. }
\label{fig:nonlinear}
\end{figure}

\paragraph{Nonlinear data.} Figure \ref{fig:nonlinear} presents results on datasets generated from nonlinear structural equation models on ER DAGs with \(m=25\) nodes and \(s=40\) edges across increasing sample sizes. In this setting, underlying DAG is identifiable, and all metrics are therefore evaluated at DAG level. \omen{} attains the lowest Brier score at every sample size and highest AUROC at most sample sizes, and its expected F1 score is highest from \(N=1000\) onward. At small sample sizes, methods that return sparse graphs attain a lower expected SHD, but from \(N=1000\) \omen{} is best on every metric, except that at \(N=1000\) the expected SHD of \texttt{AVICI} is lower by 0.4, within one standard error. This advantage persists beyond meta-training range. Among the other meta-learned posteriors, \texttt{AVICI} ranks second in Brier score from \(N=1000\) onward, and \texttt{BCNP} falls behind both. Table \ref{tab:full-nl-er-p25} in appendix lists all metrics for every method and sample size.

\begin{figure}[htbp]
\centering
\includegraphics[width=0.95\linewidth]{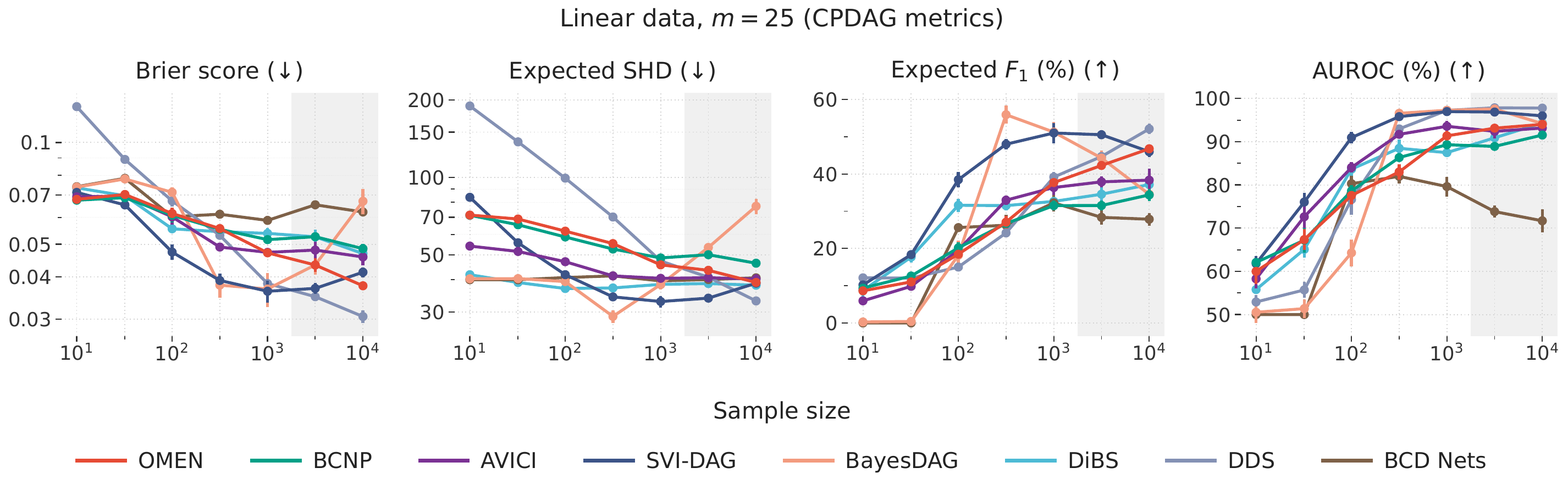}
\caption{Results on data from linear ER DAGs with \(m=25\) nodes and \(s=40\) edges under Gaussian noise, with CPDAG metrics. Each point is sample mean, and error bars are \(\pm 1\) standard error over five datasets. The grey band marks sample sizes beyond the meta-training range. }
\label{fig:linear}
\end{figure}

\paragraph{Linear data.} Figure \ref{fig:linear} presents results on datasets generated from linear Gaussian structural equation models on ER DAGs with \(m=25\) nodes and \(s=40\) edges across increasing sample sizes. Since a linear-Gaussian model with unequal noise variances is identifiable only up to its MEC, all metrics are evaluated at the CPDAG level. On this data, several baselines attain lower Brier scores and higher expected F1 scores than \omen{} across most sample sizes. \omen{} closes much of this gap at large sample sizes and ranks second only to \texttt{DDS} in Brier score, expected F1 score and edge log-probability at \(N=10,000\), beyond its meta-training range. It is fourth in expected SHD and fifth in AUROC. \texttt{AVICI} attains a lower Brier score than \omen{} from \(N=32\) to \(N=316\) and the second-highest AUROC at \(N=32\) and \(N=100\), but \omen{} has the lower Brier score from \(N=1000\) onward. Table \ref{tab:full-lin-er-p25} in appendix lists all metrics for every method and sample size.

\subsection{Robustness to Distribution Shift} 
\label{sec:res-shift}

\begin{table}[H]
\centering
\scriptsize
\setlength{\tabcolsep}{3pt}
\caption{\small Brier scores (\(\downarrow\)) at \(N=1000\) under distribution shifts, as the mean over five datasets. Columns are grouped by the models that we apply: ER is in distribution, SF has scale-free graphs, dense has \(3m\) edges, Gumbel has Gumbel noise, \(m{=}50\) doubles the number of variables, nonlin.\ data gives nonlinear data to the linear models, and GP has Gaussian-process mechanisms. The ER, SF, dense and \(m{=}50\) columns of the linear group use CPDAG metrics. All other columns use DAG metrics. The last row is the reference.} Bold marks the lowest Brier score in each column. A dash marks a setting in which the method cannot run (\cref{fn:bcnp-m50}).
\label{tab:shift}
\input{tables/shift.tex}

\end{table}

Table \ref{tab:shift} reports Brier scores under six distribution shifts, each of which changes one aspect of the data: graph family, edge density, mechanism class, noise distribution or number of variables (all metrics at \(N\in\{100,1000\}\) are in \cref{tab:full-lin-sf-p25,tab:full-nl-sf-p25,tab:full-lin-dense-p25,tab:full-nl-dense-p25,tab:full-gp-er-p25,tab:full-nl-on-lin-p25,tab:full-lin-gumbel-p25,tab:full-lin-er-p50-from25} in \cref{app:full-results}).
\omen{} keeps its ranking under a change of graph structure, and on nonlinear SF and dense graphs it retains the lowest Brier score, as it does in distribution.
A change of mechanism class moves the data outside the function class of the meta-training simulator and costs \omen{} this lead. At \(N=1000\), \texttt{BayesDAG} overtakes it on GP data, and \texttt{SVI-DAG}, \texttt{BayesDAG} and \texttt{DDS} remain ahead of it when the linear models receive nonlinear data. These three methods fit their model to each dataset by optimization or sampling, and under the shifts of the linear group they keep the advantage that they have in distribution. This includes graphs with 50 variables, twice the dimension at which \omen{} was meta-trained. In every column that \texttt{BCNP} can run,\footnote{\label{fn:bcnp-m50}\texttt{BCNP} has no entry at \(m{=}50\) because its architecture fixes the number of variables at meta-training.} \omen{} attains a lower Brier score than \texttt{BCNP}. Against \texttt{AVICI}, \omen{} has the lower Brier score in seven columns and the same score in two, the ER and Gumbel columns of the linear group, while at \(m=50\) \texttt{AVICI} is ahead with 0.031 against 0.034.

\subsection{Transfer to Real Data} 
\label{sec:res-sachs}

The flow cytometry dataset of \citet{sachs2005causal} is a standard benchmark for causal discovery.
Table~\ref{tab:sachs} reports the performance on its eight evaluation partitions under DAG metrics. \texttt{AVICI} ranks the true edges best, with an AUROC of 0.719, and \omen{} follows with 0.639, while the AUROC of every other method stays between 0.50 and 0.55, close to that of a random ranking. On the remaining metrics no single method dominates: \texttt{BCNP} attains the lowest Brier score, \texttt{AVICI} the lowest expected SHD, closely followed by \texttt{BayesDAG}, and \texttt{SVI-DAG} the highest expected F1 score, while \omen{} remains competitive with the baselines.
On the semi-synthetic SynTReN gene expression data that \texttt{BCNP} reports (\cref{app:datasets}), \omen{} improves on \texttt{BCNP} in every metric and has the highest expected F1 score, its AUROC is within 0.01 of the best, and \texttt{AVICI} attains the lowest Brier score (\cref{tab:syntren}).

\input{tables/sachs.tex}

\subsection{Ablation of the Four Components} 
\label{sec:res-ablation}

\input{tables/ablations.tex}

Each ablation replaces one component of \omen{} and asks whether that component matters. We ran them on the enumerable benchmark (\cref{fig:exact}), where the reference is the exact posterior, and on linear data at \(m=25\) (\cref{tab:ablation-p25}), where the reference is the true graph.

\subsection{Inference Time per Dataset} 
\label{sec:res-cost}

\makeatletter
\input{tables/cost.tex}

\makeatother
A meta-learned posterior pays its cost once at training time. At \(m=25\) and \(N=1000\), \omen{} returns 1000 samples in 25 seconds on both classes (\cref{tab:cost}), roughly 10 to 50 times faster than \texttt{SVI-DAG}, \texttt{BayesDAG}, \texttt{DDS} and \texttt{BCD} Nets, which fit a new approximation for every dataset. Only \texttt{DiBS} on linear data (22 seconds) is comparable, and it needs 590 seconds on nonlinear data. The other two meta-learned posteriors are faster still, \texttt{AVICI} with 8 seconds on both classes and \texttt{BCNP} with 13 and 4 seconds, because they draw all edges of a sample in parallel, while \omen{} runs \(m\) sequential placement steps per sample. 

\section{Conclusion}
\label{sec:conclusion}

We introduced \omen{}, a meta-learned posterior over DAGs trained on the exact joint likelihood of order and graph. Exact training removes the need to approximate over orders and is the main source of \omen{}'s accuracy against the exact posterior. \omen{} performs best on nonlinear data, but several per-dataset methods remain stronger on linear data and under some distribution shifts. Future work includes broader training simulators and using the exact probabilities to reweight samples toward the true posterior.

\begin{ack}
The authors gratefully acknowledge the MIT Office of Research Computing and Data for supplying high-performance computing resources that supported this work. Large language models were utilized to assist with language refinement and grammar verification. The authors have reviewed and revised the content thoroughly and accept full responsibility for the publication.
\end{ack}

\bibliographystyle{plainnat}
\bibliography{references}

\newpage
\appendix
\numberwithin{equation}{section}
\numberwithin{figure}{section}
\numberwithin{table}{section}

\startcontents[appendices]
\phantomsection

\section*{Table of Contents for Appendix}
\printcontents[appendices]{}{1}{}
\newpage

{\LARGE \textbf{Appendix}}

This appendix includes additional details for the paper, ``\texttt{OMEN}: An Order-Modular Approach to Meta-Learned Bayesian Causal Discovery".

\section{Pseudo Code and Computational Complexity}
\label{app:pseudo_code}
\label{sec:arch}

Algorithm~\ref{alg:sample} draws \(N_e\) posterior samples from \omen{} for one dataset. 
The encoder runs once, after which the decoder places one node per step in each sample while accumulating each sample’s joint log-probability. 
The rest of this section counts the cost of each component and shows that the encoder, not the decoder and its heads, dominates training once the dataset has at least as many samples as variables.

\begin{algorithm}[H]
\caption{\omen{} Algorithm}
\label{alg:sample}
\begin{algorithmic}[1]
\Require Dataset \(\D\) with \(m\) variables; encoder \(\Enc_\phi\); decoder \(\Dec_\phi\); order score \(g_\phi\); mixture weights \(\alpha_{\phi,c}\); edge logits \(\ell_{\phi,c}\); number of components \(C\); number of posterior samples \(N_e\)
\Ensure Posterior graphs \(\{A^{(k)}\}_{k=1}^{N_e}\), their orders \(\{\pi^{(k)}\}_{k=1}^{N_e}\) and joint log-probabilities \(\{\Gamma^{(k)}\}_{k=1}^{N_e}\)
\State \textbf{Initialize} \(U_1^{(k)}\gets\emptyset\), \(A^{(k)}\gets 0_{m\times m}\) and \(\Gamma^{(k)}\gets 0\) for \(k=1,\dots,N_e\)
\State \textbf{Encode the dataset once}
\State Compute \(H\gets\Enc_\phi(\D)\).
\For{\(t=1,\dots,m\)}
    \State \textbf{Place node at position \(t\) and select its parents in each sample}
    \For{\(k=1,\dots,N_e\)}
        \State Compute \(Z(U_t^{(k)})\gets\Dec_\phi(H,U_t^{(k)})\) with \(z^{(k)}_{t,j}\gets z_j(U_t^{(k)})\), \(j=1,\dots,m\).
        \Comment{Eq.~\ref{eq:decoder}}
        \State Sample \(\pi_t^{(k)}\sim q_\phi(\pi_t\mid U_t^{(k)},\D)\) over the unplaced nodes \(i\notin U_t^{(k)}\).
        \Comment{Eq.~\ref{eq:orderhead}}
        \State Sample \(c_t^{(k)}\sim\mathrm{Categorical}\bigl(\alpha_{\phi,1}(z^{(k)}_{t,\pi_t^{(k)}}),\dots,\alpha_{\phi,C}(z^{(k)}_{t,\pi_t^{(k)}})\bigr)\).
        \Comment{Eq.~\ref{eq:parenthead}}
        \State Sample \(b_{t,j}^{(k)}\sim\Bernoulli\Bigl(\sigmoid\bigl(\ell_{\phi,c_t^{(k)}}(z^{(k)}_{t,j},z^{(k)}_{t,\pi_t^{(k)}})\bigr)\Bigr)\) for \(j\in U_t^{(k)}\).
        \Comment{Eq.~\ref{eq:parenthead}}
        \State Set \(S_t^{(k)}\gets\{j\in U_t^{(k)}: b_{t,j}^{(k)}=1\}\).
        \State Set \(A^{(k)}_{\pi_t^{(k)}j}\gets\ind\{j\in S_t^{(k)}\}\) for \(j\in U_t^{(k)}\).
        \State Compute the mass \(q_t^{(k)}=q_\phi\bigl(S_t^{(k)}\mid U_t^{(k)},\pi_t^{(k)},\D\bigr)\) of the sampled parent set, summed over all \(C\) components and not only the sampled \(c_t^{(k)}\) (Eq.~\ref{eq:parenthead}):
        \[
        q_t^{(k)}\gets\sum_{c=1}^{C}\alpha_{\phi,c}\bigl(z^{(k)}_{t,\pi_t^{(k)}}\bigr)\prod_{j\in U_t^{(k)}}\Bernoulli\Bigl(b^{(k)}_{t,j}\ \Big|\ \sigmoid\bigl(\ell_{\phi,c}(z^{(k)}_{t,j},z^{(k)}_{t,\pi_t^{(k)}})\bigr)\Bigr).
        \]
        \State Update the joint log-probability once per step \(t\):
        \[
        \Gamma^{(k)}\gets\Gamma^{(k)}+\log q_\phi\bigl(\pi_t=\pi_t^{(k)}\mid U_t^{(k)},\D\bigr)+\log q_t^{(k)}.
        \]
        \State Set \(U_{t+1}^{(k)}\gets U_t^{(k)}\cup\{\pi_t^{(k)}\}\).
    \EndFor
\EndFor
\State \Return \(\{A^{(k)}\}_{k=1}^{N_e}\), \(\{\pi^{(k)}\}_{k=1}^{N_e}\), \(\{\Gamma^{(k)}\}_{k=1}^{N_e}\).
\end{algorithmic}
\end{algorithm}

\paragraph{Cost of a block.} With \(n_ad_k=d_h\) and \(d_{\mathrm{ff}}=2d_h\), a block \(\mathrm{TB}\) of Eq.~\ref{eq:tb} on \(T\) tokens costs \(\mathcal{O}(T^2d_h+Td_h^2)\), where the first term comes from the attention weights and the second from the projections and the feed-forward layer. 

\paragraph{Encoder.} Each encoder layer attends either across the \(N+1\) tokens of each of the \(m\) variables or across the \(m\) tokens of each of the \(N+1\) observations. Adding the embedding and the summary cross-attention of Eq.~\ref{eq:tbx}, the encoder costs \(\mathcal{O}\bigl(R(mN^2d_h+Nm^2d_h+Nmd_h^2)\bigr)\) per dataset.

\paragraph{Decoder and heads.} A decoder call applies four blocks to \(m\) tokens and costs \(\mathcal{O}(m^2d_h+md_h^2)\), which does not depend on \(N\) because \(H\) has no sample axis. The order head applies \(g_\phi\) to the \(m\) rows of \(Z(U)\) at cost \(\mathcal{O}(md_h^2)\). The parent-set head maps the rows to \(C\) query and key vectors of width \(d_k\) at cost \(\mathcal{O}(Cmd_hd_k)\), which is at most \(\mathcal{O}(md_h^2)\) since \(Cd_k\le d_h\), and it evaluates the edge logits of Eq.~\ref{eq:parenthead} at cost \(\mathcal{O}(Cmd_k)\). One placement step thus costs \(\mathcal{O}(m^2d_h+md_h^2)\), the same order as the decoder call alone.

\paragraph{Training.} Teacher forcing evaluates \(Z(U_t)\) for all \(t\) in one batched call at cost \(\mathcal{O}(m^3d_h+m^2d_h^2)\) per dataset, and the backward pass has the same order. The encoder therefore dominates training whenever \(N\ge m\).

\paragraph{Sampling.} Since \(U_{t+1}\) depends on \(\pi_t\), the \(m\) steps of Algorithm~\ref{alg:sample} run in sequence while the \(N_e\) samples run in parallel. Sampling thus costs \(\mathcal{O}\bigl(R(mN^2d_h+Nm^2d_h+Nmd_h^2)+N_e(m^3d_h+m^2d_h^2)\bigr)\) per dataset, with \(m\) sequential decoder calls, and the encoder term is paid once however many graphs are drawn.

\paragraph{What the cost does not include.} Neither training nor sampling uses a Sinkhorn operator or a Hungarian solve, so no step scales with an iterative matching over permutations. No layer of the encoder or the decoder has a positional vector over node indices, and one network therefore accepts any number of variables.

\section{Supporting Statements and Proofs}
\label{app:proofs}
Throughout this appendix, $\rank_\pi(i)$ denotes the position of node $i$ in the order $\pi$, that is, $\rank_\pi(i)=t$ exactly when $\pi_t=i$. With this notation, $M(\pi)_{ij}=1$ exactly when $\rank_\pi(j)<\rank_\pi(i)$.

\begin{proposition}[Acyclicity]
\label{prop:acyclic}
Let $q_\phi$ be the family in Eq.~\ref{eq:family}. Then each pair $(\pi,A)$ in the support of $q_\phi$ satisfies $A=A\odot M(\pi)$, so each sampled $A$ is a DAG and $\pi$ is a topological order of it. In particular, the sampler that draws the parents of $\pi_t$ only among the nodes of $U_t$ never produces a directed cycle.
\end{proposition}
\begin{proof}
The indicator in Eq.~\ref{eq:family} is zero unless $A=A\odot M(\pi)$, so each edge $X_j\to X_i$ of a pair in the support satisfies
$$
\rank_\pi(j)<\rank_\pi(i).
$$

\noindent Consider a directed path $X_{v_0}\to X_{v_1}\to\cdots\to X_{v_r}$ of $A$. By induction on $r$, the rank increases strictly along the path:
\[
\rank_\pi(v_0)<\rank_\pi(v_1)<\cdots<\rank_\pi(v_r).
\]
A directed cycle is a path with $v_r=v_0$ and $r\ge1$, for which this chain would give $\rank_\pi(v_0)<\rank_\pi(v_0)$, and $A$ therefore has no directed cycle. The same induction shows that each path of $A$ goes from an earlier to a later position of $\pi$, which makes $\pi$ a topological order of $A$. The sampler realizes the indicator because it draws the parents of $\pi_t$ only among the nodes of $U_t$, so acyclicity holds by construction for every sample of $q_\phi$.
\end{proof}

\begin{proposition}[Order-independent edges give a product skeleton]
\label{prop:skeleton}
Let $\pi$ have any distribution and let the free edge matrix $\tilde A\in\{0,1\}^{m\times m}$ have independent off-diagonal entries, independent of $\pi$, with $\tilde A_{ij}\sim\mathrm{Bernoulli}(p_{ij})$ and $p_{ij}=p_{ji}$. Let's define $A=\tilde A\odot M(\pi)$ and the skeleton indicators $\bar A_{ij}=A_{ij}\vee A_{ji}$ for $i<j$. Then, conditionally on each order $\pi$, the indicators $\bar A_{ij}$ are independent with $\mathbb P(\bar A_{ij}=1\mid\pi)=p_{ij}$. Hence the skeleton is independent of $\pi$.
\end{proposition}
\begin{proof}
Let's fix an order $\pi$. For $i<j$, exactly one of $\rank_\pi(j)<\rank_\pi(i)$ and $\rank_\pi(i)<\rank_\pi(j)$ holds. We have
$$
\bar A_{ij}=
\begin{cases}
\tilde A_{ij}, & \rank_\pi(j)<\rank_\pi(i),\\
\tilde A_{ji}, & \rank_\pi(i)<\rank_\pi(j).
\end{cases}
$$

\noindent Let $e(i,j)\in\{(i,j),(j,i)\}$ denote the index of the selected entry, so that $\bar A_{ij}=\tilde A_{e(i,j)}$. For a target skeleton $\bar a=(\bar a_{ij})_{i<j}$, the event $\{\bar A=\bar a\}$ constrains only the selected entries, one per unordered pair, and different pairs select different entries. By substituting the product mass of $\tilde A$, we have
\[
\mathbb P(\bar A=\bar a\mid\pi)
=
\sum_{\tilde A:\,\bar A=\bar a}\ \prod_{u\neq v}\mathrm{Bernoulli}(\tilde A_{uv}\mid p_{uv}),
\]
and this sum factorizes over coordinates. An unconstrained coordinate $(u,v)$ contributes $\sum_{b\in\{0,1\}}\mathrm{Bernoulli}(b\mid p_{uv})=1$. The selected coordinate of the pair $\{i,j\}$ contributes $\mathrm{Bernoulli}(\bar a_{ij}\mid p_{e(i,j)})=\mathrm{Bernoulli}(\bar a_{ij}\mid p_{ij})$, because $p_{ij}=p_{ji}$. Therefore
\[
\mathbb P(\bar A=\bar a\mid\pi)
=
\prod_{i<j}\mathrm{Bernoulli}(\bar a_{ij}\mid p_{ij}),
\]
which does not depend on $\pi$. Finally, by the law of total probability,
\[
\mathbb P(\bar A=\bar a)
=
\sum_{\pi}\mathbb P(\pi)\,\mathbb P(\bar A=\bar a\mid\pi)
=
\prod_{i<j}\mathrm{Bernoulli}(\bar a_{ij}\mid p_{ij}).
\]
Thus the skeleton is independent of $\pi$. In the context of our algorithm, this demonstrates that an order-independent edge model places the same law on skeletons however the order is drawn, so the order affects only the orientation of the edges.
\end{proof}

\begin{proposition}[Joint training controls the graph posterior]
\label{prop:objective}
Let $p(\pi,A\mid\D)$ be the simulator posterior over pairs and let $q_\phi(\pi,A\mid\D)>0$ on all consistent pairs. Then the inequality and the equality of Eq.~\ref{eq:bound} hold, with
\begin{equation*}
\mathcal{J}^\star=\E_{p(\pi,A,\D)}\bigl[-\log p(\pi,A\mid\D)\bigr]
\end{equation*}
independent of $\phi$. Moreover, a model with $\mathcal{J}(\phi)=\mathcal{J}^\star$ has graph marginal $q_\phi(A\mid\D)=p(A\mid\D)$ for $p$ almost every $\D$. Specifically, for the pair $(\pi,A)$ sampled by the order head and the parent head, the excess of the joint objective over pairs provides an upper bound for the expected divergence in the graph space $A$.
\end{proposition}
\begin{proof}
Let's fix $\D$ and abbreviate $p(\pi,A)=p(\pi,A\mid\D)$ and $q(\pi,A)=q_\phi(\pi,A\mid\D)$ with graph marginals
\[
p(A)=\sum_{\pi}p(\pi,A),
\qquad
q(A)=\sum_{\pi}q(\pi,A).
\]
Both laws are zero on inconsistent pairs. Also $q>0$ on consistent pairs, because each factor of Eq.~\ref{eq:orderhead} and Eq.~\ref{eq:parenthead} is positive. Thus $q(\pi,A)=0$ implies $p(\pi,A)=0$. We begin by expressing the objective gap as an expectation over $\D$:
\begin{equation*}
\mathcal{J}(\phi)-\mathcal{J}^\star=\E_{p(\D)}\Bigl[\sum_{\pi,A}p(\pi,A)\bigl(\log p(\pi,A)-\log q(\pi,A)\bigr)\Bigr].
\end{equation*}
We then identify the inner sum as a KL divergence, where terms with $p(\pi,A)=0$ are zero:
\begin{equation*}
\mathcal{J}(\phi)-\mathcal{J}^\star=\E_{p(\D)}\bigl[\KL(p\,\|\,q)\bigr].
\end{equation*}
For each graph $A$, the log-sum inequality gives:
\begin{equation*}
p(A)\log\frac{p(A)}{q(A)}\le\sum_{\pi}p(\pi,A)\log\frac{p(\pi,A)}{q(\pi,A)}.
\end{equation*}
This follows from Jensen's inequality for the convex function $x\mapsto x\log x$ on $[0,\infty)$, with weights $q(\pi,A)/q(A)$ at the points $p(\pi,A)/q(\pi,A)$, after we restrict the sums to $q(\pi,A)>0$. This restriction loses nothing, because $p(\pi,A)=0$ wherever $q(\pi,A)=0$. 
For a DAG $A$ the weights are well defined, since $q(A)\ge q(\pi,A)>0$ for every linear extension $\pi\in\Lin(A)$. A graph $A$ with a directed cycle has no consistent pair, so $p(A)=q(A)=0$.
The left hand side is the contribution of $A$ to the marginal divergence $\KL\bigl(p(A)\,\|\,q(A)\bigr)$, and the right hand side is the contribution of $A$ to the joint divergence $\KL(p\,\|\,q)$. By summing over $A$ and taking the expectation over $\D$, we have:
\begin{equation*}
\E_{p(\D)}\Bigl[\KL\bigl(p(A\mid\D)\,\|\,q_\phi(A\mid\D)\bigr)\Bigr]\le\mathcal{J}(\phi)-\mathcal{J}^\star,
\end{equation*}
which establishes Eq.~\ref{eq:bound}. We can observe that if $\mathcal{J}(\phi)=\mathcal{J}^\star$, the expected marginal divergence is at most zero. The Gibbs inequality states that each term is non negative, so $\KL\bigl(p(A\mid\D)\,\|\,q_\phi(A\mid\D)\bigr)=0$ for $p$ almost every $\D$, which is equivalent to the condition that $q_\phi(A\mid\D)=p(A\mid\D)$. In the context of our algorithm, this demonstrates that minimizing the joint objective over pairs $(\pi,A)$ minimizes a conservative upper bound on the divergence between the graph posteriors, even though the order $\pi$ is a latent variable.
\end{proof}

\section{Evaluation Metrics}
\label{app:metrics}

We evaluate the quality of the approximate posterior using five metrics—the Brier score, expected SHD, expected F1 score, AUROC, and edge log-probability—each of which captures a different property of the recovered structure. On the enumerable benchmark we instead report the total variation to the exact posterior, which is defined at the end of this appendix.

\paragraph{Notation.}
Let \(q(A\mid\D)\) be the approximate posterior over graphs, each represented by its adjacency matrix, and let \(A^{\GT}\) be the adjacency matrix of the ground truth graph, where the entry \(A^{\GT}_{ij}\) is 1 if the graph contains the edge \(X_j\to X_i\) and 0 otherwise. For each dataset, we draw \(N_e\) posterior samples \(A^{(k)}\sim q(A\mid\D)\), where \(k=1,\dots,N_e\). Since each method gives binary graph samples, we estimate each expectation under \(q\) with an average over the samples. Specifically, the edge marginal \(\hat p_{ij}\) is the fraction of the samples that contain the edge \(X_j\to X_i\):
\begin{equation*}
\hat p_{ij}=\frac{1}{N_e}\sum_{k=1}^{N_e}A^{(k)}_{ij}\ \approx\ \E_{A\sim q(A\mid\D)}[A_{ij}].
\end{equation*}

\paragraph{Brier score.}
The Brier score is the mean squared error between the edge marginals and the ground truth given by
\begin{equation*}
\mathrm{Brier}=\frac{1}{m(m-1)}\sum_{i\neq j}\bigl(\hat p_{ij}-A^{\GT}_{ij}\bigr)^2.
\end{equation*}
The score lies between 0 and 1, and a lower score indicates edge marginals that are closer to the ground truth. In particular, the score increases when a marginal is near 1 for an absent edge or near 0 for a true edge.

\paragraph{Expected SHD (E-SHD).}
The structural Hamming distance \(\mathrm{SHD}(A,A^{\GT})\) is the smallest number of edge changes, each being the addition, removal or reversal of an edge, that make \(A\) equal to \(A^{\GT}\). We report the expected SHD under the approximate posterior:
\begin{equation*}
\text{E-SHD}=\E_{A\sim q(A\mid\D)}\bigl[\mathrm{SHD}(A,A^{\GT})\bigr]\ \approx\ \frac{1}{N_e}\sum_{k=1}^{N_e}\mathrm{SHD}\bigl(A^{(k)},A^{\GT}\bigr).
\end{equation*}
A lower value indicates that the posterior samples are, on average, closer to the ground truth.
However, the E-SHD is not normalized, and hence a graph with more nodes or more edges typically provides a larger value.

\paragraph{Expected F1 score (E-F1).}
For each posterior sample \(A^{(k)}\), we treat each ordered pair of nodes as a binary classification problem. The precision is the fraction of the edges of \(A^{(k)}\) that are in \(A^{\GT}\), the recall is the fraction of the edges of \(A^{\GT}\) that are in \(A^{(k)}\), and the F1 score is the harmonic mean of the two. We report the expected F1 score under the approximate posterior:
\begin{equation*}
\text{E-F1}=\E_{A\sim q(A\mid\D)}\bigl[\mathrm{F1}(A,A^{\GT})\bigr]\ \approx\ \frac{1}{N_e}\sum_{k=1}^{N_e}\mathrm{F1}\bigl(A^{(k)},A^{\GT}\bigr).
\end{equation*}
The score lies between 0 and 1, and a higher value indicates that the precision and the recall are both high. Moreover, the E-F1 gives no credit for correctly absent edges, which makes it a useful complement to the E-SHD on sparse graphs, where an empty graph already attains a small SHD.

\paragraph{AUROC.}
The AUROC uses the edge marginals \(\{\hat p_{ij}\}_{i\neq j}\) as the scores of a binary classifier that separates the true edges from the absent edges---i.e., it is the probability that a random true edge has a higher marginal than a random absent edge, with ties counted as one half. A value of 1 corresponds to a perfect ranking, and a value of 0.5 to a random ranking. The AUROC requires no threshold and captures only the order of the edge marginals rather than their values, and hence it complements the Brier score.

\paragraph{Edge log-probability.}
The edge log-probability is the log-probability of the ground truth when each entry is modeled as an independent Bernoulli variable with the edge marginal as its parameter:
\begin{equation*}
\text{Edge log-prob}=\sum_{i\neq j}\Bigl[A^{\GT}_{ij}\log\tilde p_{ij}+\bigl(1-A^{\GT}_{ij}\bigr)\log\bigl(1-\tilde p_{ij}\bigr)\Bigr],
\end{equation*}
where \(\tilde p_{ij}=(N_{ij}+\tfrac12)/(N_e+1)\) is the edge marginal with Jeffreys smoothing, \(N_{ij}\) is the number of the \(N_e\) samples that contain the edge \(X_j\to X_i\), and the smoothing keeps the score finite when \(\hat p_{ij}\) is 0 or 1. The edge log-probability compares DAGs on all data, including the linear-Gaussian data whose other metrics use CPDAGs. A higher value is better, and the largest possible value is near 0. Since the edge log-probability is a sum over the pairs of nodes, it is not normalized for the size of the graph. Further, while the Brier score bounds the error of each pair, the edge log-probability has no such bound before the smoothing, hence, a small number of confident errors can decrease this metric substantially.

\paragraph{CPDAG evaluation.}
Linear-Gaussian data identify a DAG only up to its MEC in general. Comparing each sample with a single ground truth DAG would therefore penalize a method that finds the correct class but selects a different member. Hence, for these data we map the ground truth and each sample to its CPDAG \citep{peters2017elements} before we compute the Brier score, the E-SHD, the E-F1 and the AUROC. Entry \((i,j)\) of the CPDAG matrix is 1 if the CPDAG contains the directed edge \(X_j\to X_i\) or the undirected edge \(X_i \text{---} X_j\).

\paragraph{Limits of these metrics.}
Note that all five metrics compare the approximate posterior with a single reference graph. The Brier score, the AUROC and the edge log-probability are functions of the edge marginals \(\hat p_{ij}\) alone, whereas the E-SHD and the E-F1 are averages of the per-sample scores. However, none of these metrics measures the distance between \(q\) and the true posterior. If the data do not identify the graph, the true posterior does not concentrate all its mass on the reference graph. In that case, the true posterior itself does not, in general, attain the best possible value of these metrics \citep{mamaghan2024challenges}.

\paragraph{Total variation to the exact posterior.}
On the enumerable benchmark (\cref{sec:res-exact,app:exact}), the exact posterior \(p(A\mid\D)\) is available for every DAG, so we compare distributions rather than edge marginals. Let \(\hat q(A)=\frac{1}{N_e}\sum_{k=1}^{N_e}\ind\{A^{(k)}=A\}\) be the empirical distribution of the \(N_e=20{,}000\) graph samples of a method. The total variation over DAGs is \(\mathrm{TV}_{\mathrm{DAG}}=\frac{1}{2}\sum_{A}\bigl|\hat q(A)-p(A\mid\D)\bigr|\), where the sum runs over all 29,281 DAGs on five nodes. For the total variation over equivalence classes, we first add the masses of the DAGs in each Markov equivalence class \(\mathcal{M}\), which gives \(\mathrm{TV}_{\mathrm{MEC}}=\frac{1}{2}\sum_{\mathcal{M}}\bigl|\sum_{A\in\mathcal{M}}\hat q(A)-\sum_{A\in\mathcal{M}}p(A\mid\D)\bigr|\le\mathrm{TV}_{\mathrm{DAG}}\). Both quantities lie in \([0,1]\). Since \(\hat q\) is built from finitely many samples, even samples from the exact posterior give a positive value. The Monte Carlo floor of \cref{fig:exact} is this value for \(N_e\) exact posterior samples.

\section{Detailed Model Specifications and Hyperparameters}
\label{app:impl}

This appendix gives the maps and the sizes that define \omen{}, so that the network can be rebuilt from the text. Section~\ref{app:arch} provides details of the encoder, the decoder and the two heads of \cref{sec:method}, and \cref{app:training} describes the simulated data, the batches and the optimization. 

\subsection{Network}
\label{app:arch}

The main text (\cref{sec:method}) describes the encoder, the decoder and the two heads of \omen{} by their inputs and outputs. Here we give the maps that these components compute, in the same order, so that each of Eqs.~\ref{eq:decoder}, \ref{eq:orderhead} and \ref{eq:parenthead} can be evaluated from a dataset. We write a vector of \(\R^{d}\) as a column. A token is a vector of \(\R^{d_h}\), a token matrix \(Y\in\R^{L\times d_h}\) holds \(T\) tokens as its rows, and we identify a token with the token matrix that has it as its only row.

\paragraph{Transformer blocks.} Each transformer layer of the encoder (\cref{sec:encoder}) and each block \(\mathrm{TB}'_1,\dots,\mathrm{TB}'_4\) of the decoder (Eq.~\ref{eq:decoder}) is a transformer block \citep{vaswani2017attention} with layer normalization before each of its two sublayers. The first sublayer is attention, in which the tokens of \(Y\in\R^{L\times d_h}\) attend to the tokens of \(Y'\in\R^{L'\times d_h}\). Attention head \(a\in\{1,\dots,n_a\}\) has width \(d_k\) and projections \(W^{\mathrm{q}}_a,W^{\mathrm{k}}_a,W^{\mathrm{v}}_a\in\R^{d_h\times d_k}\), and it replaces each row of \(Y\) by a weighted average of the projected rows of \(Y'\):
\begin{equation*}
\mathrm{Attn}_a(Y,Y')=\operatorname{softmax}\bigl(YW^{\mathrm{q}}_a(Y'W^{\mathrm{k}}_a)^T/\sqrt{d_k}\bigr)\,Y'W^{\mathrm{v}}_a\in\R^{L\times d_k},
\end{equation*}
where the softmax acts on each row, so that the \(T'\) weights of a row are positive and sum to one. Multi-head attention concatenates the \(n_a\) heads along the columns and maps them back to width \(d_h\) with \(W^{\mathrm{o}}\in\R^{n_ad_k\times d_h}\):
\begin{equation*}
\mathrm{MHA}(Y,Y')=\bigl[\mathrm{Attn}_1(Y,Y'),\dots,\mathrm{Attn}_{n_a}(Y,Y')\bigr]\,W^{\mathrm{o}}\in\R^{L\times d_h}.
\end{equation*}
The second sublayer is the feed-forward layer \(\mathrm{FF}(Y)=\mathrm{GELU}(YW^{\mathrm{f}}_1)\,W^{\mathrm{f}}_2\), with \(W^{\mathrm{f}}_1\in\R^{d_h\times d_{\mathrm{ff}}}\) and \(W^{\mathrm{f}}_2\in\R^{d_{\mathrm{ff}}\times d_h}\), where \(\mathrm{GELU}\) is the Gaussian error linear unit \citep{hendrycks2016gaussian} applied to each entry. 
With layer normalization \(\mathrm{LN}\) \citep{ba2016layer}, which normalizes each row and has a learned gain and bias, the self-attention block lets the \(T\) rows of \(Y\) attend to each other:
\begin{equation}
\label{eq:tb}
\mathrm{TB}(Y)=\bar Y+\mathrm{FF}\bigl(\mathrm{LN}(\bar Y)\bigr),\qquad \bar Y=Y+\mathrm{MHA}\bigl(\mathrm{LN}(Y),\mathrm{LN}(Y)\bigr).
\end{equation}
The cross-attention block updates one query token \(y\in\R^{1\times d_h}\) from the \(T'\) rows of \(Y'\):
\begin{equation}
\label{eq:tbx}
\mathrm{TB}^{\times}(y;Y')=\bar y+\mathrm{FF}\bigl(\mathrm{LN}(\bar y)\bigr),\qquad \bar y=y+\mathrm{MHA}\bigl(\mathrm{LN}(y),\mathrm{LN}(Y')\bigr).
\end{equation}
A permutation of the rows of \(Y\) permutes the rows of \(\mathrm{TB}(Y)\) in the same way, while \(\mathrm{TB}^{\times}(y;Y')\) does not change under a permutation of the rows of \(Y'\) \citep{lee2019set}. These two properties give the equivariance of \(H\) to the variables and its invariance to the samples that \cref{sec:encoder} states.

\paragraph{Encoder.} The encoder \(\Enc_\phi\) computes the node representations \(H\) in the three stages of \cref{sec:encoder} (see \cref{fig:encoder}). The embedding first standardizes each entry as \(\tilde x^{(n)}_i=(x^{(n)}_i-\hat\mu_i)/\hat\sigma_i\), where \(\hat\mu_i\) and \(\hat\sigma_i\) are the sample mean and the sample standard deviation of the \(N\) observations of \(X_i\) in \(\D\), and the two layer perceptron then gives the tokens
\begin{equation*}
y^{0}_{n,i}=W_2\,\mathrm{GELU}\bigl(W_1\tilde x^{(n)}_i+b_1\bigr)+b_2\in\R^{d_h},\qquad n=1,\dots,N,\quad i=1,\dots,m,
\end{equation*}
with \(W_1\in\R^{d_h\times1}\), \(W_2\in\R^{d_h\times d_h}\) and \(b_1,b_2\in\R^{d_h}\). Together with the query vector \(y^{0}_{0,i}=0\) of each \(X_i\), the tokens \(y^{0}_{n,i}\) with \(n=0,\dots,N\) form the tensor \(Y^{0}\in\R^{(N+1)\times m\times d_h}\). For a tensor \(Y^{r}\) with tokens \(y^{r}_{n,i}\), let \(Y^{r}_{\bullet,i}\in\R^{(N+1)\times d_h}\) be the token matrix of variable \(X_i\), with rows \(y^{r}_{0,i},\dots,y^{r}_{N,i}\), and let \(Y^{r}_{n,\bullet}\in\R^{m\times d_h}\) be the token matrix of sample \(n\), with rows \(y^{r}_{n,1},\dots,y^{r}_{n,m}\). Transformer layer \(r\) is a block \(\mathrm{TB}_r\) of Eq.~\ref{eq:tb}, and the layers \(r=1,3\) attend across the samples of each variable while the layers \(r=2,4\) attend across the variables of each sample:
\begin{align*}
Y^{r}_{\bullet,i}&=\mathrm{TB}_r\bigl(Y^{r-1}_{\bullet,i}\bigr),\qquad i=1,\dots,m,\qquad r\in\{1,3\},\\
Y^{r}_{n,\bullet}&=\mathrm{TB}_r\bigl(Y^{r-1}_{n,\bullet}\bigr),\qquad n=0,\dots,N,\qquad r\in\{2,4\}.
\end{align*}
One block \(\mathrm{TB}_r\) thus acts on every variable or on every sample, which is the parameter sharing of \cref{sec:encoder}. The summary representation of \(X_i\) is the output of the cross-attention block of Eq.~\ref{eq:tbx}, with the query token of \(X_i\) as the query and its \(N\) sample tokens as the rows of \(Y'\):
\begin{equation*}
h_i=\mathrm{TB}^{\times}\bigl(y^{R}_{0,i};\,(y^{R}_{n,i})_{n=1}^{N}\bigr),\qquad i=1,\dots,m,
\end{equation*}
and the vectors \(h_1,\dots,h_m\) are the rows of \(H=\Enc_\phi(\D)\).

\paragraph{Decoder.} The decoder \(\Dec_\phi\) of Eq.~\ref{eq:decoder} receives \(H\) and a placed set \(U\) (see \cref{fig:decoder}). Its input \(H_U\) adds to each row \(h_i\) the embedding \(e_{\mathrm{in}}\) if \(i\in U\) and the embedding \(e_{\mathrm{out}}\) otherwise, where \(e_{\mathrm{in}}\) and \(e_{\mathrm{out}}\) are the two rows of a learned table. Each \(\mathrm{TB}'_1,\dots,\mathrm{TB}'_4\) is a block \(\mathrm{TB}\) of Eq.~\ref{eq:tb} applied to the \(m\) rows of its input, so it attends only across the variables, and the final \(\mathrm{LN}\) has its own gain and bias. The four blocks share no parameters with each other or with the encoder. Since \(H\) has one row per variable and no sample axis, the cost of a decoder call does not depend on \(N\) (see \cref{app:pseudo_code}).

Training and sampling call the decoder differently. In training, the order that the simulator drew fixes all \(m\) placed sets \(U_1=\emptyset,U_2=\{\pi_1\},\dots,U_m=\{\pi_1,\dots,\pi_{m-1}\}\) in advance, so teacher forcing evaluates the decoder on all of them in one batched call that reuses \(H\) and gives every term of the loss of Eq.~\ref{eq:joint}. In sampling, \(U_{t+1}=U_t\cup\{\pi_t\}\) depends on the sampled node \(\pi_t\), so the decoder runs \(m\) times in sequence, in one compiled loop (\cref{alg:sample}).

\paragraph{Heads.} Both heads act on the rows \(z_i=z_i(U)\) of \(Z(U)\). The score of the order head in Eq.~\ref{eq:orderhead} is the perceptron
\begin{equation*}
g_\phi(z)=W_4\,\mathrm{GELU}(W_3z+b_3)+b_4,
\end{equation*}
with \(W_3\in\R^{d_h\times d_h}\), \(b_3\in\R^{d_h}\), \(W_4\in\R^{1\times d_h}\) and \(b_4\in\R\). Since the sum in Eq.~\ref{eq:orderhead} runs over the unplaced nodes, the head masks the scores of the placed nodes, and of padded nodes, before the softmax. For the selected node \(i\) and a placed node \(j\in U\), the edge logit of component \(c\) in Eq.~\ref{eq:parenthead} is a scaled inner product of two affine projections of width \(d_k\) plus a bias:
\begin{equation*}
\ell_{\phi,c}(z_j,z_i)=\frac{\bigl(W^{\mathrm{pa}}_cz_j+b^{\mathrm{pa}}_c\bigr)^T\bigl(W^{\mathrm{ch}}_cz_i+b^{\mathrm{ch}}_c\bigr)}{\sqrt{d_k}}+\delta_c,
\end{equation*}
with \(W^{\mathrm{pa}}_c,W^{\mathrm{ch}}_c\in\R^{d_k\times d_h}\), \(b^{\mathrm{pa}}_c,b^{\mathrm{ch}}_c\in\R^{d_k}\) and \(\delta_c\in\R\). The two projections are the query and key vectors of \cref{app:pseudo_code}. The candidate parent \(j\) and the selected node \(i\) have separate projections, so the logit is not symmetric in \((j,i)\). We initialize \(\delta_c=-2\), so that each edge starts with a probability near \(\sigmoid(-2)\approx0.12\). The mixture weights of Eq.~\ref{eq:parenthead} are
\begin{equation*}
\bigl(\alpha_{\phi,c}(z_i)\bigr)_{c=1}^{C}=\operatorname{softmax}(W_5z_i+b_5),
\end{equation*}
with \(W_5\in\R^{C\times d_h}\) and \(b_5\in\R^{C}\), so they are positive and sum to one. At each step, the sampling loop adds the log-mass of the selected node under Eq.~\ref{eq:orderhead} and the log-mass of its parent set under Eq.~\ref{eq:parenthead}, and it therefore returns \(\log q_\phi(\pi,A\mid\D)\) of Eq.~\ref{eq:family} with each graph (\cref{alg:sample}).

\paragraph{Sizes and masks.} We use the width \(d_h=512\), \(n_a=8\) attention heads of width \(d_k=64\), the feed-forward width \(d_{\mathrm{ff}}=1024\), \(R=4\) encoder layers, four decoder blocks and \(C=4\) parent-set components (\cref{tab:hyper}). These sizes satisfy \(n_ad_k=d_h\), \(d_{\mathrm{ff}}=2d_h\) and \(Cd_k\le d_h\), as the cost analysis of \cref{app:pseudo_code} assumes. Datasets of different sizes share a batch after padding to a common \(N\) and \(m\), where each attention gives zero weight to padded samples and padded variables and the tokens of padded entries are zero.

\begin{table}[H]
\centering
\caption{Sizes of network and settings of training of \omen{}.}
\label{tab:hyper}
\begin{tabular}{@{}llr@{}}
\toprule
Group & Quantity & Value \\
\midrule
Network & Width \(d_h\) & 512 \\
 & Attention heads \(n_a\) & 8 \\
 & Head width \(d_k\) & 64 \\
 & Feed-forward width \(d_{\mathrm{ff}}\) & 1024 \\
 & Encoder layers \(R\) & 4 \\
 & Decoder blocks & 4 \\
 & Parent-set components \(C\) & 4 \\
 & Initial edge bias \(\delta_c\) & \(-2\) \\
\midrule
Data & Stored datasets per condition & 500,000 \\
 & Samples per stored dataset & 1,000 \\
 & Number of edges \(s\) & uniform, \(m\) to \(2m\) \\
\midrule
Training & Batch size \(B\) & 32 \\
 & Sample size \(N\) per step & \(\Uniform\{10,\ldots,1000\}\) \\
 & Training steps & 31,250 \\
 & Optimizer & AdamW \\
 & Learning rate & $10^{-4}$ \\
\bottomrule
\end{tabular}
\end{table}

\subsection{Training}
\label{app:training}

The training of \cref{sec:training} minimizes the loss of Eq.~\ref{eq:joint}, whose expectation is over triples \((\pi,A,\D)\) from the simulator, so each stored dataset must keep the order that generated it. Figure~\ref{fig:training} shows the simulated data and one training step.

\input{figures/omen_training.tex}

\paragraph{Simulated data.} For each training condition, for example linear mechanisms with \(m=25\) variables, the training files hold 500,000 simulated datasets. For each dataset, the simulator draws the number of edges \(s\) uniformly between \(m\) and \(2m\), an order \(\pi\) uniformly from \(\Sym\), and a skeleton uniformly among the skeletons with \(s\) edges (ER with \(s\) edges). It then orients each edge from the earlier node of \(\pi\) to the later node, so that the adjacency matrix satisfies \(A=A\odot M(\pi)\). A linear mechanism weights each parent with a coefficient drawn uniformly from \([0.3,0.7]\) with a random sign, and a nonlinear mechanism is a random perceptron with one hidden layer of 10 ReLU units whose weights are drawn in the same way. Each variable adds noise from \(\mathcal{N}(0,1)\). The evaluation datasets of \cref{sec:data} come from the same mechanisms, with \(s=40\). With these mechanisms, the simulator draws 1,000 observations from the resulting SCM, and each stored dataset holds these observations together with the graph \(A\) and the order \(\pi\) that the loss of Eq.~\ref{eq:joint} requires. A graph \(A\) with \(s\) edges that agrees with \(\pi\) therefore has the prior mass \(p(A\mid\pi)=\bigl[(m+1)\binom{m(m-1)/2}{s}\bigr]^{-1}\) if \(m\le s\le 2m\) and zero otherwise. This mass depends on the total number of edges and is not a product over the nodes, so the parent sets of different nodes are dependent given the order. This prior is therefore not of the order-modular form of Eq.~\ref{eq:om}, and Eq.~\ref{eq:fk} and Eq.~\ref{eq:fkjoint} do not hold exactly for it. The prior of the enumerable benchmark (\cref{app:exact}), with independent \(\Bernoulli(\rho)\) edges, is order modular.

\paragraph{Batches and loss.} Each training step draws one sample size \(N\) from \(\Uniform\{10,\ldots,1000\}\) and a batch of \(B=32\) stored datasets. It keeps \(N\) rows of each dataset and standardizes each variable (see \cref{app:arch}), which gives the triples \((\pi^{(b)},A^{(b)},\D^{(b)})\), \(b=1,\dots,B\). The loss of the step is the average of the joint negative log-likelihood over the batch, divided by the number of variables:
\begin{equation*}
\widehat{\mathcal{J}}(\phi)=\frac{1}{Bm}\sum_{b=1}^{B}-\log q_\phi\bigl(\pi^{(b)},A^{(b)}\mid\D^{(b)}\bigr).
\end{equation*}
This average is an estimate of \(\mathcal{J}(\phi)/m\) for the sample size \(N\), and the factor \(1/m\) does not change the minimizer. One teacher forced call of the decoder evaluates each term (see \cref{app:arch}).

\paragraph{Optimization.} Training runs for 31,250 steps, which amounts to \(10^6\) datasets or twice the number of stored datasets. We optimize \(\phi\) with 
the hyperparameter configuration in Table \ref{tab:hyper}.
Since no step uses more than 1,000 samples, the evaluations at larger sample sizes lie outside the training range.

\subsection{Exactly Enumerable Benchmark}
\label{app:exact}

This benchmark is the only one in which the reference is the posterior itself rather than a single true graph. 

\paragraph{Model.} Each variable \(\D_i\), the \(i\)-th column of the data matrix, follows a Bayesian linear regression on its parent set \(S\). Let \(\D_S\in\R^{N\times|S|}\) collect the columns of the \(|S|\) parents, and let \(\beta\in\R^{|S|}\) be the regression weights. Then
\[
\D_i=\D_S\,\beta+\epsilon,\qquad
\epsilon\sim\mathcal{N}(0,\sigma^2 I_N),\qquad
\beta\mid\sigma^2\sim\mathcal{N}(0,\lambda\sigma^2 I_{|S|}),\qquad
\sigma^2\sim\InvGamma(a_0,b_0),
\]
with \(\lambda=1\), \(a_0=3\) and \(b_0=2\). A variable without parents has \(\D_i=\epsilon\).
This prior is conjugate, so the weights \(\beta\) and the noise variance \(\sigma^2\) integrate out in closed form. The local marginal likelihood \(p(\D_i\mid\D_S)\) is then a multivariate Student-\(t\) density. The order-modular Erd\H{o}s--R\'enyi prior of Eq.~\ref{eq:om} at \(\rho=0.3\) gives every consistent pair with \(s\) edges the mass \(p(\pi,A)=\frac{1}{m!}\rho^{s}(1-\rho)^{m(m-1)/2-s}\). Summing over the linear extensions of \(A\) gives the graph prior \(p(A)=\frac{|\Lin(A)|}{m!}\,\rho^{s}(1-\rho)^{m(m-1)/2-s}\), which weights each DAG by its number of linear extensions. The exact posterior over all DAGs follows from Eq.~\ref{eq:posterior} with this prior and \(p(\D\mid A)=\prod_{i=1}^{m}p(\D_i\mid\D_{\pa(i)})\), normalized over the 29,281 DAGs on five nodes. Equivalently, it is \(\sum_{\pi}p(\pi\mid\D)\,p(A\mid\pi,\D)\) with \(p(A\mid\pi,\D)\) from Eq.~\ref{eq:fk}.

\paragraph{Training and evaluation.} We meta-train \omen{}, \texttt{BCNP} and \texttt{AVICI} on datasets drawn from this same model, with sample sizes between 10 and 100, so the exact posterior is precisely the target that all three networks learn to approximate. 
We evaluate 50 datasets for each sample size \(N\in\{20,100\}\) and compare 20,000 graph samples of each method with the exact posterior by total variation (see \cref{app:metrics}).

\subsection{Ablation Variants}
\label{app:ablations}

Each ablation of \cref{fig:exact} and \cref{tab:ablation-p25} changes one component of \omen{} and keeps the training data, the number of steps and the network sizes.
\begin{itemize}
    \item \textbf{Plackett--Luce order.} The order head scores every node with \(g_\phi\bigl(z_i(\emptyset)\bigr)\), from the decoder evaluated with no node placed, so the scores do not change as nodes are placed and Eq.~\ref{eq:orderhead} becomes a Plackett--Luce distribution over orders.
    \item \textbf{Order-independent edges.} The parent-set head uses \(Z(\emptyset)\) in place of \(Z(U)\) and the symmetrized logit \(\tfrac12\bigl[\ell_{\phi,c}(z_j,z_i)+\ell_{\phi,c}(z_i,z_j)\bigr]\), so that the logit of each component depends neither on the order nor on the direction of the pair, as the edge probabilities of \texttt{BCNP} do. The \(C=4\) mixture weights still come from the row of the selected node, so the probability of an edge can differ between its two directions.
    \item \textbf{One parent-set component.} The parent-set head has \(C=1\), a single product of Bernoulli distributions.
    \item \textbf{\texttt{BCNP} training loss.} The joint likelihood of Eq.~\ref{eq:joint} is replaced by the per-edge loss of the released code of \texttt{BCNP}, \(-\frac{1}{m^2}\sum_{i\neq j}\log\frac{1}{K}\sum_{\kappa=1}^{K}\Bernoulli\bigl(A_{ij}\mid p^{(\kappa)}_{ij}\bigr)\), where \(p^{(\kappa)}_{ij}\) is the probability of the edge \(X_j\to X_i\) under the \(\kappa\)-th of \(K=8\) orders drawn from the order head and the parent-set mixture is summed per edge. Without a simulator order, the order head has no target, so it is trained by a score-function estimator with a leave-one-out baseline whose reward is the edge log-likelihood of each sampled order. \texttt{BCNP} itself trains its Gumbel--Sinkhorn order distribution with straight-through gradients over 200 permutations, which has no counterpart for the sequential order head of \omen{}.
    \item \textbf{All four changes.} The four changes together, evaluated on the enumerable benchmark only.
\end{itemize}

\section{Detailed Baselines and Datasets Selection Criteria}
\label{app:baselines}

This appendix first places \omen{} among Bayesian and non-Bayesian approaches to causal discovery (\cref{app:bayes-background}), then explains how we chose the baselines (\cref{app:baseline-selection}) and the datasets (\cref{app:datasets}).

\subsection{Bayesian and Non-Bayesian Causal Discovery}
\label{app:bayes-background}

\cref{sec:related_works} reviews the methods closest to \omen{}. Here we place them among the wider set of causal discovery methods, which differ along two axes: whether they return one graph or samples from a posterior over DAGs, and whether they infer it separately for each dataset or learn it in advance from simulated datasets. Single-graph methods inferred per dataset come in three classes. Constraint-based methods such as PC~\citep{spirtes2000pc} test conditional independences, score-based methods such as GES~\citep{chickering2002ges} and \texttt{BOSS}~\citep{andrews2023fast} search for the graph with the best score, and continuous methods such as \texttt{NOTEARS}~\citep{zheng2018dags} and \texttt{DAGMA}~\citep{bello2022dagma} optimize a weighted adjacency matrix under an acyclicity constraint. \texttt{TabCausal}~\citep{li2026tabcausal} is pretrained on simulated datasets like a meta-learned posterior, but it outputs edge probabilities, which it thresholds to one graph, rather than samples from a posterior over DAGs. Bayesian methods place a prior \(p(A)\) on graphs and return samples from an approximation \(q(A\mid\D)\) of the posterior \(p(A\mid\D)\propto p(\D\mid A)\,p(A)\), either by running MCMC or variational inference on each dataset or, as \omen{} does, with a network meta-learned on simulated datasets. \cref{tab:bayes-vs-nonbayes} compares the four resulting families.

\begin{table}[H]
\centering
\small
\setlength{\tabcolsep}{4pt}
\caption{Single-graph and Bayesian approaches to causal discovery.}
\label{tab:bayes-vs-nonbayes}
\resizebox{\linewidth}{!}{%
\begin{tabular}{@{}l c c c c@{}}
\toprule
& \multicolumn{2}{c}{Single graph} & \multicolumn{2}{c}{Posterior over DAGs} \\
\cmidrule(lr){2-3}\cmidrule(l){4-5}
& Per dataset & Meta-learned & Per dataset & Meta-learned \\
\midrule
Examples & \texttt{NOTEARS}, \texttt{BOSS} & \texttt{TabCausal} & \texttt{DiBS}, \texttt{BayesDAG} & \texttt{AVICI}, \texttt{BCNP}, \omen{} \\
Output & One DAG & One DAG & Samples of \(q(A\mid\D)\) & Samples of \(q(A\mid\D)\) \\
\midrule
Uncertainty over structures & \xmark & \xmark & \cmark & \cmark \\
Mass on several members of an MEC & \xmark & \xmark & \cmark & \cmark \\
No inference for each new dataset & \xmark & \cmark & \xmark & \cmark \\
No simulator training & \cmark & \xmark & \cmark & \xmark \\
Explicit prior over DAGs & n/a & n/a & \cmark & \xmark\(^{\dagger}\) \\
\bottomrule
\end{tabular}%
}
\par\smallskip
\begin{minipage}{\linewidth}
\footnotesize\(^{\dagger}\)The prior of a meta-learned posterior is implicit in the distribution of its simulated training datasets. 
\end{minipage}
\end{table}

The last row marks what \omen{} gives up. Its prior is defined by the meta-training simulator rather than written down, so its accuracy depends on how closely the test data resemble the simulated data, which \cref{sec:res-shift} measures directly.

\subsection{Baseline Selection}
\label{app:baseline-selection}

\cref{sec:setup} lists the seven baselines, and this subsection explains how we chose them. \texttt{BCNP}~\citep{dhir2025meta} and \texttt{AVICI}~\citep{lorch2022amortized} are, with \texttt{CSIvA}, the meta-learned posteriors over DAGs on which \omen{} builds, and we retrain both on the same simulated datasets as \omen{}. The five per-dataset baselines are chosen so that each represents a different inference strategy among those reviewed in \cref{sec:related_works}, and each has public code (\cref{app:code}).

\paragraph{Single-graph methods.} We do not compare with methods that return one graph, such as \texttt{NOTEARS}, \texttt{DAGMA} or \texttt{TabCausal}, because our metrics cannot rank them meaningfully. On these metrics, a single graph is a posterior that puts all its mass on one DAG, so every edge marginal is 0 or 1. Its Brier score is then the fraction of ordered pairs it gets wrong, its expected SHD is its SHD, and its edge log-probability is set by the smoothing of \cref{app:metrics} rather than by the method. On the enumerable benchmark, its total variation to the exact posterior is one minus the posterior probability of the chosen DAG, which stays large whenever the posterior spreads over several graphs, however well the graph was chosen.

\paragraph{\texttt{CSIvA}.} \cref{tab:comparison} includes \texttt{CSIvA}~\citep{ke2022learning} because its properties mark out the design space, but we do not benchmark it. Its autoregressive decoder predicts the \(m^2\) entries of the adjacency matrix in sequence, so its memory cost grows quickly with \(m\). In the benchmark of \texttt{BCNP}~\citep{dhir2025meta}, these memory limits forced \texttt{CSIvA} to a smaller width than the other meta-learners, and on 20-variable ER graphs with 60 edges its AUROC was between 0.49 and 0.50, the level of a random ranking, while \texttt{AVICI} reached 0.83 on the linear data. \texttt{BCNP} also reports that \texttt{CSIvA} remains behind \texttt{AVICI} and \texttt{BCNP} when all three have the same width. Our graphs have 25 and 50 variables, and \texttt{AVICI} and \texttt{BCNP} already represent the meta-learned posteriors in our experiments.

\paragraph{\texttt{Arrow}.} \texttt{Arrow}~\citep{thompson2026arrow} is a meta-learned model that, like \omen{} and \texttt{BCNP}, guarantees acyclic graphs by combining a skeleton of independent Bernoulli edges with a topological order, here from a PL distribution. It is trained with a composite likelihood of the directed edges and returns a single graph rather than samples from a posterior, so the argument for single-graph methods above applies, and we do not include it in \cref{tab:comparison} or in the benchmark.

\paragraph{\texttt{ProDAG}.} \cref{sec:related_works} discusses \texttt{ProDAG}~\citep{thompson2025prodag}, which projects variational samples onto the set of DAGs within an \(\ell_1\) ball, but our experiments report no results for it. We included \texttt{ProDAG} in our initial benchmark and removed it before any of its final results were examined, because its inference cost made it the bottleneck of the whole benchmark: the five linear datasets of a single sample size took 1.5 hours on an H100 GPU at \(N=10\), and 4.1 hours at \(N=10{,}000\). None of the reported results depends on \texttt{ProDAG}.

\subsection{Dataset Selection}
\label{app:datasets}

Each group of datasets in \cref{sec:results} controls a factor that the others leave open. The in-distribution data come from the simulator that meta-trains \omen{}, \texttt{BCNP} and \texttt{AVICI} alike, so the differences among the three meta-learners can only come from their decoders and losses. The shift conditions follow the out-of-distribution design of \texttt{AVICI}~\citep{lorch2022amortized}, which perturbs the graphs, the mechanisms and the noise, and each of our conditions changes mainly one of these factors, so a loss of accuracy can be traced to its cause. The protein signalling data of \citet{sachs2005causal} are the real benchmark that \texttt{AVICI} and the five per-dataset baselines use, while \texttt{BCNP} reports no real data. Instead, \texttt{BCNP} evaluates on the SynTReN simulator, and \texttt{AVICI} also evaluates on the SERGIO simulator, which we discuss below.

\paragraph{SynTReN.} \texttt{BCNP}~\citep{dhir2025meta} also evaluates on the SynTReN simulator of gene expression data~\citep{van2006syntren}, using the ten datasets of \citet{lachapelle2019gradient}, each with 20 genes, 500 observations and between 19 and 34 edges. Since \texttt{BCNP} is our closest baseline, we evaluate all eight methods on the same ten datasets and report every one of them. SynTReN shifts the graph family, the mechanisms and the noise at once, so we treat it as a shift condition of the nonlinear group: the meta-learners use their nonlinear \(m=25\) models, the per-dataset methods use their nonlinear variants with the settings of the nonlinear group, and nothing is tuned on SynTReN. The models of \texttt{BCNP} for this benchmark are instead trained on a mixture of graph and mechanism classes that includes scale-free graphs, so the values in \cref{tab:syntren} are not comparable with those reported by \citet{dhir2025meta}.

\omen{} improves on \texttt{BCNP}, which is trained on the same data, in every metric of \cref{tab:syntren}, and it does so on each of the ten datasets for the Brier score, the AUROC, the expected F1 score and the edge log-probability. The gap is largest in edge ranking, with an AUROC of 0.802 against 0.705, and since the two meta-learners share their training data, it comes from the decoder and the loss. \texttt{AVICI} attains the lowest Brier score (0.0528 against 0.0550 for \omen{}) and the lowest expected SHD, as its samples are sparser than the true graphs (17.6 edges on average against 23.5) while those of \omen{} are denser (39.2).

\input{tables/syntren.tex}

\paragraph{SERGIO.} \texttt{AVICI} additionally evaluates on single-cell gene expression data from the SERGIO simulator~\citep{dibaeinia2020sergio}, with a separate meta-learner trained on a simulator of gene regulatory networks. These data are counts with technical noise calibrated on single-cell RNA sequencing technologies, and gene knockouts provide interventional data. Our setting is observational data from continuous structural equation models, and the five per-dataset baselines fit continuous additive-noise likelihoods. A SERGIO comparison would require a third meta-training simulator for every meta-learner and count likelihoods that the per-dataset methods do not have, and its outcome would be dominated by this likelihood mismatch.

\section{Code and License}
\label{app:code}
\omen{} and our benchmark are implemented in JAX~\citep{bradbury2018jax}. This includes the \omen{} network, built using Flax~\citep{heek2024flax}, its meta-training process, the simulators for both training and test data, as well as the evaluation of all methods. Six out of the seven baselines are also executed in JAX: \texttt{AVICI}, \texttt{DiBS}, \texttt{BCD Nets} and \texttt{SVI-DAG} use the JAX code provided by their authors, while \texttt{BayesDAG} and \texttt{DDS} are run via our JAX adaptations of their PyTorch implementations. The only exception is \texttt{BCNP}, which we train and sample from using its original PyTorch code to ensure the results remain consistent with the original implementation.

We use the following open source repositories for comparison with the baselines:
\begin{itemize}
    \item \texttt{BCNP}: \href{https://github.com/Anish144/CausalStructureNeuralProcess}{https://github.com/Anish144/CausalStructureNeuralProcess} (MIT License).
    \item \texttt{AVICI}: \href{https://github.com/larslorch/avici}{https://github.com/larslorch/avici} (MIT license).
    \item \texttt{SVI-DAG}: \href{https://github.com/shrenikvz/SVI-DAG}{https://github.com/shrenikvz/SVI-DAG} (Apache license).
    \item \texttt{BayesDAG}: \href{https://github.com/microsoft/Project-BayesDAG}{https://github.com/microsoft/Project-BayesDAG} (MIT license).
    \item \texttt{BCD Nets}: \href{https://github.com/ermongroup/BCD-Nets}{https://github.com/ermongroup/BCD-Nets} (No license included).
    \item \texttt{DiBS}: \href{https://github.com/larslorch/dibs}{https://github.com/larslorch/dibs} (MIT license).
    \item \texttt{DDS/VI-DP-DAG}: \href{https://github.com/sharpenb/Differentiable-DAG-Sampling}{https://github.com/sharpenb/Differentiable-DAG-Sampling} (No license included).
\end{itemize}

\section{Broader Impact and Limitations}
\label{app:broader-impact-limitations}

\paragraph{Broader impact.} \omen{} infers causal relationships between variables from observational data, addressing questions common in biology, medicine, economics, and other empirical sciences. Instead of producing a single graph, it returns samples from an approximate posterior distribution over DAGs, allowing users to identify which edges the data support and which remain uncertain. After meta-training, each new dataset requires only one forward pass, taking about 25 seconds when \(m=25\) and \(N=1000\) (\cref{sec:res-cost}), making uncertainty estimation feasible across many datasets, unlike most per-dataset methods that take several minutes each. The principal risk is misplaced trust: \omen{} is trained to replicate the posterior implied by its meta-training simulator, and on data not described by that simulator, its edge probabilities can be confidently incorrect (\cref{sec:res-shift,sec:res-sachs}). Therefore, causal conclusions from \omen{} should be validated against domain knowledge or experiments before influencing decisions, especially those involving people.

\paragraph{Limitations.} First, \omen{} does not guarantee that its samples precisely follow the true posterior. While training on the exact joint likelihood ensures that the true posterior minimizes the loss (\cref{app:proofs}), a finite network trained for a limited number of steps can only approximate it. We directly measure this gap only on the enumerable benchmark with \(m=5\) variables, whereas for larger \(m\), comparisons are limited to the single graph that generated the data. Second, the prior of \omen{} is implicitly defined by its simulator. Its accuracy decreases when test data originate from other mechanisms, such as Gaussian processes; several per-dataset methods remain stronger on linear data, and no method consistently outperforms others on the Sachs and SynTReN datasets. Adapting to a new data domain requires a new simulator and a fresh meta-training run. Finally, \omen{} assumes observational data from an acyclic model without hidden confounders and does not utilize interventional data or prior knowledge about specific edges. 
\raggedbottom
\section{Full Results}
\label{app:full-results}

\input{tables/full_lin_er_p25.tex}
\input{tables/full_nl_er_p25.tex}
\input{tables/full_lin_sf_p25.tex}
\input{tables/full_nl_sf_p25.tex}
\input{tables/full_lin_dense_p25.tex}
\input{tables/full_nl_dense_p25.tex}
\input{tables/full_gp_er_p25.tex}
\input{tables/full_nl_on_lin_p25.tex}
\input{tables/full_lin_gumbel_p25.tex}
\input{tables/full_lin_er_p50_from25.tex}

\end{document}

%% file: math_commands_paper.tex
\usepackage{amsmath,amsfonts,bm}

\def\1{\bm{1}}

\DeclareMathAlphabet{\mathsfit}{\encodingdefault}{\sfdefault}{m}{sl}
\SetMathAlphabet{\mathsfit}{bold}{\encodingdefault}{\sfdefault}{bx}{n}

\newcommand{\E}{\mathbb{E}}

\newcommand{\R}{\mathbb{R}}

\newcommand{\softmax}{\mathrm{softmax}}
\newcommand{\sigmoid}{\operatorname{sigmoid}}

\newcommand{\KL}{D_{\mathrm{KL}}}



%% file: macros.tex
\DeclareMathOperator{\pa}{Pa}
\newcommand{\G}{\mathcal{G}}
\newcommand{\D}{\mathcal{D}}

\newcommand{\Lin}{\Lambda}
\newcommand{\Sym}{\mathfrak{S}_m}

\newcommand{\Bernoulli}{\mathrm{Bernoulli}}
\newcommand{\Uniform}{\mathrm{Uniform}}
\newcommand{\Enc}{\operatorname{Enc}}
\newcommand{\Dec}{\operatorname{Dec}}
\newcommand{\rank}{\operatorname{rank}}
\newcommand{\InvGamma}{\mathrm{InvGamma}}
\newcommand{\GT}{\mathrm{GT}}
\newcommand{\omen}{\texttt{OMEN}}
\newcommand{\ind}{\mathbf{1}}

\theoremstyle{plain}
\newtheorem{theorem}{Theorem}[section]
\newtheorem{proposition}[theorem]{Proposition}

\theoremstyle{definition}

\theoremstyle{remark}

\newcommand{\cmark}{\textcolor{green!50!black}{\ding{51}}}
\newcommand{\xmark}{\textcolor{red!70!black}{\ding{55}}}

%% file: figures/omen_encoder.tex
\begin{figure}[htbp]
\centering
\definecolor{encquery}{RGB}{153,79,0}    
\definecolor{enctoken}{RGB}{0,108,209}   
\definecolor{encattn}{RGB}{155,155,155}  
\definecolor{encsum}{RGB}{225,190,106}   
\newcommand{\encblock}[6]{%
  \draw[fill=#6] (#1,#2) -- ++(#3,0) -- ++(#5,#5) -- ++(0,#4) -- ++(-#3,0) -- ++(-#5,-#5) -- cycle;
  \draw (#1,#2+#4) -- ++(#3,0) -- ++(#5,#5) (#1+#3,#2) -- ++(0,#4);}
\newcommand{\encshift}[2]{
  \draw (#1,#2-5) -- ++(12,0) -- ++(0,-5) -- ++(8,10) -- ++(-8,10) -- ++(0,-5) -- ++(-12,0) -- cycle;}
\resizebox{\textwidth}{!}{%
\begin{tikzpicture}[x=0.75pt,y=0.75pt,line width=0.75pt,
    tip/.tip={Computer Modern Rightarrow[length=5pt,width=7pt]},
    lbl/.style={font=\large,align=center,inner sep=1pt},
    ttl/.style={font=\large,anchor=base,inner sep=0pt},
    txt/.style={font=\large,anchor=base west,inner sep=0pt},
    key/.style={draw,line width=0.6pt,minimum size=7pt,inner sep=0pt,anchor=south west}]

  \foreach \r in {0,...,3}{\foreach \c in {0,...,4}{
    \pgfmathtruncatemacro{\s}{4+mod(37*\r+17*\c+5,23)}
    \fill[black!\s] (14+12*\c,15.25*\r) rectangle ++(12,15.25);}}
  \foreach \c in {1,...,4} \draw[line width=0.4pt] (14+12*\c,0) -- ++(0,61);
  \foreach \r in {1,2,3} \draw[line width=0.4pt] (14,15.25*\r) -- ++(60,0);
  \draw (14,0) rectangle (74,61);
  \node[lbl] at (3,30.5) {$m$};
  \node[lbl] at (44,-12) {$N$};
  \node[ttl] at (44,96) {$\D$};

  \draw[-tip] (82,30.5) -- (120,30.5);
  \node[lbl,anchor=south] at (102,34) {Embed};

  \encblock{150}{0}{12}{61}{26}{encquery}
  \encblock{168}{0}{62}{61}{26}{white}
  \node[lbl] at (141,30.5) {$m$};
  \node[lbl] at (199,-12) {$N$};
  \node[lbl,anchor=south east] at (161,77) {$d_h$};
  \node[ttl] at (203,96) {$Y^{0}$};
  \draw[-tip] (156,-27) -- (156,-4);
  \node[lbl,anchor=north] at (156,-29) {Query vector\\of zeros};

  \encshift{268}{40}

  \draw[rounded corners=20] (302,-18) rectangle (548,101);
  \foreach \y in {0,16.4,32.8,49.2} \encblock{318}{\y}{78}{11.6}{26}{encattn}
  \draw[tip-tip] (318,-8) -- (396,-8);
  \foreach \x in {452,467,482,497} \encblock{\x}{0}{11}{61}{26}{encattn}
  \draw[tip-tip] (441,0) -- (441,61);
  \node[lbl,anchor=south east] at (537,-14) {$\times 2$};
  \draw[-tip] (357,-27) -- (357,-12);
  \node[lbl,anchor=north] at (357,-29) {Attention across\\samples};
  \draw[-tip] (480,-27) -- (480,-5);
  \node[lbl,anchor=north] at (480,-29) {Attention across\\variables};

  \encshift{560}{40}

  \foreach \y in {0,16.4,32.8,49.2}{
    \encblock{594}{\y}{9.5}{11.6}{26}{encquery}
    \encblock{610}{\y}{62}{11.6}{26}{enctoken}}
  \node[ttl] at (646,96) {$Y^{R}$};

  \node[lbl] at (712,40) {$=$};
  \encblock{726}{-2.4}{10}{65.6}{26}{encsum}
  \foreach \y in {14,30.4,46.8} \draw[line width=0.4pt] (726,\y) -- ++(10,0) -- ++(26,26);
  \node[ttl] at (744,96) {$H$};
  \node[txt] (xa) at (580,-42) {Q\,=\,};
  \node[key,fill=encquery] (kq) at (xa.base east) {};
  \node[txt] (xb) at (kq.south east) {\quad K\,=\,V\,=\,};
  \node[key,fill=enctoken] (kkv) at (xb.base east) {};
  \node[ttl] at (638,-61.3) {Cross-attention};
  \draw[-tip] ([yshift=1.5pt]kq.north) -- (598.75,-3);
  \draw[-tip] ([yshift=1.5pt]kkv.north) -- (641,-3);
\end{tikzpicture}}
\caption{The encoder of \omen{}. The dataset \(\D\) holds \(N\) samples of \(m\) variables. Each entry is standardized per variable and embedded into a vector of size \(d_h\) by a two layer perceptron. A query vector of zeros is added to the samples of each variable, which gives the tensor \(Y^{0}\in\R^{(N+1)\times m\times d_h}\). The tensor passes through \(R=4\) transformer layers. They alternate between attention across the samples of each variable and attention across the variables of each sample and the pair repeats twice (\(\times 2\)). For each variable \(X_i\), a final cross attention uses the sample tokens \(y^{R}_{n,i}\) as keys and values and the query token \(y^{R}_{0,i}\) as the query. Its output \(h_i\) is the \(i\)th row of \(H=\Enc_\phi(\D)\in\R^{m\times d_h}\).}
\label{fig:encoder}
\end{figure}

%% file: figures/omen_decoder.tex
\begin{figure}[htbp]
\centering
\definecolor{encattn}{RGB}{155,155,155}   
\definecolor{encsum}{RGB}{225,190,106}    
\definecolor{decplaced}{RGB}{86,180,233}  
\definecolor{decz}{RGB}{204,121,167}      
\definecolor{decnext}{RGB}{213,94,0}      
\newcommand{\encblock}[6]{%
  \draw[fill=#6] (#1,#2) -- ++(#3,0) -- ++(#5,#5) -- ++(0,#4) -- ++(-#3,0) -- ++(-#5,-#5) -- cycle;
  \draw (#1,#2+#4) -- ++(#3,0) -- ++(#5,#5) (#1+#3,#2) -- ++(0,#4);}
\newcommand{\encshift}[2]{
  \draw (#1,#2-5) -- ++(12,0) -- ++(0,-5) -- ++(8,10) -- ++(-8,10) -- ++(0,-5) -- ++(-12,0) -- cycle;}
\newcommand{\decrows}[1]{
  \foreach \y in {14,30.4,46.8} \draw[line width=0.4pt] (#1,\y) -- ++(10,0) -- ++(26,26);}
\newcommand{\decmask}[3]{
  \begin{scope}
    \clip (#1,#2) rectangle ++(#3,16.4);
    \foreach \k in {0,4,...,72} \draw[line width=0.4pt,black!50] (#1+\k-16.4,#2) -- ++(16.4,16.4);
  \end{scope}}
\resizebox{\textwidth}{!}{%
\begin{tikzpicture}[x=0.75pt,y=0.75pt,line width=0.75pt,
    tip/.tip={Computer Modern Rightarrow[length=5pt,width=7pt]},
    lbl/.style={font=\large,align=center,inner sep=1pt},
    ttl/.style={font=\large,anchor=base,inner sep=0pt},
    nd/.style={circle,draw,font=\large,minimum size=14.25pt,inner sep=0pt}]

  \foreach \i/\y in {1/55,2/38.6,3/22.2,4/5.8} \node[lbl] at (4,\y) {$\i$};
  \encblock{14}{-2.4}{10}{65.6}{26}{encsum}
  \decrows{14}
  \node[lbl,anchor=south east] at (25,79) {$d_h$};
  \node[ttl] at (32,96) {$H$};
  \node[lbl] at (62,40) {$+$};

  \foreach \y in {-2.4,30.4}
    \fill[decplaced] (74,\y) -- ++(10,0) -- ++(26,26) -- ++(0,16.4) -- ++(-26,-26) -- ++(-10,0) -- cycle;
  \encblock{74}{-2.4}{10}{65.6}{26}{none}
  \decrows{74}
  \node[ttl] at (92,96) {$e_{\mathrm{in}}\,/\,e_{\mathrm{out}}$};

  \encshift{122}{40}

  \draw[rounded corners=20] (152,-18) rectangle (236,101);
  \draw[tip-tip] (172,-2.4) -- (172,63.2);
  \encblock{184}{-2.4}{10}{65.6}{26}{encattn}
  \decrows{184}
  \node[lbl,anchor=south east] at (225,-14) {$\times 4$};
  \draw[-tip] (189,-27) -- (189,-5);
  \node[lbl,anchor=north] at (189,-29) {Attention across\\variables};
  \draw[-tip] (246,30.4) -- (284,30.4);
  \node[lbl,anchor=south] at (265,34) {LN};

  \encblock{294}{-2.4}{10}{65.6}{26}{decz}
  \decrows{294}
  \node[ttl] at (312,96) {$Z(U_t)$};

  \encshift{340}{40}

  \decmask{372}{-2.4}{40}
  \decmask{372}{30.4}{40}
  \fill[black!35] (375,51) rectangle ++(10.2,8);   
  \fill[decnext] (375,18.2) rectangle ++(23.8,8);  
  \foreach \y in {14,30.4,46.8} \draw[line width=0.4pt] (372,\y) -- ++(40,0);
  \draw (372,-2.4) rectangle (412,63.2);
  \node[lbl,anchor=west,text=decnext] at (414,22.2) {$\pi_t$};
  \node[ttl] at (392,96) {Order head};
  \draw[-tip] (392,-27) -- (392,-5);
  \node[lbl,anchor=north] at (392,-29) {Masked\\softmax};

  \foreach \y in {14,46.8}{\decmask{462}{\y}{52}\decmask{522}{\y}{13}}
  \foreach \c/\a/\pb/\pd in {0/0.55/0.9/0.1,1/0.25/0.7/0.6,2/0.12/0.2/0.9,3/0.08/0.5/0.3}{
    \fill[black!35] (465+13*\c,32) rectangle ++(7,13.4*\pb);  
    \fill[black!35] (465+13*\c,-0.8) rectangle ++(7,13.4*\pd); 
    \fill[black!35] (465+13*\c,68) rectangle ++(7,26*\a);}
  \fill[decnext] (465,68) rectangle ++(7,14.3);     
  \draw[line width=0.4pt] (462,68) -- ++(52,0);
  \foreach \x in {475,488,501} \draw[line width=0.4pt] (\x,-2.4) -- ++(0,65.6);
  \foreach \y in {14,30.4,46.8} \draw[line width=0.4pt] (462,\y) -- ++(52,0) (522,\y) -- ++(13,0);
  \draw (462,-2.4) rectangle (514,63.2);
  \draw[decnext,line width=1.2pt] (462,-2.4) rectangle (475,63.2);
  \node[lbl,anchor=east] at (459,74) {$\alpha_{\phi,c}$};
  \fill[decnext] (522,30.4) rectangle ++(13,16.4);
  \foreach \y in {14,30.4,46.8} \draw[line width=0.4pt] (522,\y) -- ++(13,0);
  \draw (522,-2.4) rectangle (535,63.2);
  \node[lbl,anchor=south] at (528.5,66) {$S$};
  \node[ttl] at (498.5,96) {Parent-set head};
  \draw[-tip] (488,-27) -- (488,-5);
  \node[lbl,anchor=north] at (488,-29) {Bernoulli\\mixture};

  \encshift{547}{40}

  \node[nd,fill=decplaced] (n4) at (593,40) {$4$};
  \node[nd,fill=decplaced] (n2) at (645,40) {$2$};
  \node[nd,fill=decnext] (n3) at (697,40) {$3$};
  \node[nd,dashed] (n1) at (749,40) {$1$};
  \draw[-tip] (n4) -- (n2);
  \draw[-tip,decnext] (n2) -- (n3);
  \foreach \x/\p in {593/\pi_1,645/\pi_2,697/\pi_t} \node[lbl,anchor=north] at (\x,28) {$\p$};
  \node[ttl] at (671,96) {Graph after step $t$};

  \draw[-tip,rounded corners=10] (697,12) -- (697,-76) -- (79,-76) -- (79,-5);
  \node[lbl,anchor=south] at (620,-74) {$U_{t+1}=U_t\cup\{\pi_t\}$};
\end{tikzpicture}}
\caption{One step \(t\) of the decoder of \omen{}, for \(m=4\) variables and the placed set \(U_t=\{\pi_1,\pi_2\}=\{4,2\}\). The decoder adds to each node representation \(h_i\) a learned embedding of the placed indicator: \(e_{\mathrm{in}}\) if node \(i\) is placed (blue) and \(e_{\mathrm{out}}\) otherwise. 
}
\label{fig:decoder}
\end{figure}

%% file: tables/shift.tex
\begin{tabular}{lcccccccccc}
\toprule
 & \multicolumn{6}{c}{Linear} & \multicolumn{4}{c}{Nonlinear} \\
\cmidrule(lr){2-7}\cmidrule(lr){8-11}
Method & ER & SF & Dense & Gumbel & $m{=}50$ & Nonlin.\ Data & ER & SF & Dense & GP \\
\midrule
\texttt{OMEN} & 0.047 & 0.053 & 0.100 & 0.043 & 0.034 & 0.051 & \textbf{0.030} & \textbf{0.038} & \textbf{0.075} & 0.041 \\
\texttt{BCNP} & 0.052 & 0.059 & 0.101 & 0.048 & -- & 0.052 & 0.052 & 0.062 & 0.101 & 0.056 \\
\texttt{AVICI} & 0.047 & 0.054 & 0.101 & 0.043 & 0.031 & 0.053 & 0.037 & 0.049 & 0.087 & 0.045 \\
\texttt{SVI-DAG} & \textbf{0.036} & 0.049 & 0.083 & 0.041 & \textbf{0.018} & 0.049 & 0.049 & 0.057 & 0.093 & 0.046 \\
\texttt{BayesDAG} & 0.037 & \textbf{0.038} & \textbf{0.078} & \textbf{0.037} & 0.020 & \textbf{0.046} & 0.040 & 0.052 & 0.081 & \textbf{0.033} \\
\texttt{DDS} & 0.038 & 0.044 & 0.084 & 0.038 & \textbf{0.018} & \textbf{0.046} & 0.046 & 0.052 & 0.090 & 0.045 \\
\texttt{BCD} Nets & 0.059 & 0.066 & 0.116 & 0.056 & 0.030 & 0.058 & 0.061 & 0.072 & 0.122 & 0.061 \\
\texttt{DiBS} & 0.054 & 0.062 & 0.110 & 0.050 & 0.035 & 0.053 & 0.046 & 0.055 & 0.098 & 0.044 \\
\midrule
\textit{Empty graph} & 0.077 & 0.085 & 0.130 & 0.067 & 0.037 & 0.067 & 0.067 & 0.078 & 0.125 & 0.067 \\
\bottomrule
\end{tabular}

%% file: tables/sachs.tex
\begin{table}[H]
\centering
\caption{\small Performance on the Sachs data as mean and standard error over the
8 evaluation partitions with DAG metrics. Best result per metric in \textbf{bold}.
$\downarrow$: lower is better; $\uparrow$: higher is better. The last row is the reference.}
\label{tab:sachs}
\begingroup
\def\omentablescale{0.75}
\normalsize
\setlength{\tabcolsep}{1.5pt}
\renewcommand{\arraystretch}{1.12}
\makebox[\textwidth][c]{%
\scalebox{\omentablescale}{%
\begin{tabular}{@{}l*{5}{c}@{}}
\toprule
Method
& Brier $\downarrow$ & E-SHD $\downarrow$ & E-F1 $\uparrow$
& AUROC $\uparrow$ & Edge log-prob $\uparrow$ \\
\midrule
\texttt{OMEN}
& \omenscore{0.1489}{0.0026} & \omenscore{25.2}{0.2} & \omenscore{0.192}{0.009}
& \omenscore{0.639}{0.008} & \omenscore{-56.9}{1.0} \\
\texttt{BCNP}
& \omenbold{0.1401}{0.0006} & \omenscore{25.3}{0.2} & \omenscore{0.131}{0.002}
& \omenscore{0.533}{0.016} & \omenbold{-51.2}{0.3} \\
\texttt{AVICI}
& \omenscore{0.1413}{0.0026} & \omenbold{19.8}{0.2} & \omenscore{0.133}{0.012}
& \omenbold{0.719}{0.015} & \omenscore{-59.1}{1.9} \\
\texttt{SVI-DAG}
& \omenscore{0.1791}{0.0053} & \omenscore{33.4}{0.4} & \omenbold{0.203}{0.010}
& \omenscore{0.505}{0.018} & \omenscore{-71.4}{2.5} \\
\texttt{BayesDAG}
& \omenscore{0.1637}{0.0027} & \omenscore{19.9}{0.4} & \omenscore{0.112}{0.014}
& \omenscore{0.540}{0.013} & \omenscore{-124.3}{2.1} \\
\texttt{DDS}
& \omenscore{0.1559}{0.0062} & \omenscore{25.5}{0.5} & \omenscore{0.158}{0.015}
& \omenscore{0.517}{0.016} & \omenscore{-62.7}{2.9} \\
\texttt{BCD} Nets
& \omenscore{0.1570}{0.0023} & \omenscore{21.7}{0.4} & \omenscore{0.121}{0.008}
& \omenscore{0.540}{0.027} & \omenscore{-93.9}{3.6} \\
\texttt{DiBS}
& \omenscore{0.1478}{0.0022} & \omenscore{29.9}{0.3} & \omenscore{0.197}{0.005}
& \omenscore{0.551}{0.016} & \omenscore{-60.0}{1.4} \\
\midrule
\textit{Empty graph}
& \omenscore{0.1636}{0.0000} & \omenscore{18.0}{0.0} & \omenscore{0.000}{0.000}
& \omenscore{0.500}{0.000} & \omenscore{-136.9}{0.0} \\
\bottomrule
\end{tabular}%
}
}
\endgroup
\end{table}

%% file: tables/ablations.tex
\begin{table}[h]
\centering
\small
\caption{\small Single-change ablations of \omen{} meta-trained on linear data at \(m=25\). Each value is the variant minus \omen{} on identical linear-Gaussian evaluation datasets, as mean and standard error of the paired difference over all sample sizes (CPDAG scoring). Positive Brier and E-SHD differences and negative E-F1 and AUROC differences favour \omen{}.}
\label{tab:ablation-p25}
\begingroup
\def\omentablescale{0.8}
\normalsize
\setlength{\tabcolsep}{1.5pt}
\renewcommand{\arraystretch}{1.12}
\makebox[\textwidth][c]{%
\scalebox{\omentablescale}{%
\begin{tabular}{@{}l*{5}{c}@{}}
\toprule
Change to \texttt{OMEN} & $\Delta$Brier & $\Delta$E-SHD & $\Delta$E-F1 & $\Delta$AUROC \\
\midrule
Plackett--Luce (PL) order & $+0.0010 \pm 0.0005$ & $+0.35 \pm 0.38$ & $-0.013 \pm 0.004$ & $-0.004 \pm 0.005$ \\
Order-independent edges & $+0.0018 \pm 0.0005$ & $-0.38 \pm 0.28$ & $-0.017 \pm 0.004$ & $-0.008 \pm 0.004$ \\
One parent-set component & $-0.0005 \pm 0.0004$ & $-1.34 \pm 0.24$ & $+0.003 \pm 0.003$ & $0.000 \pm 0.003$ \\
BCNP training loss & $+0.0181 \pm 0.0021$ & $-1.27 \pm 1.75$ & $-0.223 \pm 0.025$ & $-0.253 \pm 0.022$ \\
\bottomrule
\end{tabular}
}
}
\endgroup
\end{table}

%% file: tables/cost.tex
\begin{wraptable}[10]{r}{0.25\textwidth}
\vspace{-2.2em}
\centering
{\let\normalsize\scriptsize
\caption{\scriptsize Wall time (s) per dataset at \(m=25\) and \(N=1000\), from standardized data to \(N_e=1000\) graph samples on one L40S GPU. Fastest in \textbf{bold}}
\label{tab:cost}}
\begingroup
\def\omentablescale{0.7}
\normalsize
\setlength{\tabcolsep}{1.5pt}
\renewcommand{\arraystretch}{1.12}
\makebox[\linewidth][c]{%
\scalebox{\omentablescale}{%
\begin{tabular}{@{}lrr@{}}
\toprule
 & Linear $\downarrow$ & Nonlinear $\downarrow$ \\
\midrule
\texttt{OMEN} & 25 & 25 \\
\texttt{BCNP} & 13 & \textbf{4} \\
\texttt{AVICI} & \textbf{8} & 8 \\
\texttt{SVI-DAG} & 495 & 445 \\
\texttt{BayesDAG} & 248 & 537 \\
\texttt{DDS} & 403 & 395 \\
\texttt{BCD Nets} & 1240 & 805 \\
\texttt{DiBS} & 22 & 590 \\
\bottomrule
\end{tabular}
}
}
\endgroup
\vspace{5em}
\end{wraptable}

%% file: figures/omen_training.tex
\begin{figure}[htbp]
\centering
\definecolor{trblue}{RGB}{0,114,178}     
\definecolor{trorange}{RGB}{213,94,0}    
\definecolor{trsky}{RGB}{86,180,233}     
\definecolor{trsum}{RGB}{225,190,106}    
\newcommand{\trbox}[7]{%
  \draw[rounded corners=4pt,fill=white,draw=#5!35,line width=0.6pt] (#1,#2) rectangle ++(#3,#4);
  \node[circle,fill=#5,text=white,font=\scriptsize\bfseries,minimum size=9pt,inner sep=0pt]
    at (#1+8.5,#2+#4-9) {#6};
  \node[anchor=west,font=\small,inner sep=0pt] at (#1+15,#2+#4-9) {#7};}
\newcommand{\trflow}[4]{%
  \fill[#4] (#1-4.5*#3,#2-2.2) -- ++(4.5*#3,0) -- ++(0,-2.8) -- ++(4.5*#3,5) -- ++(-4.5*#3,5)
    -- ++(0,-2.8) -- ++(-4.5*#3,0) -- cycle;}
\newcommand{\trdata}[3]{%
  \foreach \r in {0,...,3}{\foreach \c in {1,...,#3}{
    \pgfmathtruncatemacro{\s}{6+mod(37*\r+17*\c+5,26)}
    \fill[black!\s] (#1+5*\c-5,#2+5*\r) rectangle ++(5,5);}}
  \draw[line width=0.4pt] (#1,#2) rectangle ++(5*#3,20);}
\resizebox{\textwidth}{!}{%
\begin{tikzpicture}[x=1pt,y=1pt,line width=0.6pt,
    tip/.tip={Computer Modern Rightarrow[length=3.2pt,width=4.5pt]},
    nd/.style={circle,draw,fill=white,font=\scriptsize,minimum size=10.5pt,inner sep=0pt},
    txt/.style={font=\footnotesize,inner sep=0pt},
    sml/.style={font=\scriptsize,inner sep=0pt}]

  \draw[rounded corners=7pt,fill=trblue!6,draw=trblue!45,line width=0.7pt] (0,112) rectangle (430,218);
  \node[anchor=west,font=\small\bfseries,text=trblue!85!black,inner sep=0pt] at (8,209)
    {(a) Simulating One Stored Dataset};
  \node[anchor=east,font=\footnotesize,text=trblue!85!black,inner sep=0pt] at (422,209)
    {Offline, 500,000 Datasets For Each Condition};

  \trbox{6}{120}{78.5}{80}{trblue}{1}{Order}
  \foreach \k/\v in {0/4,1/2,2/3,3/1}{
    \node[nd] at (16.75+19*\k,166) {$\v$};
    \pgfmathtruncatemacro{\t}{\k+1}
    \node[sml] at (16.75+19*\k,154.5) {$\pi_{\t}$};}
  \node[txt] at (45.25,133) {$\pi\sim\Uniform(\Sym)$};

  \trflow{90.5}{160}{1}{trblue!70}

  \trbox{96.5}{120}{78.5}{80}{trblue}{2}{Skeleton}
  \node[nd] (s4) at (122.75,176) {$4$};
  \node[nd] (s2) at (148.75,176) {$2$};
  \node[nd] (s3) at (148.75,152) {$3$};
  \node[nd] (s1) at (122.75,152) {$1$};
  \draw (s4) -- (s2) -- (s3) -- (s1) -- (s4);
  \node[sml] at (135.75,133) {$s\in\{m,\dots,2m\}$ edges};

  \trflow{181}{160}{1}{trblue!70}

  \trbox{187}{120}{78.5}{80}{trblue}{3}{Orient along $\pi$}
  \foreach \k/\v in {0/4,1/2,2/3,3/1} \node[nd] (o\v) at (197.75+19*\k,160) {$\v$};
  \draw[-tip] (o4) -- (o2);
  \draw[-tip,trorange,line width=0.8pt] (o2) -- (o3);
  \draw[-tip] (o3) -- (o1);
  \draw[-tip] (o4) to[out=50,in=130] (o1);
  \foreach \k in {1,...,4} \node[sml] at (178.75+19*\k,148.5) {$\pi_{\k}$};
  \node[txt] at (226.25,133) {$A=A\odot M(\pi)$};

  \trflow{271.5}{160}{1}{trblue!70}

  \trbox{277.5}{120}{78.5}{80}{trblue}{4}{Sample}
  \node[sml] at (316.75,176) {$X_i=f_i\bigl(X_{\pa(i)}\bigr)+\epsilon_i$};
  \trdata{289.75}{144}{11}
  \node[sml,anchor=east] at (287,154) {$m$};
  \node[txt] at (316.75,133) {$1{,}000$ samples};

  \trflow{363}{160}{1}{trblue!70}

  \trbox{370}{120}{54}{80}{trblue}{5}{Store}
  \fill[trblue!18] (383,156) rectangle (411,176);
  \fill[trblue!18] (397,156) ellipse (14 and 4);
  \draw (383,176) -- (383,156) arc[start angle=180,end angle=360,x radius=14,y radius=4] -- (411,176);
  \draw[line width=0.4pt] (383,169.3) arc[start angle=180,end angle=360,x radius=14,y radius=4];
  \draw[line width=0.4pt] (383,162.6) arc[start angle=180,end angle=360,x radius=14,y radius=4];
  \draw[fill=trblue!32] (397,176) ellipse (14 and 4);
  \node[txt] at (397,141) {$(\D,A,\pi)$};
  \node[sml] at (397,131) {$N=1{,}000$};

  \draw[rounded corners=7pt,fill=trorange!5,draw=trorange!45,line width=0.7pt] (0,-20) rectangle (430,106);
  \node[anchor=west,font=\small\bfseries,text=trorange!85!black,inner sep=0pt] at (8,97)
    {(b) One Training Step};

  \draw[-{Latex[length=5pt,width=6pt]},line width=1.6pt,trblue!70] (397,120) -- (397,87);

  \trbox{370}{6}{54}{80}{trorange}{1}{Batch}
  \foreach \k in {2,1,0}{
    \draw[fill=white,line width=0.5pt] (383+3*\k,34+3*\k) rectangle ++(24,18);
    \fill[black!12] (385+3*\k,36+3*\k) rectangle ++(20,14);}
  \node[txt] at (397,22) {$b=1,\dots,B$};

  \trflow{363}{46}{-1}{trorange!70}

  \trbox{277.5}{6}{78.5}{80}{trorange}{2}{Subsample}
  \trdata{289.75}{44}{7}
  \foreach \r in {0,...,3} \fill[black!4] (324.75,44+5*\r) rectangle ++(20,5);
  \draw[line width=0.4pt,dashed,black!45] (324.75,44) rectangle ++(20,20);
  \draw[line width=0.5pt] (289.75,40) -- ++(0,2) (289.75,41) -- ++(35,0) (324.75,40) -- ++(0,2);
  \node[sml] at (307.25,35) {$N$};
  \node[txt] at (316.75,25) {$N\in\{10,\dots,1000\}$};
  \node[txt] at (316.75,14.5) {Standardize each $X_i$};

  \trflow{271.5}{46}{-1}{trorange!70}

  \trbox{187}{6}{78.5}{80}{trorange}{3}{Encode}
  \draw[fill=trsum] (214,38) -- ++(8,0) -- ++(12,12) -- ++(0,20) -- ++(-8,0) -- ++(-12,-12) -- cycle;
  \draw (214,58) -- ++(8,0) -- ++(12,12) (222,38) -- ++(0,20);
  \foreach \y in {43,48,53} \draw[line width=0.3pt] (214,\y) -- ++(8,0) -- ++(12,12);
  \node[txt,anchor=west] at (238,50) {$H$};
  \node[txt] at (226.25,25) {$H=\Enc_\phi(\D)$};
  \node[sml] at (226.25,14.5) {Fig.~\ref{fig:encoder}};

  \trflow{181}{46}{-1}{trorange!70}

  \trbox{96.5}{6}{78.5}{80}{trorange}{4}{Teacher forcing}
  \foreach \k/\v in {0/4,1/2,2/3,3/1} \node[sml] at (135.75+7.5*\k,67) {$\v$};
  \foreach \t in {0,...,3}{
    \node[sml,anchor=east] at (130,58.5-7.5*\t) {$U_{\the\numexpr\t+1\relax}$};
    \foreach \k in {0,...,3}{
      \ifnum\k<\t \fill[trsky] (132+7.5*\k,54.75-7.5*\t) rectangle ++(7.5,7.5);\fi
      \ifnum\k=\t \fill[trorange] (132+7.5*\k,54.75-7.5*\t) rectangle ++(7.5,7.5);\fi}}
  \foreach \k in {1,2,3} \draw[line width=0.3pt] (132+7.5*\k,32.25) -- ++(0,30)
                                                 (132,32.25+7.5*\k) -- ++(30,0);
  \draw[line width=0.5pt] (132,32.25) rectangle ++(30,30);
  \node[txt] at (135.75,25) {One decoder call};
  \node[sml] at (135.75,14.5) {Fig.~\ref{fig:decoder}};

  \trflow{90.5}{46}{-1}{trorange!70}

  \trbox{6}{6}{78.5}{80}{trorange}{5}{Loss}
  \node[txt] at (45.25,62) {$-\log q_\phi(\pi,A\mid\D)$};
  \node[sml] at (45.25,51) {Sum of $2m$ log-masses,};
  \node[sml] at (45.25,43) {mean over the batch,};
  \node[sml] at (45.25,35) {divided by $m$};
  \node[font=\small,text=trorange!85!black,inner sep=0pt] at (45.25,20) {$\widehat{\mathcal{J}}(\phi)$};

  \draw[-tip,trorange,dashed,line width=0.8pt] (45.25,6) -- (45.25,-9) -- (226.25,-9) -- (226.25,5);
  \draw[-tip,trorange,dashed,line width=0.8pt] (135.75,-9) -- (135.75,5);
  \fill[trorange] (135.75,-9) circle (1.3pt);
  \node[sml,anchor=west,text=trorange!85!black] at (236,-9)
    {Gradient step on $\phi$ with $\nabla_\phi\widehat{\mathcal{J}}(\phi)$};
\end{tikzpicture}}
\caption{Simulated data and one training step of \omen{}, for \(m=4\) variables and the order \(\pi=(4,2,3,1)\) of Fig.~\ref{fig:decoder}.}
\label{fig:training}
\end{figure}
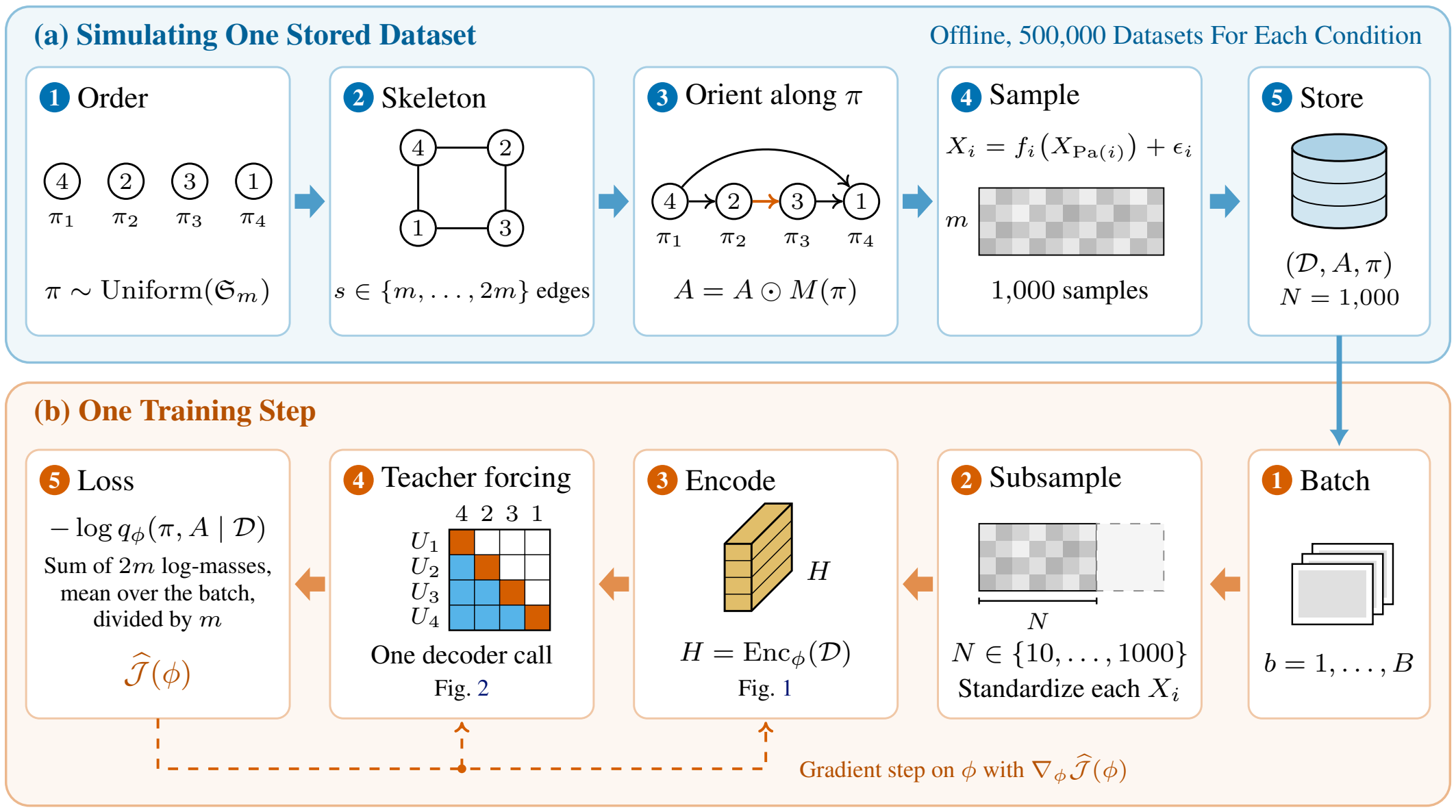

%% file: tables/syntren.tex
\begin{table}[H]
\centering
\caption{\small Performance on the SynTReN data as mean and standard error over the
10 datasets of \citet{lachapelle2019gradient} with DAG metrics. Best result per metric in \textbf{bold}.
$\downarrow$: lower is better; $\uparrow$: higher is better.}
\label{tab:syntren}
\begingroup
\def\omentablescale{0.8}
\normalsize
\setlength{\tabcolsep}{1.5pt}
\renewcommand{\arraystretch}{1.12}
\makebox[\textwidth][c]{%
\scalebox{\omentablescale}{%
\begin{tabular}{@{}l*{5}{c}@{}}
\toprule
Method
& Brier $\downarrow$ & E-SHD $\downarrow$ & E-F1 $\uparrow$
& AUROC $\uparrow$ & Edge log-prob $\uparrow$ \\
\midrule
\texttt{OMEN}
& \omenscore{0.0550}{0.0029} & \omenscore{51.6}{1.1} & \omenbold{0.176}{0.011}
& \omenscore{0.802}{0.020} & \omenscore{-79.0}{3.3} \\
\texttt{BCNP}
& \omenscore{0.0595}{0.0028} & \omenscore{56.8}{1.2} & \omenscore{0.108}{0.006}
& \omenscore{0.705}{0.022} & \omenscore{-87.9}{3.2} \\
\texttt{AVICI}
& \omenbold{0.0528}{0.0026} & \omenbold{35.8}{1.2} & \omenscore{0.126}{0.011}
& \omenscore{0.805}{0.021} & \omenbold{-74.8}{3.3} \\
\texttt{SVI-DAG}
& \omenscore{0.0744}{0.0030} & \omenscore{82.3}{1.4} & \omenscore{0.160}{0.009}
& \omenbold{0.809}{0.023} & \omenscore{-106.0}{2.8} \\
\texttt{BayesDAG}
& \omenscore{0.0908}{0.0029} & \omenscore{62.7}{1.7} & \omenscore{0.157}{0.020}
& \omenscore{0.677}{0.025} & \omenscore{-123.4}{4.7} \\
\texttt{DDS}
& \omenscore{0.0652}{0.0032} & \omenscore{68.5}{1.9} & \omenscore{0.141}{0.011}
& \omenscore{0.742}{0.030} & \omenscore{-94.7}{3.5} \\
\texttt{BCD} Nets
& \omenscore{0.0617}{0.0034} & \omenscore{42.0}{1.4} & \omenscore{0.134}{0.013}
& \omenscore{0.676}{0.031} & \omenscore{-104.2}{6.8} \\
\texttt{DiBS}
& \omenscore{0.0642}{0.0030} & \omenscore{53.4}{1.2} & \omenscore{0.161}{0.016}
& \omenscore{0.725}{0.026} & \omenscore{-98.9}{6.6} \\
\bottomrule
\end{tabular}%
}
}
\endgroup
\end{table}

%% file: tables/full_lin_er_p25.tex
\begin{table}[H]
\centering
\caption{Results on linear data on ER DAGs with \(m=25\) nodes and
\(s=40\) edges. Best result per sample size and metric in
\textcolor{omenorange}{\textbf{bold and orange}}. Second best in
\underline{\textit{underlined italics}}.
Mean $\pm$ standard error over five evaluation datasets.
$\downarrow$: lower is better; $\uparrow$: higher is better.}
\label{tab:full-lin-er-p25}
\begingroup
\def\omentablewidth{\textwidth}
\normalsize
\setlength{\tabcolsep}{1.5pt}
\renewcommand{\arraystretch}{1.12}
\resizebox{\omentablewidth}{!}{%
\begin{tabular}{@{}c@{}}
\begin{tabular}[t]{@{}l*{5}{c}@{}}
\toprule
\multicolumn{6}{c}{\textbf{(a) $N=10$}} \\
\addlinespace[2pt]
Method
& Brier $\downarrow$ & E-SHD $\downarrow$ & E-F1 $\uparrow$
& AUROC $\uparrow$ & Edge log-prob $\uparrow$ \\
\midrule
\texttt{OMEN}
& \omensecond{0.0679}{0.0015} & \omenscore{71.4}{0.2} & \omenscore{0.086}{0.004}
& \omenscore{0.600}{0.030} & \omensecond{-145.3}{1.5} \\
\texttt{BCNP}
& \omenbest{0.0675}{0.0017} & \omenscore{71.2}{0.7} & \omenscore{0.093}{0.003}
& \omenbest{0.621}{0.005} & \omenbest{-143.2}{0.9} \\
\texttt{AVICI}
& \omenscore{0.0691}{0.0017} & \omenscore{54.1}{0.1} & \omenscore{0.059}{0.002}
& \omenscore{0.583}{0.023} & \omenscore{-156.8}{1.2} \\
\texttt{SVI-DAG}
& \omenscore{0.0712}{0.0014} & \omenscore{83.7}{0.4} & \omensecond{0.102}{0.006}
& \omensecond{0.618}{0.017} & \omenscore{-150.5}{1.4} \\
\texttt{BayesDAG}
& \omenscore{0.0738}{0.0020} & \omensecond{40.3}{0.0} & \omenscore{0.003}{0.000}
& \omenscore{0.505}{0.025} & \omenscore{-286.4}{4.5} \\
\texttt{DDS}
& \omenscore{0.1277}{0.0008} & \omenscore{189.6}{0.5} & \omenbest{0.121}{0.003}
& \omenscore{0.529}{0.016} & \omenscore{-254.3}{0.4} \\
\texttt{BCD} Nets
& \omenscore{0.0740}{0.0019} & \omenbest{40.0}{0.0} & \omenscore{0.000}{0.000}
& \omenscore{0.500}{0.000} & \omenscore{-304.4}{0.0} \\
\texttt{DiBS}
& \omenscore{0.0734}{0.0021} & \omenscore{41.8}{0.4} & \omenscore{0.087}{0.017}
& \omenscore{0.558}{0.010} & \omenscore{-273.6}{4.4} \\
\midrule
\addlinespace[3pt]
\multicolumn{6}{c}{\textbf{(b) $N=32$}} \\
\addlinespace[2pt]
Method
& Brier $\downarrow$ & E-SHD $\downarrow$ & E-F1 $\uparrow$
& AUROC $\uparrow$ & Edge log-prob $\uparrow$ \\
\midrule
\texttt{OMEN}
& \omenscore{0.0702}{0.0011} & \omenscore{68.9}{0.4} & \omenscore{0.110}{0.004}
& \omenscore{0.673}{0.024} & \omenscore{-140.4}{1.9} \\
\texttt{BCNP}
& \omensecond{0.0687}{0.0015} & \omenscore{65.4}{0.6} & \omenscore{0.126}{0.009}
& \omenscore{0.672}{0.029} & \omensecond{-140.0}{3.4} \\
\texttt{AVICI}
& \omenscore{0.0694}{0.0011} & \omenscore{51.5}{0.5} & \omenscore{0.098}{0.005}
& \omensecond{0.726}{0.030} & \omenscore{-145.4}{3.6} \\
\texttt{SVI-DAG}
& \omenbest{0.0654}{0.0014} & \omenscore{55.7}{0.4} & \omenbest{0.184}{0.005}
& \omenbest{0.760}{0.022} & \omenbest{-132.7}{3.0} \\
\texttt{BayesDAG}
& \omenscore{0.0780}{0.0007} & \omenscore{40.4}{0.1} & \omenscore{0.004}{0.001}
& \omenscore{0.514}{0.022} & \omenscore{-280.2}{4.6} \\
\texttt{DDS}
& \omenscore{0.0891}{0.0008} & \omenscore{137.5}{0.6} & \omenscore{0.120}{0.002}
& \omenscore{0.557}{0.018} & \omenscore{-189.4}{0.9} \\
\texttt{BCD} Nets
& \omenscore{0.0783}{0.0007} & \omensecond{40.0}{0.0} & \omenscore{0.000}{0.000}
& \omenscore{0.500}{0.000} & \omenscore{-304.4}{0.0} \\
\texttt{DiBS}
& \omenscore{0.0696}{0.0016} & \omenbest{39.0}{0.2} & \omensecond{0.177}{0.014}
& \omenscore{0.651}{0.020} & \omenscore{-237.0}{8.0} \\
\midrule
\addlinespace[3pt]
\multicolumn{6}{c}{\textbf{(c) $N=100$}} \\
\addlinespace[2pt]
Method
& Brier $\downarrow$ & E-SHD $\downarrow$ & E-F1 $\uparrow$
& AUROC $\uparrow$ & Edge log-prob $\uparrow$ \\
\midrule
\texttt{OMEN}
& \omenscore{0.0617}{0.0025} & \omenscore{61.8}{1.0} & \omenscore{0.185}{0.007}
& \omenscore{0.776}{0.020} & \omenscore{-127.3}{1.4} \\
\texttt{BCNP}
& \omenscore{0.0609}{0.0028} & \omenscore{58.7}{0.8} & \omenscore{0.202}{0.015}
& \omenscore{0.786}{0.013} & \omensecond{-126.2}{2.1} \\
\texttt{AVICI}
& \omenscore{0.0602}{0.0032} & \omenscore{47.0}{0.6} & \omenscore{0.196}{0.017}
& \omensecond{0.840}{0.012} & \omenscore{-127.8}{3.6} \\
\texttt{SVI-DAG}
& \omenbest{0.0474}{0.0025} & \omenscore{41.8}{0.9} & \omenbest{0.385}{0.021}
& \omenbest{0.910}{0.014} & \omenbest{-101.1}{4.6} \\
\texttt{BayesDAG}
& \omenscore{0.0712}{0.0023} & \omensecond{39.3}{0.7} & \omenscore{0.182}{0.039}
& \omenscore{0.643}{0.031} & \omenscore{-262.7}{6.2} \\
\texttt{DDS}
& \omenscore{0.0672}{0.0026} & \omenscore{99.3}{0.9} & \omenscore{0.150}{0.009}
& \omenscore{0.766}{0.036} & \omenscore{-147.8}{2.7} \\
\texttt{BCD} Nets
& \omenscore{0.0603}{0.0023} & \omenscore{40.8}{0.6} & \omenscore{0.256}{0.008}
& \omenscore{0.803}{0.018} & \omenscore{-182.0}{11.0} \\
\texttt{DiBS}
& \omensecond{0.0555}{0.0016} & \omenbest{37.0}{0.5} & \omensecond{0.316}{0.018}
& \omenscore{0.836}{0.016} & \omenscore{-155.9}{9.9} \\
\bottomrule
\end{tabular}%
\hspace{1.5em}%
\begin{tabular}[t]{@{}l*{5}{c}@{}}
\toprule
\multicolumn{6}{c}{\textbf{(e) $N=1000$}} \\
\addlinespace[2pt]
Method
& Brier $\downarrow$ & E-SHD $\downarrow$ & E-F1 $\uparrow$
& AUROC $\uparrow$ & Edge log-prob $\uparrow$ \\
\midrule
\texttt{OMEN}
& \omenscore{0.0472}{0.0011} & \omenscore{45.7}{0.6} & \omenscore{0.377}{0.005}
& \omenscore{0.913}{0.012} & \omenscore{-93.8}{2.4} \\
\texttt{BCNP}
& \omenscore{0.0516}{0.0010} & \omenscore{48.6}{1.5} & \omenscore{0.315}{0.013}
& \omenscore{0.893}{0.011} & \omenscore{-103.4}{2.4} \\
\texttt{AVICI}
& \omenscore{0.0473}{0.0011} & \omenscore{40.5}{1.4} & \omenscore{0.364}{0.020}
& \omenscore{0.936}{0.013} & \omenscore{-96.1}{5.7} \\
\texttt{SVI-DAG}
& \omenbest{0.0363}{0.0027} & \omenbest{32.9}{1.7} & \omensecond{0.510}{0.027}
& \omenscore{0.970}{0.005} & \omenbest{-72.5}{4.2} \\
\texttt{BayesDAG}
& \omensecond{0.0369}{0.0043} & \omensecond{38.3}{1.7} & \omenbest{0.512}{0.027}
& \omenbest{0.973}{0.008} & \omensecond{-74.3}{5.9} \\
\texttt{DDS}
& \omenscore{0.0382}{0.0007} & \omenscore{47.3}{1.3} & \omenscore{0.392}{0.014}
& \omensecond{0.972}{0.003} & \omenscore{-79.9}{1.6} \\
\texttt{BCD} Nets
& \omenscore{0.0588}{0.0018} & \omenscore{39.6}{0.7} & \omenscore{0.322}{0.023}
& \omenscore{0.796}{0.023} & \omenscore{-192.0}{7.6} \\
\texttt{DiBS}
& \omenscore{0.0538}{0.0020} & \omenscore{38.4}{0.3} & \omenscore{0.326}{0.014}
& \omenscore{0.875}{0.009} & \omenscore{-133.7}{3.7} \\
\midrule
\addlinespace[3pt]
\multicolumn{6}{c}{\textbf{(f) $N=3162$}} \\
\addlinespace[2pt]
Method
& Brier $\downarrow$ & E-SHD $\downarrow$ & E-F1 $\uparrow$
& AUROC $\uparrow$ & Edge log-prob $\uparrow$ \\
\midrule
\texttt{OMEN}
& \omenscore{0.0434}{0.0020} & \omenscore{43.5}{0.6} & \omenscore{0.423}{0.010}
& \omenscore{0.931}{0.005} & \omenscore{-86.7}{1.9} \\
\texttt{BCNP}
& \omenscore{0.0526}{0.0008} & \omenscore{50.0}{1.7} & \omenscore{0.315}{0.014}
& \omenscore{0.889}{0.008} & \omenscore{-104.9}{1.4} \\
\texttt{AVICI}
& \omenscore{0.0480}{0.0028} & \omenscore{40.7}{1.0} & \omenscore{0.379}{0.015}
& \omenscore{0.924}{0.017} & \omenscore{-103.8}{9.8} \\
\texttt{SVI-DAG}
& \omensecond{0.0370}{0.0014} & \omenbest{33.9}{1.0} & \omenbest{0.505}{0.012}
& \omenscore{0.969}{0.003} & \omensecond{-74.8}{1.9} \\
\texttt{BayesDAG}
& \omenscore{0.0434}{0.0027} & \omenscore{53.4}{1.9} & \omenscore{0.443}{0.021}
& \omensecond{0.976}{0.008} & \omenscore{-87.6}{3.7} \\
\texttt{DDS}
& \omenbest{0.0350}{0.0008} & \omenscore{40.9}{1.1} & \omensecond{0.447}{0.016}
& \omenbest{0.978}{0.003} & \omenbest{-70.9}{2.6} \\
\texttt{BCD} Nets
& \omenscore{0.0654}{0.0009} & \omenscore{40.1}{1.1} & \omenscore{0.283}{0.019}
& \omenscore{0.738}{0.014} & \omenscore{-219.2}{5.8} \\
\texttt{DiBS}
& \omenscore{0.0526}{0.0026} & \omensecond{38.6}{0.8} & \omenscore{0.346}{0.021}
& \omenscore{0.909}{0.014} & \omenscore{-105.8}{6.5} \\
\midrule
\addlinespace[3pt]
\multicolumn{6}{c}{\textbf{(g) $N=10{,}000$}} \\
\addlinespace[2pt]
Method
& Brier $\downarrow$ & E-SHD $\downarrow$ & E-F1 $\uparrow$
& AUROC $\uparrow$ & Edge log-prob $\uparrow$ \\
\midrule
\texttt{OMEN}
& \omensecond{0.0377}{0.0008} & \omenscore{39.0}{1.3} & \omensecond{0.468}{0.009}
& \omenscore{0.940}{0.005} & \omensecond{-79.9}{1.3} \\
\texttt{BCNP}
& \omenscore{0.0485}{0.0017} & \omenscore{46.4}{1.5} & \omenscore{0.344}{0.016}
& \omenscore{0.915}{0.008} & \omenscore{-97.2}{2.0} \\
\texttt{AVICI}
& \omenscore{0.0458}{0.0026} & \omenscore{40.2}{1.8} & \omenscore{0.383}{0.031}
& \omenscore{0.932}{0.014} & \omenscore{-95.6}{7.0} \\
\texttt{SVI-DAG}
& \omenscore{0.0413}{0.0014} & \omenscore{38.8}{1.3} & \omenscore{0.460}{0.015}
& \omensecond{0.960}{0.006} & \omenscore{-81.3}{3.8} \\
\texttt{BayesDAG}
& \omenscore{0.0670}{0.0058} & \omenscore{77.2}{5.3} & \omenscore{0.346}{0.017}
& \omenscore{0.942}{0.011} & \omenscore{-122.1}{8.2} \\
\texttt{DDS}
& \omenbest{0.0305}{0.0013} & \omenbest{33.1}{0.9} & \omenbest{0.521}{0.014}
& \omenbest{0.978}{0.004} & \omenbest{-62.5}{2.2} \\
\texttt{BCD} Nets
& \omenscore{0.0623}{0.0010} & \omenscore{40.7}{0.4} & \omenscore{0.279}{0.017}
& \omenscore{0.717}{0.026} & \omenscore{-225.2}{7.9} \\
\texttt{DiBS}
& \omenscore{0.0469}{0.0005} & \omensecond{38.1}{0.4} & \omenscore{0.372}{0.008}
& \omenscore{0.943}{0.009} & \omenscore{-96.4}{3.6} \\
\bottomrule
\end{tabular}%
\\[6pt]
\begin{tabular}[t]{@{}l*{5}{c}@{}}
\toprule
\multicolumn{6}{c}{\textbf{(d) $N=316$}} \\
\addlinespace[2pt]
Method
& Brier $\downarrow$ & E-SHD $\downarrow$ & E-F1 $\uparrow$
& AUROC $\uparrow$ & Edge log-prob $\uparrow$ \\
\midrule
\texttt{OMEN}
& \omenscore{0.0556}{0.0015} & \omenscore{55.3}{1.4} & \omenscore{0.271}{0.017}
& \omenscore{0.830}{0.018} & \omenscore{-116.5}{3.7} \\
\texttt{BCNP}
& \omenscore{0.0554}{0.0010} & \omenscore{52.6}{0.8} & \omenscore{0.267}{0.007}
& \omenscore{0.863}{0.009} & \omenscore{-111.0}{2.7} \\
\texttt{AVICI}
& \omenscore{0.0490}{0.0010} & \omenscore{41.4}{0.6} & \omenscore{0.330}{0.013}
& \omenscore{0.917}{0.008} & \omenscore{-98.1}{2.6} \\
\texttt{SVI-DAG}
& \omensecond{0.0391}{0.0019} & \omensecond{34.3}{0.7} & \omensecond{0.480}{0.014}
& \omensecond{0.958}{0.006} & \omenbest{-77.3}{4.3} \\
\texttt{BayesDAG}
& \omenbest{0.0378}{0.0031} & \omenbest{28.8}{1.6} & \omenbest{0.559}{0.024}
& \omenbest{0.966}{0.005} & \omensecond{-81.6}{7.9} \\
\texttt{DDS}
& \omenscore{0.0531}{0.0014} & \omenscore{70.2}{0.8} & \omenscore{0.242}{0.008}
& \omenscore{0.930}{0.004} & \omenscore{-115.4}{2.8} \\
\texttt{BCD} Nets
& \omenscore{0.0613}{0.0013} & \omenscore{41.4}{0.5} & \omenscore{0.262}{0.028}
& \omenscore{0.820}{0.016} & \omenscore{-190.7}{8.9} \\
\texttt{DiBS}
& \omenscore{0.0545}{0.0014} & \omenscore{37.2}{0.4} & \omenscore{0.315}{0.013}
& \omenscore{0.885}{0.021} & \omenscore{-126.7}{6.2} \\
\bottomrule
\end{tabular}%
\end{tabular}%
}
\endgroup
\end{table}

%% file: tables/full_nl_er_p25.tex
\begin{table}[H]
\centering
\caption{Results on nonlinear data on ER DAGs with \(m=25\) nodes and
\(s=40\) edges. Best result per sample size and metric in
\textcolor{omenorange}{\textbf{bold and orange}}. Second best in
\underline{\textit{underlined italics}}.
Mean $\pm$ standard error over five evaluation datasets.
$\downarrow$: lower is better; $\uparrow$: higher is better.
\texttt{DiBS} at $N=10{,}000$ uses an acyclicity-penalty slope of $10$ ($=N/1000$)
instead of the default $1$, with which none of its 30 particles was acyclic on any seed.}
\label{tab:full-nl-er-p25}
\begingroup
\def\omentablewidth{\textwidth}
\normalsize
\setlength{\tabcolsep}{1.5pt}
\renewcommand{\arraystretch}{1.12}
\resizebox{\omentablewidth}{!}{%
\begin{tabular}{@{}c@{}}
\begin{tabular}[t]{@{}l*{5}{c}@{}}
\toprule
\multicolumn{6}{c}{\textbf{(a) $N=10$}} \\
\addlinespace[2pt]
Method
& Brier $\downarrow$ & E-SHD $\downarrow$ & E-F1 $\uparrow$
& AUROC $\uparrow$ & Edge log-prob $\uparrow$ \\
\midrule
\texttt{OMEN}
& \omenbest{0.0619}{0.0005} & \omenscore{71.1}{0.3} & \omensecond{0.077}{0.005}
& \omenbest{0.608}{0.024} & \omenbest{-145.1}{1.9} \\
\texttt{BCNP}
& \omensecond{0.0621}{0.0006} & \omenscore{69.4}{0.8} & \omenscore{0.069}{0.006}
& \omensecond{0.583}{0.035} & \omensecond{-146.6}{2.4} \\
\texttt{AVICI}
& \omenscore{0.0635}{0.0003} & \omenscore{54.3}{0.4} & \omenscore{0.045}{0.003}
& \omenscore{0.578}{0.028} & \omenscore{-158.9}{2.2} \\
\texttt{SVI-DAG}
& \omenscore{0.0639}{0.0007} & \omenscore{79.6}{0.5} & \omenscore{0.074}{0.005}
& \omenscore{0.522}{0.054} & \omenscore{-150.5}{2.4} \\
\texttt{BayesDAG}
& \omenscore{0.0666}{0.0000} & \omensecond{40.1}{0.0} & \omenscore{0.001}{0.000}
& \omenscore{0.495}{0.015} & \omenscore{-295.7}{1.3} \\
\texttt{DDS}
& \omenscore{0.1220}{0.0009} & \omenscore{200.5}{0.8} & \omenbest{0.111}{0.001}
& \omenscore{0.520}{0.026} & \omenscore{-254.7}{1.2} \\
\texttt{BCD} Nets
& \omenscore{0.0667}{0.0000} & \omenbest{40.0}{0.0} & \omenscore{0.000}{0.000}
& \omenscore{0.500}{0.000} & \omenscore{-304.4}{0.0} \\
\texttt{DiBS}
& \omenscore{0.0643}{0.0008} & \omenscore{56.0}{1.2} & \omenscore{0.072}{0.010}
& \omenscore{0.557}{0.027} & \omenscore{-226.0}{11.0} \\
\midrule
\addlinespace[3pt]
\multicolumn{6}{c}{\textbf{(b) $N=32$}} \\
\addlinespace[2pt]
Method
& Brier $\downarrow$ & E-SHD $\downarrow$ & E-F1 $\uparrow$
& AUROC $\uparrow$ & Edge log-prob $\uparrow$ \\
\midrule
\texttt{OMEN}
& \omenbest{0.0582}{0.0011} & \omenscore{66.2}{1.5} & \omensecond{0.138}{0.009}
& \omensecond{0.673}{0.025} & \omenbest{-135.7}{3.1} \\
\texttt{BCNP}
& \omenscore{0.0606}{0.0005} & \omenscore{66.7}{0.5} & \omenscore{0.091}{0.005}
& \omenscore{0.630}{0.004} & \omensecond{-142.0}{1.0} \\
\texttt{AVICI}
& \omenscore{0.0622}{0.0004} & \omenscore{52.8}{0.6} & \omenscore{0.066}{0.005}
& \omenscore{0.594}{0.024} & \omenscore{-157.5}{2.4} \\
\texttt{SVI-DAG}
& \omenscore{0.0621}{0.0006} & \omenscore{82.0}{0.3} & \omenscore{0.100}{0.004}
& \omenscore{0.617}{0.016} & \omenscore{-144.6}{1.4} \\
\texttt{BayesDAG}
& \omenscore{0.0671}{0.0002} & \omensecond{41.0}{0.3} & \omenscore{0.018}{0.008}
& \omenscore{0.526}{0.018} & \omenscore{-290.2}{4.0} \\
\texttt{DDS}
& \omenscore{0.0917}{0.0065} & \omenscore{159.4}{9.6} & \omenscore{0.104}{0.002}
& \omenscore{0.506}{0.026} & \omenscore{-207.6}{10.6} \\
\texttt{BCD} Nets
& \omenscore{0.0664}{0.0002} & \omenbest{40.3}{0.3} & \omenscore{0.006}{0.005}
& \omenscore{0.513}{0.008} & \omenscore{-297.0}{4.6} \\
\texttt{DiBS}
& \omensecond{0.0584}{0.0018} & \omenscore{64.6}{1.7} & \omenbest{0.163}{0.013}
& \omenbest{0.714}{0.037} & \omenscore{-161.6}{11.2} \\
\midrule
\addlinespace[3pt]
\multicolumn{6}{c}{\textbf{(c) $N=100$}} \\
\addlinespace[2pt]
Method
& Brier $\downarrow$ & E-SHD $\downarrow$ & E-F1 $\uparrow$
& AUROC $\uparrow$ & Edge log-prob $\uparrow$ \\
\midrule
\texttt{OMEN}
& \omenbest{0.0503}{0.0014} & \omenscore{57.7}{2.1} & \omenbest{0.248}{0.010}
& \omenbest{0.799}{0.014} & \omenbest{-115.5}{2.6} \\
\texttt{BCNP}
& \omenscore{0.0566}{0.0006} & \omenscore{62.3}{0.9} & \omenscore{0.146}{0.008}
& \omenscore{0.712}{0.015} & \omenscore{-132.3}{1.9} \\
\texttt{AVICI}
& \omenscore{0.0580}{0.0014} & \omenscore{50.8}{1.7} & \omenscore{0.145}{0.010}
& \omenscore{0.718}{0.019} & \omenscore{-142.6}{3.8} \\
\texttt{SVI-DAG}
& \omenscore{0.0562}{0.0015} & \omenscore{81.6}{0.7} & \omenscore{0.162}{0.010}
& \omenscore{0.741}{0.031} & \omensecond{-131.2}{2.9} \\
\texttt{BayesDAG}
& \omenscore{0.0593}{0.0016} & \omenbest{40.3}{0.9} & \omensecond{0.219}{0.017}
& \omenscore{0.632}{0.023} & \omenscore{-220.3}{9.3} \\
\texttt{DDS}
& \omenscore{0.0633}{0.0008} & \omenscore{104.7}{0.7} & \omenscore{0.115}{0.004}
& \omenscore{0.658}{0.025} & \omenscore{-152.1}{1.7} \\
\texttt{BCD} Nets
& \omenscore{0.0625}{0.0004} & \omensecond{41.6}{0.5} & \omenscore{0.098}{0.010}
& \omenscore{0.591}{0.020} & \omenscore{-244.8}{5.6} \\
\texttt{DiBS}
& \omensecond{0.0539}{0.0009} & \omenscore{65.9}{0.7} & \omenscore{0.207}{0.006}
& \omenbest{0.799}{0.009} & \omenscore{-132.3}{3.7} \\
\bottomrule
\end{tabular}%
\hspace{1.5em}%
\begin{tabular}[t]{@{}l*{5}{c}@{}}
\toprule
\multicolumn{6}{c}{\textbf{(e) $N=1000$}} \\
\addlinespace[2pt]
Method
& Brier $\downarrow$ & E-SHD $\downarrow$ & E-F1 $\uparrow$
& AUROC $\uparrow$ & Edge log-prob $\uparrow$ \\
\midrule
\texttt{OMEN}
& \omenbest{0.0298}{0.0011} & \omensecond{36.6}{1.8} & \omenbest{0.541}{0.016}
& \omenbest{0.927}{0.012} & \omenbest{-71.1}{3.7} \\
\texttt{BCNP}
& \omenscore{0.0517}{0.0002} & \omenscore{59.8}{1.1} & \omenscore{0.215}{0.003}
& \omenscore{0.801}{0.014} & \omenscore{-119.1}{2.0} \\
\texttt{AVICI}
& \omensecond{0.0368}{0.0017} & \omenbest{36.2}{1.0} & \omensecond{0.472}{0.016}
& \omensecond{0.893}{0.006} & \omensecond{-90.2}{3.6} \\
\texttt{SVI-DAG}
& \omenscore{0.0487}{0.0009} & \omenscore{80.9}{0.6} & \omenscore{0.243}{0.006}
& \omenscore{0.866}{0.021} & \omenscore{-116.0}{2.0} \\
\texttt{BayesDAG}
& \omenscore{0.0398}{0.0033} & \omenscore{45.0}{2.5} & \omenscore{0.457}{0.024}
& \omenscore{0.865}{0.016} & \omenscore{-100.8}{6.8} \\
\texttt{DDS}
& \omenscore{0.0463}{0.0019} & \omenscore{53.3}{2.2} & \omenscore{0.279}{0.020}
& \omensecond{0.893}{0.013} & \omenscore{-99.8}{4.1} \\
\texttt{BCD} Nets
& \omenscore{0.0611}{0.0013} & \omenscore{42.2}{0.8} & \omenscore{0.150}{0.022}
& \omenscore{0.644}{0.027} & \omenscore{-228.8}{6.4} \\
\texttt{DiBS}
& \omenscore{0.0455}{0.0012} & \omenscore{57.2}{0.7} & \omenscore{0.291}{0.010}
& \omenscore{0.891}{0.016} & \omenscore{-104.4}{5.4} \\
\midrule
\addlinespace[3pt]
\multicolumn{6}{c}{\textbf{(f) $N=3162$}} \\
\addlinespace[2pt]
Method
& Brier $\downarrow$ & E-SHD $\downarrow$ & E-F1 $\uparrow$
& AUROC $\uparrow$ & Edge log-prob $\uparrow$ \\
\midrule
\texttt{OMEN}
& \omenbest{0.0242}{0.0010} & \omenbest{30.1}{1.1} & \omenbest{0.616}{0.012}
& \omenbest{0.954}{0.010} & \omenbest{-57.7}{3.3} \\
\texttt{BCNP}
& \omenscore{0.0503}{0.0006} & \omenscore{58.6}{1.2} & \omenscore{0.231}{0.008}
& \omenscore{0.844}{0.011} & \omenscore{-112.3}{2.5} \\
\texttt{AVICI}
& \omensecond{0.0340}{0.0010} & \omensecond{34.5}{1.2} & \omensecond{0.494}{0.011}
& \omenscore{0.914}{0.011} & \omensecond{-82.5}{3.7} \\
\texttt{SVI-DAG}
& \omenscore{0.0465}{0.0011} & \omenscore{81.1}{0.9} & \omenscore{0.274}{0.005}
& \omenscore{0.903}{0.009} & \omenscore{-110.2}{1.8} \\
\texttt{BayesDAG}
& \omenscore{0.0465}{0.0033} & \omenscore{55.7}{3.0} & \omenscore{0.427}{0.023}
& \omenscore{0.899}{0.024} & \omenscore{-100.5}{10.2} \\
\texttt{DDS}
& \omenscore{0.0398}{0.0017} & \omenscore{44.3}{1.7} & \omenscore{0.367}{0.022}
& \omensecond{0.919}{0.012} & \omenscore{-86.5}{2.5} \\
\texttt{BCD} Nets
& \omenscore{0.0600}{0.0013} & \omenscore{41.9}{0.7} & \omenscore{0.160}{0.022}
& \omenscore{0.649}{0.023} & \omenscore{-227.0}{9.7} \\
\texttt{DiBS}
& \omenscore{0.0493}{0.0044} & \omenscore{54.8}{1.4} & \omenscore{0.315}{0.017}
& \omenscore{0.865}{0.036} & \omenscore{-122.3}{19.9} \\
\midrule
\addlinespace[3pt]
\multicolumn{6}{c}{\textbf{(g) $N=10{,}000$}} \\
\addlinespace[2pt]
Method
& Brier $\downarrow$ & E-SHD $\downarrow$ & E-F1 $\uparrow$
& AUROC $\uparrow$ & Edge log-prob $\uparrow$ \\
\midrule
\texttt{OMEN}
& \omenbest{0.0282}{0.0018} & \omenbest{31.7}{2.1} & \omenbest{0.584}{0.027}
& \omenbest{0.947}{0.004} & \omenbest{-64.2}{2.4} \\
\texttt{BCNP}
& \omenscore{0.0490}{0.0007} & \omenscore{55.8}{1.1} & \omenscore{0.245}{0.009}
& \omenscore{0.856}{0.009} & \omenscore{-107.8}{1.4} \\
\texttt{AVICI}
& \omensecond{0.0334}{0.0018} & \omensecond{32.0}{1.0} & \omensecond{0.519}{0.024}
& \omenscore{0.907}{0.014} & \omensecond{-83.5}{5.0} \\
\texttt{SVI-DAG}
& \omenscore{0.0484}{0.0011} & \omenscore{78.8}{1.5} & \omenscore{0.284}{0.005}
& \omenscore{0.900}{0.011} & \omenscore{-108.7}{2.0} \\
\texttt{BayesDAG}
& \omenscore{0.0657}{0.0055} & \omenscore{74.5}{4.7} & \omenscore{0.378}{0.024}
& \omenscore{0.884}{0.021} & \omenscore{-127.3}{10.1} \\
\texttt{DDS}
& \omenscore{0.0437}{0.0013} & \omenscore{42.3}{0.4} & \omenscore{0.362}{0.018}
& \omensecond{0.922}{0.006} & \omenscore{-93.0}{4.0} \\
\texttt{BCD} Nets
& \omenscore{0.0618}{0.0016} & \omenscore{41.5}{0.9} & \omenscore{0.162}{0.040}
& \omenscore{0.630}{0.046} & \omenscore{-236.8}{16.6} \\
\texttt{DiBS}
& \omenscore{0.0457}{0.0013} & \omenscore{54.1}{2.0} & \omenscore{0.292}{0.013}
& \omenscore{0.915}{0.011} & \omenscore{-94.1}{4.1} \\
\bottomrule
\end{tabular}%
\\[6pt]
\begin{tabular}[t]{@{}l*{5}{c}@{}}
\toprule
\multicolumn{6}{c}{\textbf{(d) $N=316$}} \\
\addlinespace[2pt]
Method
& Brier $\downarrow$ & E-SHD $\downarrow$ & E-F1 $\uparrow$
& AUROC $\uparrow$ & Edge log-prob $\uparrow$ \\
\midrule
\texttt{OMEN}
& \omenbest{0.0379}{0.0017} & \omenscore{47.9}{1.3} & \omensecond{0.406}{0.019}
& \omenbest{0.890}{0.018} & \omenbest{-88.2}{4.6} \\
\texttt{BCNP}
& \omenscore{0.0537}{0.0009} & \omenscore{62.8}{1.6} & \omenscore{0.188}{0.008}
& \omenscore{0.787}{0.022} & \omenscore{-122.8}{3.9} \\
\texttt{AVICI}
& \omenscore{0.0489}{0.0036} & \omenscore{45.8}{1.7} & \omenscore{0.298}{0.039}
& \omenscore{0.801}{0.029} & \omenscore{-120.6}{10.5} \\
\texttt{SVI-DAG}
& \omenscore{0.0493}{0.0018} & \omenscore{80.1}{0.9} & \omenscore{0.228}{0.012}
& \omenscore{0.877}{0.013} & \omenscore{-116.4}{3.0} \\
\texttt{BayesDAG}
& \omensecond{0.0436}{0.0035} & \omenbest{39.7}{1.9} & \omenbest{0.413}{0.037}
& \omenscore{0.819}{0.017} & \omenscore{-118.5}{10.2} \\
\texttt{DDS}
& \omenscore{0.0523}{0.0013} & \omenscore{75.1}{1.3} & \omenscore{0.185}{0.009}
& \omenscore{0.821}{0.018} & \omenscore{-119.8}{2.8} \\
\texttt{BCD} Nets
& \omenscore{0.0589}{0.0011} & \omensecond{42.1}{0.6} & \omenscore{0.166}{0.029}
& \omenscore{0.684}{0.024} & \omenscore{-208.9}{8.2} \\
\texttt{DiBS}
& \omenscore{0.0466}{0.0014} & \omenscore{60.7}{0.9} & \omenscore{0.273}{0.011}
& \omenbest{0.890}{0.016} & \omensecond{-104.3}{5.5} \\
\bottomrule
\end{tabular}%
\end{tabular}%
}
\endgroup
\end{table}

%% file: tables/full_lin_sf_p25.tex
\begin{table}[H]
\centering
\caption{Results on linear data on scale free DAGs with \(m=25\) nodes. Best result per sample size and metric in
\textcolor{omenorange}{\textbf{bold and orange}}. Second best in
\underline{\textit{underlined italics}}.
Mean $\pm$ standard error over five evaluation datasets.
$\downarrow$: lower is better; $\uparrow$: higher is better.}
\label{tab:full-lin-sf-p25}
\begingroup
\def\omentablescale{0.8}
\normalsize
\setlength{\tabcolsep}{1.5pt}
\renewcommand{\arraystretch}{1.12}
\makebox[\textwidth][c]{%
\scalebox{\omentablescale}{%
\begin{tabular}{@{}l*{5}{c}@{}}
\toprule
\multicolumn{6}{c}{\textbf{(a) $N=100$}} \\
\addlinespace[2pt]
Method
& Brier $\downarrow$ & E-SHD $\downarrow$ & E-F1 $\uparrow$
& AUROC $\uparrow$ & Edge log-prob $\uparrow$ \\
\midrule
\texttt{OMEN}
& \omenscore{0.0715}{0.0028} & \omenscore{69.4}{0.3} & \omenscore{0.162}{0.004}
& \omenscore{0.725}{0.011} & \omenscore{-148.3}{1.9} \\
\texttt{BCNP}
& \omensecond{0.0678}{0.0015} & \omenscore{65.1}{0.8} & \omenscore{0.202}{0.008}
& \omenscore{0.768}{0.012} & \omensecond{-145.3}{1.8} \\
\texttt{AVICI}
& \omenscore{0.0705}{0.0015} & \omenscore{55.6}{0.9} & \omenscore{0.160}{0.011}
& \omensecond{0.771}{0.034} & \omenscore{-158.9}{8.8} \\
\texttt{SVI-DAG}
& \omenbest{0.0617}{0.0013} & \omenscore{50.7}{1.2} & \omenbest{0.307}{0.014}
& \omenbest{0.850}{0.008} & \omenbest{-139.6}{4.2} \\
\texttt{BayesDAG}
& \omenscore{0.0809}{0.0044} & \omensecond{46.6}{0.5} & \omenscore{0.142}{0.043}
& \omenscore{0.630}{0.019} & \omenscore{-287.8}{13.9} \\
\texttt{DDS}
& \omenscore{0.0751}{0.0021} & \omenscore{104.2}{0.7} & \omenscore{0.146}{0.005}
& \omenscore{0.736}{0.015} & \omenscore{-162.8}{1.4} \\
\texttt{BCD} Nets
& \omenscore{0.0745}{0.0030} & \omenscore{49.5}{0.9} & \omenscore{0.169}{0.018}
& \omenscore{0.697}{0.024} & \omenscore{-246.1}{10.4} \\
\texttt{DiBS}
& \omenscore{0.0687}{0.0011} & \omenbest{45.3}{1.0} & \omensecond{0.243}{0.022}
& \omenscore{0.764}{0.016} & \omenscore{-218.5}{9.1} \\
\midrule
\addlinespace[3pt]
\multicolumn{6}{c}{\textbf{(b) $N=1000$}} \\
\addlinespace[2pt]
Method
& Brier $\downarrow$ & E-SHD $\downarrow$ & E-F1 $\uparrow$
& AUROC $\uparrow$ & Edge log-prob $\uparrow$ \\
\midrule
\texttt{OMEN}
& \omenscore{0.0528}{0.0015} & \omenscore{52.8}{0.5} & \omenscore{0.358}{0.008}
& \omenscore{0.874}{0.018} & \omenscore{-115.4}{5.2} \\
\texttt{BCNP}
& \omenscore{0.0593}{0.0011} & \omenscore{56.4}{1.9} & \omenscore{0.291}{0.007}
& \omenscore{0.850}{0.008} & \omenscore{-128.5}{2.4} \\
\texttt{AVICI}
& \omenscore{0.0542}{0.0035} & \omenscore{47.0}{1.4} & \omenscore{0.347}{0.028}
& \omenscore{0.889}{0.019} & \omenscore{-126.3}{14.0} \\
\texttt{SVI-DAG}
& \omenscore{0.0493}{0.0014} & \omenbest{40.0}{0.9} & \omensecond{0.447}{0.013}
& \omenscore{0.926}{0.010} & \omenscore{-115.2}{7.1} \\
\texttt{BayesDAG}
& \omenbest{0.0380}{0.0039} & \omensecond{40.7}{3.4} & \omenbest{0.516}{0.031}
& \omenbest{0.970}{0.004} & \omenbest{-77.5}{5.9} \\
\texttt{DDS}
& \omensecond{0.0442}{0.0020} & \omenscore{50.0}{1.1} & \omenscore{0.396}{0.016}
& \omensecond{0.942}{0.010} & \omensecond{-96.7}{4.6} \\
\texttt{BCD} Nets
& \omenscore{0.0660}{0.0027} & \omenscore{46.4}{0.9} & \omenscore{0.287}{0.044}
& \omenscore{0.772}{0.019} & \omenscore{-228.0}{15.5} \\
\texttt{DiBS}
& \omenscore{0.0624}{0.0027} & \omenscore{45.8}{0.8} & \omenscore{0.293}{0.018}
& \omenscore{0.881}{0.013} & \omenscore{-155.6}{10.9} \\
\bottomrule
\end{tabular}%
}
}
\endgroup
\end{table}

%% file: tables/full_nl_sf_p25.tex
\begin{table}[H]
\centering
\caption{Results on nonlinear data on scale free DAGs with \(m=25\) nodes. Best result per sample size and metric in
\textcolor{omenorange}{\textbf{bold and orange}}. Second best in
\underline{\textit{underlined italics}}.
Mean $\pm$ standard error over five evaluation datasets.
$\downarrow$: lower is better; $\uparrow$: higher is better.}
\label{tab:full-nl-sf-p25}
\begingroup
\def\omentablescale{0.8}
\normalsize
\setlength{\tabcolsep}{1.5pt}
\renewcommand{\arraystretch}{1.12}
\makebox[\textwidth][c]{%
\scalebox{\omentablescale}{%
\begin{tabular}{@{}l*{5}{c}@{}}
\toprule
\multicolumn{6}{c}{\textbf{(a) $N=100$}} \\
\addlinespace[2pt]
Method
& Brier $\downarrow$ & E-SHD $\downarrow$ & E-F1 $\uparrow$
& AUROC $\uparrow$ & Edge log-prob $\uparrow$ \\
\midrule
\texttt{OMEN}
& \omenbest{0.0588}{0.0005} & \omenscore{68.8}{0.8} & \omenbest{0.256}{0.005}
& \omenbest{0.815}{0.018} & \omenbest{-128.7}{2.3} \\
\texttt{BCNP}
& \omenscore{0.0663}{0.0006} & \omenscore{74.4}{1.3} & \omenscore{0.144}{0.006}
& \omenscore{0.716}{0.015} & \omenscore{-148.9}{2.3} \\
\texttt{AVICI}
& \omenscore{0.0668}{0.0021} & \omenscore{59.1}{1.8} & \omenscore{0.162}{0.018}
& \omenscore{0.717}{0.036} & \omenscore{-159.6}{8.1} \\
\texttt{SVI-DAG}
& \omenscore{0.0624}{0.0017} & \omenscore{89.0}{1.3} & \omenscore{0.191}{0.008}
& \omenscore{0.773}{0.022} & \omensecond{-141.6}{3.3} \\
\texttt{BayesDAG}
& \omenscore{0.0685}{0.0019} & \omenbest{48.0}{1.2} & \omenscore{0.236}{0.011}
& \omenscore{0.668}{0.020} & \omenscore{-240.7}{11.9} \\
\texttt{DDS}
& \omenscore{0.0719}{0.0006} & \omenscore{113.0}{0.9} & \omenscore{0.132}{0.004}
& \omenscore{0.658}{0.017} & \omenscore{-166.2}{1.1} \\
\texttt{BCD} Nets
& \omenscore{0.0717}{0.0009} & \omensecond{49.9}{0.6} & \omenscore{0.119}{0.005}
& \omenscore{0.640}{0.015} & \omenscore{-258.3}{7.2} \\
\texttt{DiBS}
& \omensecond{0.0589}{0.0015} & \omenscore{70.3}{1.4} & \omensecond{0.239}{0.010}
& \omensecond{0.798}{0.010} & \omenscore{-148.8}{3.4} \\
\midrule
\addlinespace[3pt]
\multicolumn{6}{c}{\textbf{(b) $N=1000$}} \\
\addlinespace[2pt]
Method
& Brier $\downarrow$ & E-SHD $\downarrow$ & E-F1 $\uparrow$
& AUROC $\uparrow$ & Edge log-prob $\uparrow$ \\
\midrule
\texttt{OMEN}
& \omenbest{0.0380}{0.0028} & \omenbest{45.8}{2.6} & \omenbest{0.504}{0.028}
& \omenbest{0.913}{0.013} & \omenbest{-87.3}{5.8} \\
\texttt{BCNP}
& \omenscore{0.0616}{0.0004} & \omenscore{71.0}{1.2} & \omenscore{0.203}{0.007}
& \omenscore{0.798}{0.011} & \omenscore{-135.8}{2.0} \\
\texttt{AVICI}
& \omensecond{0.0486}{0.0029} & \omensecond{46.1}{1.4} & \omenscore{0.399}{0.024}
& \omenscore{0.880}{0.016} & \omenscore{-112.7}{7.8} \\
\texttt{SVI-DAG}
& \omenscore{0.0569}{0.0012} & \omenscore{88.9}{0.7} & \omenscore{0.254}{0.008}
& \omenscore{0.837}{0.021} & \omenscore{-130.6}{2.4} \\
\texttt{BayesDAG}
& \omenscore{0.0524}{0.0010} & \omenscore{58.1}{1.2} & \omensecond{0.405}{0.011}
& \omenscore{0.836}{0.012} & \omenscore{-132.4}{4.2} \\
\texttt{DDS}
& \omenscore{0.0520}{0.0013} & \omenscore{59.7}{1.3} & \omenscore{0.303}{0.012}
& \omensecond{0.881}{0.013} & \omensecond{-111.6}{3.3} \\
\texttt{BCD} Nets
& \omenscore{0.0724}{0.0009} & \omenscore{50.4}{1.0} & \omenscore{0.126}{0.011}
& \omenscore{0.635}{0.011} & \omenscore{-268.8}{5.4} \\
\texttt{DiBS}
& \omenscore{0.0549}{0.0019} & \omenscore{67.1}{1.4} & \omenscore{0.286}{0.014}
& \omenscore{0.855}{0.020} & \omenscore{-131.6}{9.2} \\
\bottomrule
\end{tabular}%
}
}
\endgroup
\end{table}

%% file: tables/full_lin_dense_p25.tex
\begin{table}[H]
\centering
\caption{Results on linear data on dense DAGs with \(m=25\) nodes and
\(3m\) edges. Best result per sample size and metric in
\textcolor{omenorange}{\textbf{bold and orange}}. Second best in
\underline{\textit{underlined italics}}.
Mean $\pm$ standard error over five evaluation datasets.
$\downarrow$: lower is better; $\uparrow$: higher is better.}
\label{tab:full-lin-dense-p25}
\begingroup
\def\omentablescale{0.8}
\normalsize
\setlength{\tabcolsep}{1.5pt}
\renewcommand{\arraystretch}{1.12}
\makebox[\textwidth][c]{%
\scalebox{\omentablescale}{%
\begin{tabular}{@{}l*{5}{c}@{}}
\toprule
\multicolumn{6}{c}{\textbf{(a) $N=100$}} \\
\addlinespace[2pt]
Method
& Brier $\downarrow$ & E-SHD $\downarrow$ & E-F1 $\uparrow$
& AUROC $\uparrow$ & Edge log-prob $\uparrow$ \\
\midrule
\texttt{OMEN}
& \omenscore{0.1100}{0.0006} & \omenscore{93.4}{0.9} & \omenscore{0.172}{0.003}
& \omenscore{0.672}{0.010} & \omenscore{-228.2}{2.0} \\
\texttt{BCNP}
& \omenscore{0.1079}{0.0014} & \omenscore{93.0}{1.2} & \omenscore{0.180}{0.006}
& \omenscore{0.685}{0.015} & \omensecond{-226.9}{3.1} \\
\texttt{AVICI}
& \omenscore{0.1114}{0.0014} & \omenscore{82.5}{0.7} & \omenscore{0.139}{0.008}
& \omensecond{0.757}{0.013} & \omenscore{-246.1}{3.2} \\
\texttt{SVI-DAG}
& \omenbest{0.1010}{0.0010} & \omenscore{76.3}{0.6} & \omenbest{0.274}{0.005}
& \omenbest{0.798}{0.009} & \omenscore{-234.5}{6.0} \\
\texttt{BayesDAG}
& \omenscore{0.1245}{0.0012} & \omensecond{74.4}{0.2} & \omensecond{0.186}{0.016}
& \omenscore{0.608}{0.020} & \omenscore{-486.4}{9.2} \\
\texttt{DDS}
& \omensecond{0.1075}{0.0010} & \omenscore{122.2}{0.6} & \omenscore{0.179}{0.003}
& \omenscore{0.693}{0.007} & \omenbest{-214.1}{1.0} \\
\texttt{BCD} Nets
& \omenscore{0.1173}{0.0011} & \omenscore{78.0}{0.4} & \omenscore{0.160}{0.015}
& \omenscore{0.644}{0.007} & \omenscore{-410.8}{10.3} \\
\texttt{DiBS}
& \omenscore{0.1123}{0.0028} & \omenbest{73.9}{0.8} & \omensecond{0.186}{0.018}
& \omenscore{0.730}{0.015} & \omenscore{-371.2}{14.4} \\
\midrule
\addlinespace[3pt]
\multicolumn{6}{c}{\textbf{(b) $N=1000$}} \\
\addlinespace[2pt]
Method
& Brier $\downarrow$ & E-SHD $\downarrow$ & E-F1 $\uparrow$
& AUROC $\uparrow$ & Edge log-prob $\uparrow$ \\
\midrule
\texttt{OMEN}
& \omenscore{0.0995}{0.0029} & \omenscore{82.4}{1.3} & \omenscore{0.275}{0.012}
& \omenscore{0.769}{0.014} & \omenscore{-204.2}{5.4} \\
\texttt{BCNP}
& \omenscore{0.1011}{0.0018} & \omenscore{88.7}{1.9} & \omenscore{0.231}{0.011}
& \omenscore{0.740}{0.015} & \omenscore{-212.8}{4.8} \\
\texttt{AVICI}
& \omenscore{0.1008}{0.0041} & \omenscore{79.3}{1.3} & \omenscore{0.232}{0.022}
& \omenscore{0.784}{0.024} & \omenscore{-224.8}{11.9} \\
\texttt{SVI-DAG}
& \omensecond{0.0833}{0.0034} & \omenbest{62.7}{1.6} & \omensecond{0.384}{0.019}
& \omensecond{0.883}{0.011} & \omenscore{-175.8}{8.8} \\
\texttt{BayesDAG}
& \omenbest{0.0777}{0.0067} & \omensecond{73.8}{4.8} & \omenbest{0.441}{0.027}
& \omenbest{0.913}{0.016} & \omenbest{-144.9}{10.5} \\
\texttt{DDS}
& \omenscore{0.0840}{0.0019} & \omenscore{79.4}{1.7} & \omenscore{0.320}{0.008}
& \omenscore{0.877}{0.004} & \omensecond{-163.2}{2.5} \\
\texttt{BCD} Nets
& \omenscore{0.1158}{0.0007} & \omenscore{77.1}{0.4} & \omenscore{0.190}{0.011}
& \omenscore{0.658}{0.006} & \omenscore{-428.1}{8.8} \\
\texttt{DiBS}
& \omenscore{0.1097}{0.0025} & \omenscore{74.7}{0.6} & \omenscore{0.191}{0.013}
& \omenscore{0.746}{0.009} & \omenscore{-336.3}{10.0} \\
\bottomrule
\end{tabular}%
}
}
\endgroup
\end{table}

%% file: tables/full_nl_dense_p25.tex
\begin{table}[H]
\centering
\caption{Results on nonlinear data on dense DAGs with \(m=25\) nodes and
\(3m\) edges. Best result per sample size and metric in
\textcolor{omenorange}{\textbf{bold and orange}}. Second best in
\underline{\textit{underlined italics}}.
Mean $\pm$ standard error over five evaluation datasets.
$\downarrow$: lower is better; $\uparrow$: higher is better.}
\label{tab:full-nl-dense-p25}
\begingroup
\def\omentablescale{0.8}
\normalsize
\setlength{\tabcolsep}{1.5pt}
\renewcommand{\arraystretch}{1.12}
\makebox[\textwidth][c]{%
\scalebox{\omentablescale}{%
\begin{tabular}{@{}l*{5}{c}@{}}
\toprule
\multicolumn{6}{c}{\textbf{(a) $N=100$}} \\
\addlinespace[2pt]
Method
& Brier $\downarrow$ & E-SHD $\downarrow$ & E-F1 $\uparrow$
& AUROC $\uparrow$ & Edge log-prob $\uparrow$ \\
\midrule
\texttt{OMEN}
& \omenbest{0.0970}{0.0018} & \omenscore{97.1}{0.9} & \omenbest{0.234}{0.011}
& \omensecond{0.732}{0.016} & \omensecond{-206.3}{5.2} \\
\texttt{BCNP}
& \omenscore{0.1062}{0.0009} & \omenscore{100.7}{1.3} & \omenscore{0.149}{0.005}
& \omenscore{0.656}{0.012} & \omenscore{-228.9}{4.8} \\
\texttt{AVICI}
& \omenscore{0.1098}{0.0015} & \omenscore{86.7}{1.1} & \omenscore{0.136}{0.006}
& \omenscore{0.672}{0.030} & \omenscore{-261.0}{9.6} \\
\texttt{SVI-DAG}
& \omenscore{0.0994}{0.0015} & \omenscore{112.9}{0.9} & \omenscore{0.197}{0.007}
& \omenscore{0.713}{0.014} & \omenbest{-204.6}{2.9} \\
\texttt{BayesDAG}
& \omenscore{0.1115}{0.0017} & \omenbest{75.3}{1.5} & \omenscore{0.203}{0.016}
& \omenscore{0.632}{0.017} & \omenscore{-401.2}{11.4} \\
\texttt{DDS}
& \omenscore{0.1056}{0.0014} & \omenscore{133.4}{1.7} & \omenscore{0.160}{0.005}
& \omenscore{0.631}{0.016} & \omenscore{-217.6}{2.5} \\
\texttt{BCD} Nets
& \omenscore{0.1161}{0.0010} & \omensecond{78.6}{0.7} & \omenscore{0.100}{0.010}
& \omenscore{0.600}{0.010} & \omenscore{-417.4}{8.9} \\
\texttt{DiBS}
& \omensecond{0.0973}{0.0012} & \omenscore{96.8}{1.0} & \omensecond{0.223}{0.005}
& \omenbest{0.749}{0.011} & \omenscore{-233.9}{9.3} \\
\midrule
\addlinespace[3pt]
\multicolumn{6}{c}{\textbf{(b) $N=1000$}} \\
\addlinespace[2pt]
Method
& Brier $\downarrow$ & E-SHD $\downarrow$ & E-F1 $\uparrow$
& AUROC $\uparrow$ & Edge log-prob $\uparrow$ \\
\midrule
\texttt{OMEN}
& \omenbest{0.0755}{0.0024} & \omensecond{81.1}{2.2} & \omensecond{0.405}{0.015}
& \omenbest{0.853}{0.009} & \omenbest{-160.5}{4.3} \\
\texttt{BCNP}
& \omenscore{0.1012}{0.0010} & \omenscore{101.6}{1.3} & \omenscore{0.190}{0.008}
& \omenscore{0.708}{0.009} & \omenscore{-215.7}{2.1} \\
\texttt{AVICI}
& \omenscore{0.0870}{0.0019} & \omenbest{76.3}{1.7} & \omenscore{0.327}{0.008}
& \omenscore{0.812}{0.025} & \omenscore{-203.1}{11.3} \\
\texttt{SVI-DAG}
& \omenscore{0.0926}{0.0017} & \omenscore{118.0}{2.2} & \omenscore{0.261}{0.005}
& \omenscore{0.791}{0.008} & \omenscore{-188.7}{2.7} \\
\texttt{BayesDAG}
& \omensecond{0.0807}{0.0048} & \omenscore{85.8}{4.7} & \omenbest{0.433}{0.017}
& \omenscore{0.805}{0.013} & \omenscore{-213.5}{9.5} \\
\texttt{DDS}
& \omenscore{0.0899}{0.0024} & \omenscore{92.8}{3.1} & \omenscore{0.267}{0.015}
& \omensecond{0.818}{0.016} & \omensecond{-182.5}{5.2} \\
\texttt{BCD} Nets
& \omenscore{0.1217}{0.0019} & \omenscore{81.6}{1.4} & \omenscore{0.101}{0.018}
& \omenscore{0.575}{0.009} & \omenscore{-465.7}{10.6} \\
\texttt{DiBS}
& \omenscore{0.0976}{0.0026} & \omenscore{102.9}{2.1} & \omenscore{0.244}{0.010}
& \omenscore{0.758}{0.025} & \omenscore{-237.3}{18.2} \\
\bottomrule
\end{tabular}%
}
}
\endgroup
\end{table}

%% file: tables/full_gp_er_p25.tex
\begin{table}[H]
\centering
\caption{Results on Gaussian-process mechanisms with \(m=25\) nodes. Best result per sample size and metric in
\textcolor{omenorange}{\textbf{bold and orange}}. Second best in
\underline{\textit{underlined italics}}.
Mean $\pm$ standard error over five evaluation datasets.
$\downarrow$: lower is better; $\uparrow$: higher is better.}
\label{tab:full-gp-er-p25}
\begingroup
\def\omentablescale{0.8}
\normalsize
\setlength{\tabcolsep}{1.5pt}
\renewcommand{\arraystretch}{1.12}
\makebox[\textwidth][c]{%
\scalebox{\omentablescale}{%
\begin{tabular}{@{}l*{5}{c}@{}}
\toprule
\multicolumn{6}{c}{\textbf{(a) $N=100$}} \\
\addlinespace[2pt]
Method
& Brier $\downarrow$ & E-SHD $\downarrow$ & E-F1 $\uparrow$
& AUROC $\uparrow$ & Edge log-prob $\uparrow$ \\
\midrule
\texttt{OMEN}
& \omenbest{0.0493}{0.0014} & \omenscore{56.0}{1.2} & \omenbest{0.269}{0.018}
& \omensecond{0.794}{0.014} & \omenbest{-115.4}{3.0} \\
\texttt{BCNP}
& \omenscore{0.0581}{0.0006} & \omenscore{64.1}{0.8} & \omenscore{0.131}{0.007}
& \omenscore{0.697}{0.024} & \omenscore{-135.8}{2.4} \\
\texttt{AVICI}
& \omenscore{0.0557}{0.0003} & \omenscore{48.6}{0.4} & \omenscore{0.168}{0.003}
& \omenscore{0.732}{0.027} & \omenscore{-138.5}{4.0} \\
\texttt{SVI-DAG}
& \omenscore{0.0545}{0.0011} & \omenscore{79.6}{0.8} & \omenscore{0.170}{0.011}
& \omenscore{0.742}{0.020} & \omenscore{-129.0}{2.4} \\
\texttt{BayesDAG}
& \omenscore{0.0571}{0.0024} & \omenbest{39.1}{0.8} & \omenscore{0.222}{0.037}
& \omenscore{0.648}{0.022} & \omenscore{-214.5}{12.2} \\
\texttt{DDS}
& \omenscore{0.0635}{0.0006} & \omenscore{103.8}{0.5} & \omenscore{0.111}{0.006}
& \omenscore{0.647}{0.042} & \omenscore{-152.3}{1.4} \\
\texttt{BCD} Nets
& \omenscore{0.0631}{0.0010} & \omensecond{41.4}{0.4} & \omenscore{0.084}{0.022}
& \omenscore{0.592}{0.024} & \omenscore{-252.8}{13.5} \\
\texttt{DiBS}
& \omensecond{0.0507}{0.0020} & \omenscore{62.5}{1.6} & \omensecond{0.228}{0.019}
& \omenbest{0.836}{0.032} & \omensecond{-119.7}{9.3} \\
\midrule
\addlinespace[3pt]
\multicolumn{6}{c}{\textbf{(b) $N=1000$}} \\
\addlinespace[2pt]
Method
& Brier $\downarrow$ & E-SHD $\downarrow$ & E-F1 $\uparrow$
& AUROC $\uparrow$ & Edge log-prob $\uparrow$ \\
\midrule
\texttt{OMEN}
& \omensecond{0.0408}{0.0020} & \omenscore{41.0}{1.4} & \omensecond{0.446}{0.022}
& \omenscore{0.890}{0.014} & \omensecond{-94.4}{5.3} \\
\texttt{BCNP}
& \omenscore{0.0561}{0.0006} & \omenscore{58.7}{0.8} & \omenscore{0.177}{0.006}
& \omenscore{0.771}{0.008} & \omenscore{-131.1}{2.8} \\
\texttt{AVICI}
& \omenscore{0.0447}{0.0019} & \omensecond{38.2}{1.0} & \omenscore{0.376}{0.025}
& \omenscore{0.844}{0.022} & \omenscore{-114.6}{7.2} \\
\texttt{SVI-DAG}
& \omenscore{0.0460}{0.0009} & \omenscore{77.0}{0.5} & \omenscore{0.250}{0.009}
& \omensecond{0.891}{0.015} & \omenscore{-110.4}{1.6} \\
\texttt{BayesDAG}
& \omenbest{0.0328}{0.0021} & \omenbest{36.2}{2.3} & \omenbest{0.541}{0.025}
& \omenscore{0.884}{0.025} & \omenbest{-87.8}{7.4} \\
\texttt{DDS}
& \omenscore{0.0454}{0.0010} & \omenscore{48.8}{2.0} & \omenscore{0.295}{0.016}
& \omenscore{0.861}{0.028} & \omenscore{-102.8}{2.1} \\
\texttt{BCD} Nets
& \omenscore{0.0610}{0.0017} & \omenscore{40.4}{1.3} & \omenscore{0.144}{0.037}
& \omenscore{0.602}{0.017} & \omenscore{-248.4}{7.0} \\
\texttt{DiBS}
& \omenscore{0.0438}{0.0011} & \omenscore{51.7}{0.7} & \omenscore{0.308}{0.010}
& \omenbest{0.912}{0.006} & \omenscore{-95.2}{2.7} \\
\bottomrule
\end{tabular}%
}
}
\endgroup
\end{table}

%% file: tables/full_nl_on_lin_p25.tex
\begin{table}[H]
\centering
\caption{Results on nonlinear data with \(m=25\) nodes and the models of
the linear group. Best result per sample size and metric in
\textcolor{omenorange}{\textbf{bold and orange}}. Second best in
\underline{\textit{underlined italics}}.
Mean $\pm$ standard error over five evaluation datasets.
$\downarrow$: lower is better; $\uparrow$: higher is better.}
\label{tab:full-nl-on-lin-p25}
\begingroup
\def\omentablescale{0.8}
\normalsize
\setlength{\tabcolsep}{1.5pt}
\renewcommand{\arraystretch}{1.12}
\makebox[\textwidth][c]{%
\scalebox{\omentablescale}{%
\begin{tabular}{@{}l*{5}{c}@{}}
\toprule
\multicolumn{6}{c}{\textbf{(a) $N=100$}} \\
\addlinespace[2pt]
Method
& Brier $\downarrow$ & E-SHD $\downarrow$ & E-F1 $\uparrow$
& AUROC $\uparrow$ & Edge log-prob $\uparrow$ \\
\midrule
\texttt{OMEN}
& \omenscore{0.0580}{0.0007} & \omenscore{64.4}{1.0} & \omenscore{0.131}{0.007}
& \omensecond{0.718}{0.017} & \omenbest{-133.9}{2.1} \\
\texttt{BCNP}
& \omensecond{0.0576}{0.0009} & \omenscore{59.3}{1.1} & \omenscore{0.152}{0.007}
& \omenscore{0.700}{0.029} & \omenscore{-143.4}{6.9} \\
\texttt{AVICI}
& \omenscore{0.0611}{0.0015} & \omenscore{49.1}{0.9} & \omenscore{0.113}{0.015}
& \omenscore{0.709}{0.012} & \omenscore{-160.8}{4.6} \\
\texttt{SVI-DAG}
& \omenbest{0.0542}{0.0006} & \omenscore{48.2}{0.7} & \omenbest{0.231}{0.007}
& \omenbest{0.774}{0.012} & \omensecond{-138.0}{4.1} \\
\texttt{BayesDAG}
& \omenscore{0.0664}{0.0021} & \omenscore{41.4}{1.0} & \omenscore{0.081}{0.026}
& \omenscore{0.571}{0.028} & \omenscore{-270.6}{11.0} \\
\texttt{DDS}
& \omenscore{0.0636}{0.0008} & \omenscore{104.3}{0.6} & \omenscore{0.113}{0.005}
& \omenscore{0.637}{0.022} & \omenscore{-152.8}{1.5} \\
\texttt{BCD} Nets
& \omenscore{0.0620}{0.0008} & \omensecond{41.2}{0.3} & \omenscore{0.101}{0.015}
& \omenscore{0.572}{0.031} & \omenscore{-247.8}{10.6} \\
\texttt{DiBS}
& \omenscore{0.0589}{0.0015} & \omenbest{40.8}{0.8} & \omensecond{0.156}{0.021}
& \omenscore{0.652}{0.021} & \omenscore{-227.0}{9.8} \\
\midrule
\addlinespace[3pt]
\multicolumn{6}{c}{\textbf{(b) $N=1000$}} \\
\addlinespace[2pt]
Method
& Brier $\downarrow$ & E-SHD $\downarrow$ & E-F1 $\uparrow$
& AUROC $\uparrow$ & Edge log-prob $\uparrow$ \\
\midrule
\texttt{OMEN}
& \omenscore{0.0513}{0.0012} & \omenscore{54.0}{1.0} & \omenscore{0.264}{0.014}
& \omenscore{0.806}{0.012} & \omenscore{-120.3}{2.9} \\
\texttt{BCNP}
& \omenscore{0.0516}{0.0001} & \omenscore{51.4}{0.7} & \omenscore{0.243}{0.004}
& \omenscore{0.803}{0.011} & \omenscore{-129.6}{2.4} \\
\texttt{AVICI}
& \omenscore{0.0526}{0.0011} & \omensecond{41.8}{0.7} & \omenscore{0.270}{0.013}
& \omenscore{0.811}{0.004} & \omenscore{-142.3}{2.6} \\
\texttt{SVI-DAG}
& \omenscore{0.0489}{0.0012} & \omenscore{44.9}{0.8} & \omensecond{0.331}{0.010}
& \omensecond{0.874}{0.024} & \omenscore{-123.2}{8.2} \\
\texttt{BayesDAG}
& \omenbest{0.0459}{0.0028} & \omenscore{48.0}{2.2} & \omenbest{0.384}{0.021}
& \omenscore{0.843}{0.013} & \omensecond{-111.6}{6.4} \\
\texttt{DDS}
& \omensecond{0.0460}{0.0012} & \omenscore{53.2}{2.1} & \omenscore{0.279}{0.016}
& \omenbest{0.885}{0.014} & \omenbest{-99.8}{2.9} \\
\texttt{BCD} Nets
& \omenscore{0.0584}{0.0010} & \omenbest{41.0}{0.5} & \omenscore{0.181}{0.019}
& \omenscore{0.672}{0.017} & \omenscore{-216.1}{7.2} \\
\texttt{DiBS}
& \omenscore{0.0534}{0.0008} & \omenscore{42.2}{0.9} & \omenscore{0.223}{0.012}
& \omenscore{0.771}{0.015} & \omenscore{-167.3}{7.2} \\
\bottomrule
\end{tabular}%
}
}
\endgroup
\end{table}

%% file: tables/full_lin_gumbel_p25.tex
\begin{table}[H]
\centering
\caption{Results on linear data with Gumbel noise and \(m=25\) nodes. Best result per sample size and metric in
\textcolor{omenorange}{\textbf{bold and orange}}. Second best in
\underline{\textit{underlined italics}}.
Mean $\pm$ standard error over five evaluation datasets.
$\downarrow$: lower is better; $\uparrow$: higher is better.}
\label{tab:full-lin-gumbel-p25}
\begingroup
\def\omentablescale{0.8}
\normalsize
\setlength{\tabcolsep}{1.5pt}
\renewcommand{\arraystretch}{1.12}
\makebox[\textwidth][c]{%
\scalebox{\omentablescale}{%
\begin{tabular}{@{}l*{5}{c}@{}}
\toprule
\multicolumn{6}{c}{\textbf{(a) $N=100$}} \\
\addlinespace[2pt]
Method
& Brier $\downarrow$ & E-SHD $\downarrow$ & E-F1 $\uparrow$
& AUROC $\uparrow$ & Edge log-prob $\uparrow$ \\
\midrule
\texttt{OMEN}
& \omenscore{0.0551}{0.0011} & \omenscore{70.5}{0.6} & \omenscore{0.172}{0.011}
& \omenscore{0.781}{0.017} & \omenscore{-124.2}{2.7} \\
\texttt{BCNP}
& \omensecond{0.0544}{0.0005} & \omenscore{65.9}{0.9} & \omensecond{0.180}{0.005}
& \omenscore{0.793}{0.016} & \omensecond{-122.0}{2.4} \\
\texttt{AVICI}
& \omenscore{0.0549}{0.0014} & \omenscore{50.6}{0.6} & \omenscore{0.164}{0.016}
& \omensecond{0.835}{0.010} & \omenscore{-122.9}{3.3} \\
\texttt{SVI-DAG}
& \omenbest{0.0493}{0.0020} & \omenscore{49.8}{1.3} & \omenbest{0.280}{0.019}
& \omenbest{0.888}{0.011} & \omenbest{-105.0}{4.9} \\
\texttt{BayesDAG}
& \omenscore{0.0641}{0.0016} & \omenbest{40.6}{0.4} & \omenscore{0.115}{0.026}
& \omenscore{0.585}{0.019} & \omenscore{-259.7}{9.5} \\
\texttt{DDS}
& \omenscore{0.0620}{0.0012} & \omenscore{105.7}{1.0} & \omenscore{0.130}{0.006}
& \omenscore{0.728}{0.029} & \omenscore{-149.3}{2.4} \\
\texttt{BCD} Nets
& \omenscore{0.0594}{0.0013} & \omenscore{43.0}{0.2} & \omenscore{0.131}{0.023}
& \omenscore{0.724}{0.017} & \omenscore{-195.9}{8.5} \\
\texttt{DiBS}
& \omenscore{0.0564}{0.0013} & \omensecond{41.2}{0.3} & \omensecond{0.180}{0.015}
& \omenscore{0.743}{0.024} & \omenscore{-185.8}{11.5} \\
\midrule
\addlinespace[3pt]
\multicolumn{6}{c}{\textbf{(b) $N=1000$}} \\
\addlinespace[2pt]
Method
& Brier $\downarrow$ & E-SHD $\downarrow$ & E-F1 $\uparrow$
& AUROC $\uparrow$ & Edge log-prob $\uparrow$ \\
\midrule
\texttt{OMEN}
& \omenscore{0.0433}{0.0022} & \omenscore{58.2}{1.0} & \omenscore{0.326}{0.016}
& \omenscore{0.905}{0.017} & \omenscore{-93.7}{5.0} \\
\texttt{BCNP}
& \omenscore{0.0484}{0.0008} & \omenscore{58.9}{0.7} & \omenscore{0.258}{0.007}
& \omenscore{0.887}{0.012} & \omenscore{-102.6}{2.9} \\
\texttt{AVICI}
& \omenscore{0.0433}{0.0019} & \omensecond{42.4}{1.5} & \omenscore{0.351}{0.023}
& \omenscore{0.898}{0.013} & \omenscore{-97.1}{5.4} \\
\texttt{SVI-DAG}
& \omenscore{0.0406}{0.0021} & \omenscore{46.6}{1.4} & \omensecond{0.412}{0.017}
& \omenscore{0.947}{0.007} & \omenscore{-78.8}{4.3} \\
\texttt{BayesDAG}
& \omenbest{0.0366}{0.0019} & \omenscore{52.6}{1.9} & \omenbest{0.452}{0.014}
& \omenbest{0.969}{0.004} & \omenbest{-72.1}{3.3} \\
\texttt{DDS}
& \omensecond{0.0378}{0.0008} & \omenscore{54.7}{1.2} & \omenscore{0.351}{0.009}
& \omensecond{0.962}{0.003} & \omensecond{-78.2}{1.4} \\
\texttt{BCD} Nets
& \omenscore{0.0556}{0.0014} & \omenbest{42.0}{0.3} & \omenscore{0.221}{0.019}
& \omenscore{0.731}{0.027} & \omenscore{-185.2}{11.0} \\
\texttt{DiBS}
& \omenscore{0.0501}{0.0012} & \omenscore{42.7}{0.9} & \omenscore{0.249}{0.016}
& \omenscore{0.856}{0.020} & \omenscore{-128.5}{11.0} \\
\bottomrule
\end{tabular}%
}
}
\endgroup
\end{table}

%% file: tables/full_lin_er_p50_from25.tex
\begin{table}[H]
\centering
\caption{Results on linear data with \(m=50\) nodes and the models of the
\(m=25\) group. Best result per sample size and metric in
\textcolor{omenorange}{\textbf{bold and orange}}. Second best in
\underline{\textit{underlined italics}}.
Mean $\pm$ standard error over five evaluation datasets.
$\downarrow$: lower is better; $\uparrow$: higher is better.}
\label{tab:full-lin-er-p50-from25}
\begingroup
\def\omentablescale{0.8}
\normalsize
\setlength{\tabcolsep}{1.5pt}
\renewcommand{\arraystretch}{1.12}
\makebox[\textwidth][c]{%
\scalebox{\omentablescale}{%
\begin{tabular}{@{}l*{5}{c}@{}}
\toprule
\multicolumn{6}{c}{\textbf{(a) $N=100$}} \\
\addlinespace[2pt]
Method
& Brier $\downarrow$ & E-SHD $\downarrow$ & E-F1 $\uparrow$
& AUROC $\uparrow$ & Edge log-prob $\uparrow$ \\
\midrule
\texttt{OMEN}
& \omenscore{0.0349}{0.0007} & \omenscore{175.2}{2.4} & \omenscore{0.090}{0.005}
& \omenscore{0.706}{0.012} & \omenscore{-337.5}{3.2} \\
\texttt{AVICI}
& \omensecond{0.0335}{0.0006} & \omenscore{116.2}{1.1} & \omenscore{0.097}{0.004}
& \omenscore{0.757}{0.004} & \omensecond{-319.3}{1.8} \\
\texttt{SVI-DAG}
& \omenbest{0.0291}{0.0012} & \omenscore{88.3}{0.8} & \omenbest{0.261}{0.020}
& \omenbest{0.891}{0.011} & \omenbest{-307.0}{16.8} \\
\texttt{BayesDAG}
& \omenscore{0.0362}{0.0008} & \omenbest{79.8}{0.4} & \omensecond{0.102}{0.024}
& \omenscore{0.616}{0.016} & \omenscore{-555.8}{6.8} \\
\texttt{DDS}
& \omenscore{0.0432}{0.0003} & \omenscore{372.3}{2.7} & \omenscore{0.097}{0.001}
& \omensecond{0.810}{0.018} & \omenscore{-481.0}{2.6} \\
\texttt{BCD} Nets
& \omenscore{0.0363}{0.0007} & \omenscore{80.6}{0.4} & \omenscore{0.044}{0.028}
& \omenscore{0.548}{0.029} & \omenscore{-570.0}{24.7} \\
\texttt{DiBS}
& \omenscore{0.0358}{0.0008} & \omensecond{80.0}{0.6} & \omenscore{0.066}{0.009}
& \omenscore{0.572}{0.007} & \omenscore{-558.1}{7.6} \\
\midrule
\addlinespace[3pt]
\multicolumn{6}{c}{\textbf{(b) $N=1000$}} \\
\addlinespace[2pt]
Method
& Brier $\downarrow$ & E-SHD $\downarrow$ & E-F1 $\uparrow$
& AUROC $\uparrow$ & Edge log-prob $\uparrow$ \\
\midrule
\texttt{OMEN}
& \omenscore{0.0335}{0.0005} & \omenscore{132.5}{5.1} & \omenscore{0.171}{0.005}
& \omenscore{0.744}{0.010} & \omenscore{-332.6}{7.0} \\
\texttt{AVICI}
& \omenscore{0.0305}{0.0006} & \omenscore{100.6}{1.7} & \omenscore{0.209}{0.011}
& \omenscore{0.831}{0.017} & \omenscore{-298.1}{16.4} \\
\texttt{SVI-DAG}
& \omensecond{0.0184}{0.0009} & \omenbest{63.2}{1.5} & \omenbest{0.500}{0.015}
& \omenscore{0.977}{0.002} & \omenbest{-155.0}{5.8} \\
\texttt{BayesDAG}
& \omenscore{0.0202}{0.0011} & \omenscore{82.5}{2.3} & \omensecond{0.490}{0.010}
& \omensecond{0.982}{0.003} & \omensecond{-165.9}{7.6} \\
\texttt{DDS}
& \omenbest{0.0181}{0.0001} & \omenscore{124.7}{1.1} & \omenscore{0.354}{0.003}
& \omenbest{0.988}{0.000} & \omenscore{-186.5}{1.3} \\
\texttt{BCD} Nets
& \omenscore{0.0299}{0.0006} & \omenscore{80.1}{1.4} & \omenscore{0.285}{0.019}
& \omenscore{0.797}{0.015} & \omenscore{-404.7}{7.2} \\
\texttt{DiBS}
& \omenscore{0.0351}{0.0004} & \omensecond{79.4}{0.2} & \omenscore{0.079}{0.006}
& \omenscore{0.612}{0.013} & \omenscore{-538.3}{11.3} \\
\bottomrule
\end{tabular}%
}
}
\endgroup
\end{table}